\documentclass[a4paper]{style}
\usepackage{array,tabularx}
\usepackage{tikz}
\titlespacing*{\subsubsection}{0pt}{7pt}{3pt}
\hypersetup{pdftitle={Beyond Code or Pixels: Spatiotemporal Orchestration for Controllable Long-Form Video Generation},pdfauthor={The World Narrative Model Team},pdfsubject={Spatiotemporal orchestration of programmatic rendering and video synthesis},pdfkeywords={long-form video generation, spatiotemporal orchestration, editable scene state, Polyphony},bookmarksnumbered=true}
\renewcommand{\arraystretch}{1.14}
\let\templatebody\normalsize
\renewcommand{\normalsize}{\templatebody\fontsize{10.35}{13.25}\selectfont}
\renewcommand{\bibfont}{\fontsize{10.05}{13.1}\selectfont}
\AtBeginDocument{\normalsize}
\titlespacing*{\section}{0pt}{10pt}{4pt}
\titlespacing*{\subsection}{0pt}{8pt}{3pt}
\newcommand{\topic}[1]{\par{\bfseries #1.}\enspace\ignorespaces}
\newcommand{\fig}[1]{Figure~\ref{fig:#1}}
\newcommand{\tabref}[1]{Table~\ref{tab:#1}}

\newcommand{\starttable}{\par\addvspace{3pt}\noindent\begin{minipage}{\linewidth}\small\centering}
\newcommand{\finishtable}[2]{\par\captionof{table}{#1}\label{tab:#2}\end{minipage}\par\addvspace{4pt}}
\definecolor{pillbg}{HTML}{EBF1FA}
\definecolor{pillfg}{HTML}{1E3A5F}
\definecolor{pillcodebg}{HTML}{E5F3F1}
\definecolor{pillcodefg}{HTML}{006C60}
\definecolor{pillpixelbg}{HTML}{FBECE7}
\definecolor{pillpixelfg}{HTML}{A33C19}
\newcommand{\scenepill}[3][pillbg]{%
  \tikz[baseline=(n.base)]\node[fill=#1,text=#2,rounded corners=2.4pt,inner xsep=5.5pt,inner ysep=2.2pt,font=\sffamily\footnotesize\bfseries] (n) {#3};}
\newcommand{\scenerowheader}[4][pillbg]{%
  \par\noindent\scenepill[#1]{#2}{#3}\hfill{\sffamily\scriptsize\color{black!62}#4}\par\vspace{2.5pt}}

\newcommand{\roomforheading}[1]{\par
  \ifdim\pagegoal<\maxdimen
    \ifdim\dimexpr\pagegoal-\pagetotal\relax<#1\relax\penalty-10000\fi
  \fi}
\AddToHook{cmd/section/before}{\roomforheading{82pt}}

\title{Beyond Code or Pixels: Spatiotemporal Orchestration\\
for Controllable Long-Form Video Generation}
\newcommand{\WNMTeam}{The World Narrative Model Team}
\newcommand{\WNMEqual}{\textsuperscript{\textasteriskcentered}}
\newcommand{\WNMLead}{\textsuperscript{\textdagger}}
\newcommand{\WNMCorresponding}{\textsuperscript{\textdaggerdbl}}
\newcommand{\WNMAuthors}{%
  Yihui~Qu\WNMEqual, Liming~Tan\WNMEqual, Ye~Chen\WNMLead,
  Feifei~Li, Feng~Gu, XiaoYi~Joye~Mao, Dongjin~Zhang, Bingbing~Ni\WNMCorresponding}
\newcommand{\WNMAuthorNotes}{%
  \WNMEqual\,Equal contribution\qquad
  \WNMLead\,Project lead\qquad
  \WNMCorresponding\,Corresponding author}
\hypersetup{pdfauthor={The World Narrative Model Team, Yihui Qu, Liming Tan, Ye Chen, Feifei Li, Feng Gu, XiaoYi Joye Mao, Dongjin Zhang, Bingbing Ni}}
\renewcommand{\authorlist}{%
  \vskip -1.25pt
  {\authorfont\sffamily\bfseries\color{spatheme}\WNMTeam\par}%
  {\rmfamily\fontsize{10.15}{13}\selectfont\color{spatheme}\WNMAuthors\par}%
  {\rmfamily\fontsize{8.6}{11.2}\selectfont\WNMAuthorNotes\par}%
  \vskip -1.4pt}
\newcommand{\WNMTitleSpace}{\enlargethispage{27pt}\vspace*{-20pt}}

\abstract{%
Long-form video production is inherently iterative.
As creators develop, revise and extend a video, they need to control individual scene elements precisely, maintain consistency across distant moments and preserve visual fidelity throughout successive revisions.
A central challenge lies in how to represent an evolving scene to support these requirements.
Video diffusion models synthesize detailed appearance and natural motion, but their outputs entangle geometry, appearance, motion and visibility, making individual elements difficult to manipulate and reuse.
Programmatic representations expose these variables explicitly, yet capturing realistic appearance and complex interactions requires extensive modeling and animation.

We introduce \textbf{Polyphony}, an agentic framework that orchestrates programmatic rendering and video synthesis through a persistent, editable scene representation.
Our key insight is that a shot can be too coarse a unit for editing and too narrow a unit for continuity.
Polyphony therefore combines independently editable layers within shots with a shared scene graph, timeline and event history across shots.
This shared state keeps rendered and synthesized elements aligned in space and synchronized at key events.
Language agents interleave generation and verification, using the same spatiotemporal constraints encoded in this shared state to guide rendering and synthesis and to detect and correct inconsistencies as the video evolves.

Across diverse production scenarios, Polyphony supports targeted edits to scene layouts, motion, lighting and camera views while preserving unrelated elements.
These results illustrate how a persistent scene representation can help creators maintain visual fidelity and spatiotemporal consistency as they revise videos, revisit scenes from new viewpoints and extend sequences over time.
}

\begin{document}
\AddToHookNext{shipout/foreground}{%
  \put(22.62mm,-21.56mm){\includegraphics[width=50.68mm]{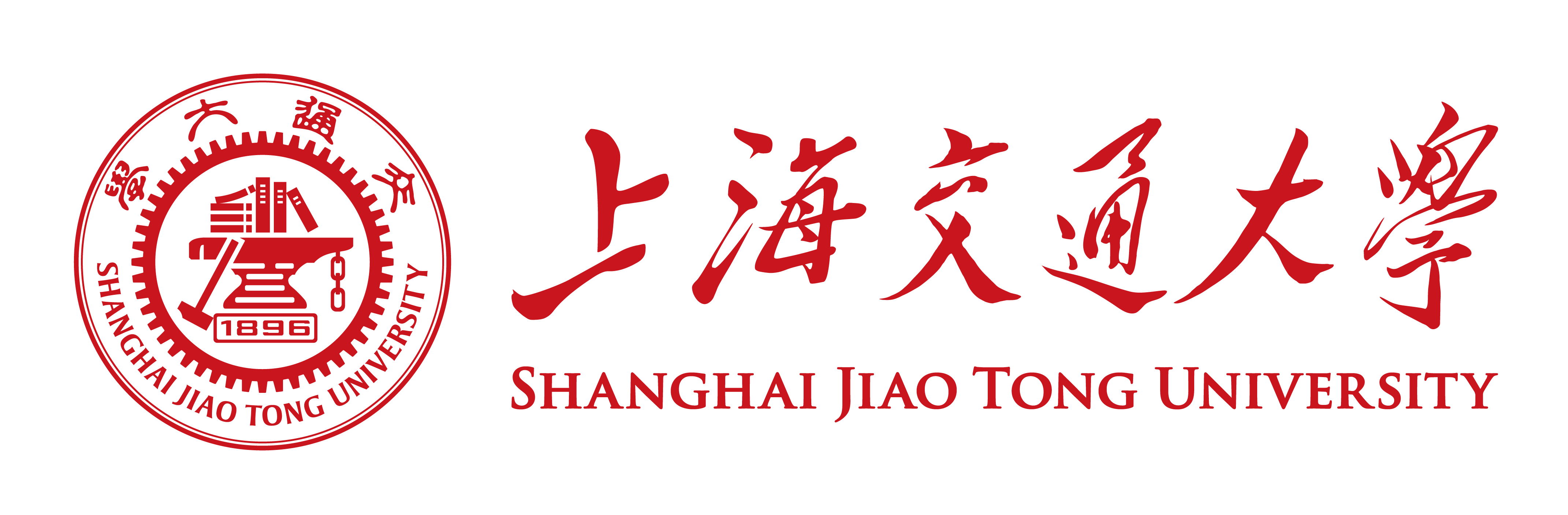}}%
}
\WNMTitleSpace
\maketitle
\par\addvspace{5pt}\noindent\begin{minipage}{\linewidth}
\centering
\begin{tikzpicture}
\definecolor{OvInk}{HTML}{172D3A}
\definecolor{OvCode}{HTML}{006D63}
\definecolor{OvPixel}{HTML}{AF411E}
\definecolor{OvPlan}{HTML}{604285}
\node[anchor=south west,inner sep=0pt,outer sep=0pt] (ov) at (0,0){\includegraphics[width=\linewidth]{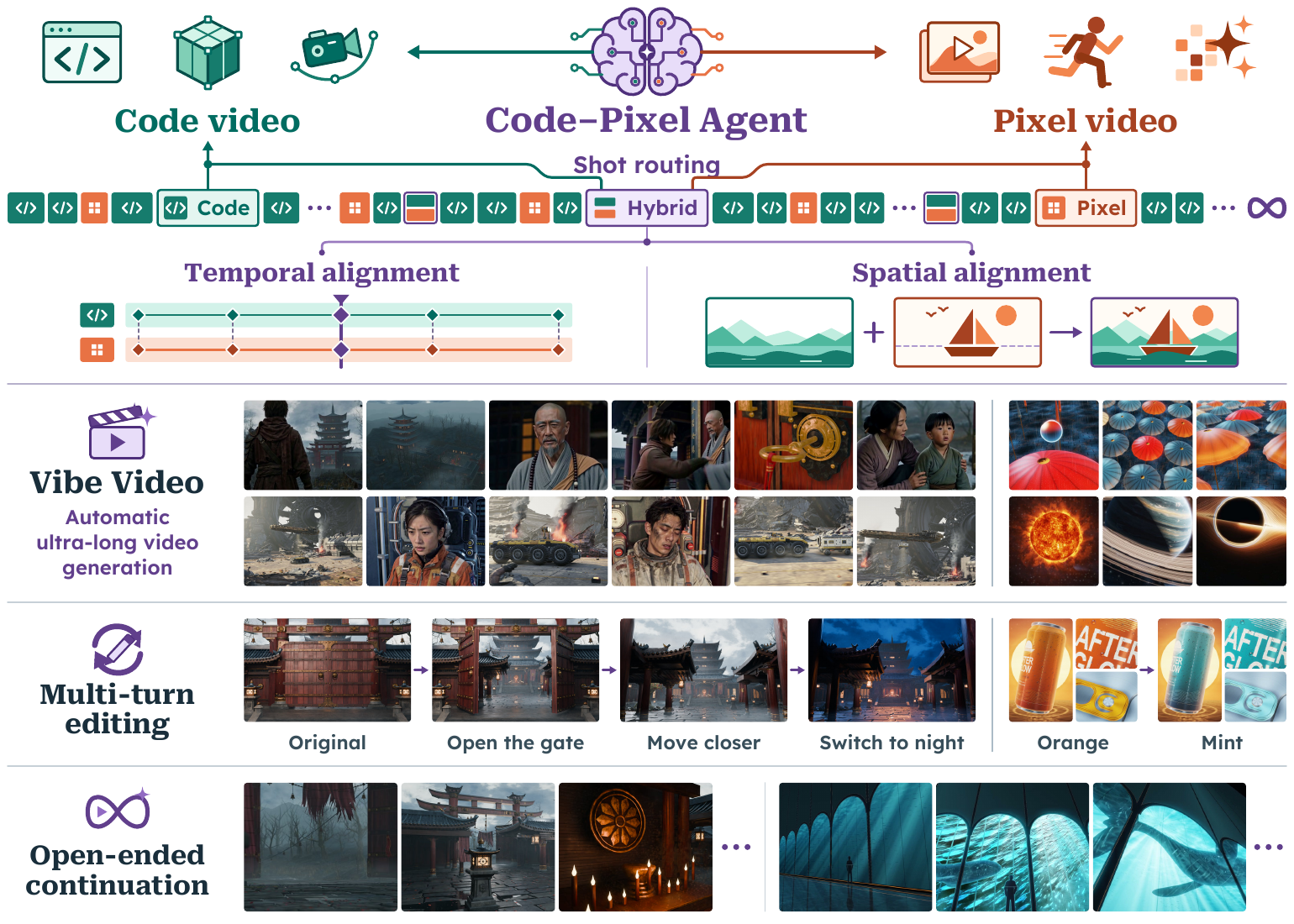}};
\begin{scope}[x={(ov.south east)},y={(ov.north west)}]
\fill[white] (.045,.850) rectangle (.957,.896);
\fill[white] (.008,.368) rectangle (.182,.498);
\fill[white] (.008,.194) rectangle (.182,.266);
\fill[white] (.008,.012) rectangle (.182,.096);
\tikzset{ovtitle/.style={align=center,inner sep=0pt,font=\rmfamily\bfseries\fontsize{11.2}{11.5}\selectfont,text=OvInk}}
\node[ovtitle,text=OvCode] at (.160,.870){Programmatic rendering};
\node[ovtitle,text=OvPlan] at (.500,.870){LLM planner};
\node[ovtitle,text=OvPixel] at (.839,.870){Video synthesis};
\node[ovtitle] at (.091,.434){Long-form\\generation};
\node[ovtitle] at (.091,.231){Multi-turn\\editing};
\node[ovtitle] at (.091,.056){Video\\continuation};
\end{scope}
\end{tikzpicture}\par
\captionof{figure}{\textbf{Spatiotemporal orchestration in Polyphony.} The LLM planner coordinates programmatic rendering (Code) and video synthesis (Pixel). Code and Pixel can collaborate through layer compositing, as shown here, or through rendered guidance for video synthesis. Shared scene state supports editing and continuation.}\label{fig:motivation}
\end{minipage}\par\addvspace{5pt}

\section{Introduction}\label{sec:intro}
\begingroup
\setlength{\parskip}{6pt plus .3pt minus .25pt}
\fontsize{10.35}{13.8}\selectfont
The goal of long-form video generation is to turn a creative brief into a coherent film that spans many scenes and can run far longer than a single generated clip. The system must autonomously plan and produce the shots, maintain the identities of recurring characters and places and carry the consequences of earlier events through the story. For filmmakers, questions of pacing, staging and narrative clarity often emerge only after viewing the first cut. Supporting multi-turn editing and open-ended continuation is therefore central to the task (\fig{motivation}). A local edit should leave unrelated actions intact, while a change to the story may require revisions many scenes later. A continuation must carry ongoing actions forward from the point where the previous cut ends.

Video diffusion models, including those built on diffusion transformers \citep{dit}, can synthesize detailed appearance and natural motion \citep{viddiff,cogvideox}. Sora~2 and Seedance can maintain recognizable subjects across cuts \citep{soratwo,seedance}, and Kling-MotionControl can transfer a performance from a reference video \citep{klingmotion}. Even a coherent take, however, can be difficult to revise. The same movement on screen can result from motion of the subject, the camera or both. The footage alone gives an editor no separate controls for these motions. World Narrative Model \citep{wnm} identifies the lack of explicit control over individual scene elements as a limitation of pixel sampling. We argue that the same representational issue limits reuse across shots and revisions. A longer video supplies more views of the scene, yet each view entangles geometry, appearance, motion and visibility. To reuse an object and edit its trajectory independently, a filmmaker may have to reconstruct both from their visible effects.

Code-based video generation offers a way to retain these controls. A coding agent can construct a scene, animate its objects and render the result by writing an executable program \citep{code2video,autovfx}. By defining object trajectories and camera paths separately, the agent can revisit a set and change the viewpoint while preserving the action. An explicit scene can also guide a video model through layout and motion cues (\citealp{wnm}; \citealp{cwm}; \citealp{worldmax}). Direct rendering poses a different challenge. Subtle facial expressions, the deformation of skin and fabric during contact and the appearance of fine textures under changing light all require detailed models of motion and materials. A program gives exact control over the variables it exposes. Its practical limit is the cost of modeling, animating and rendering the full range of motion and surface detail that a film demands.

We introduce \mbox{Polyphony}, an agentic system for \emph{spatiotemporal orchestration} of programmatic rendering (Code) and video synthesis (Pixel). Our key observation is that a shot can be too coarse a unit for editing and too narrow a unit for continuity. Two actions in one view may need independent timing, while several views of one event must agree on a single trajectory. \mbox{Polyphony} maintains a shared set of assets, a timeline, a scene graph and an event history across shots and revisions. A large language model (LLM) infers dependencies from the brief, identifies reusable assets and routes shots and layers to Code, Pixel or both (\fig{framework}). When rendered and synthesized layers share a view, spatial mappings and visibility masks align them, while separate clocks synchronize their actions at shared events. Guidance flows in both directions. A rendered view can establish the framing for a generated performance, and a gesture in that performance can determine the timing and direction of a subsequent simulation. An independent critic checks the cut and requests local repairs or replanning of affected shots.

Our experiments show that \mbox{Polyphony} combines Code's precise spatiotemporal control with Pixel's visual detail and natural motion. This coordination supports targeted revisions over multiple rounds and preserves continuity as filmmakers extend a sequence.
\par\endgroup

\section{Related work}
\begingroup\fontsize{10.35}{13.8}\selectfont\setlength{\parskip}{6pt plus .3pt minus .25pt}

\subsection{Pixel-based video generation}
Early work on video generation separated moving foregrounds from static backgrounds \citep{vgan}. Video diffusion models learn spatial detail and temporal variation jointly \citep{viddiff}, and diffusion transformers operate on latent patches \citep{dit}. Recent systems extend synthesis over time in several ways. Seedance supports native multi-shot generation \citep{seedance}, FIFO-Diffusion advances a queue of noisy frames \citep{fifo}, and LongLive allows the prompt to change during autoregressive generation \citep{longlive}.

Conditioning mechanisms give filmmakers control over motion and appearance during synthesis. VideoComposer \citep{composer} uses spatial cues and motion vectors, while MotionCtrl \citep{motionctrl} controls object and camera motion independently. Kling-MotionControl transfers a performance from a driving video \citep{klingmotion}, while StoryDiffusion shares appearance information across images \citep{story}.

Once a shot has been synthesized, an editor may need to change the timing of one action without disturbing another. Layered representations of existing footage let editors retime people independently, keep shadows attached to moving objects or propagate an edit across frames \citep{retime,omnimatte,atlases}. In \mbox{Polyphony}, the planner anticipates which actions may need independent timing and assigns them to separate layers before rendering or synthesis begins.

\subsection{Code-based video generation}
Executable programs serve two distinct roles in video production. In direct rendering, the program specifies the appearance and motion of elements in the final image. Code2Video renders educational animations from scripts \citep{code2video}, AutoVFX simulates effects in reconstructed scenes \citep{autovfx}, and VFXGen builds editable effects projects \citep{vfxgen}. ReelCodeBench examines how well coding agents can edit programs they reconstruct from videos \citep{reel}.

In generative rendering, a program can supply a structural guide for a video model. VideoCoCo renders a simulation as a draft for a video editing model \citep{videococo}. Video-Coder trains an agent to construct these drafts \citep{videocoder}, while CodeV trains a renderer to work with proxies of varying geometric detail \citep{codev}. Code World Model compiles evolving world state into a proxy video \citep{cwm}, and Film World Model renders multiple camera views of events on a shared timeline \citep{zuo26fwm}.

Our earlier work, World Narrative Model \citep{wnm}, gives filmmakers control over cameras, lighting and motion in an editable 3D scene. \mbox{Polyphony} extends this approach by deciding which elements to render or synthesize and which controls to retain for later shots and revisions. Rendered geometry and motion can guide video synthesis, while actions observed in synthesized footage can determine the timing and trajectories of subsequent renders.

\subsection{Agentic video generation}
Film production agents coordinate decisions across shots. VideoDirectorGPT plans recurring entities and layouts \citep{director}, FilmAgent distributes production tasks among virtual crew members \citep{filmagent}, and AdMuse Video draws on advertising practices to plan reusable projects \citep{admuse}.

Shared state can guide both the order of production and the content of later shots. WorldMax computes the overlap between visible foreground entities in a shared 3D world to determine which shots can run in parallel \citep{worldmax}. For video continuation, StateAgent predicts how the new prompt will change the current entity states and uses the predicted end frame to guide the next segment \citep{stateagent}.

Agents also use the results of intermediate checks to revise a production plan. GIVER checks interactions against storyboard requirements and guides repairs \citep{giver}. VibeVideoAgent compares rendered drafts across revisions \citep{vibe}, and CineCrew records continuity errors to guide local regeneration \citep{chen26cinecrew}. In \mbox{Polyphony}, the critic can trigger a change in how rendering and synthesis share a shot. If a generated performance misses a cue, the planner can retain the setting and assign the timed action to a program.
\par\endgroup

\section{Spatiotemporal orchestration}\label{sec:method}
\par\addvspace{5pt}\noindent\begin{minipage}{\linewidth}
\centering\includegraphics[width=\linewidth]{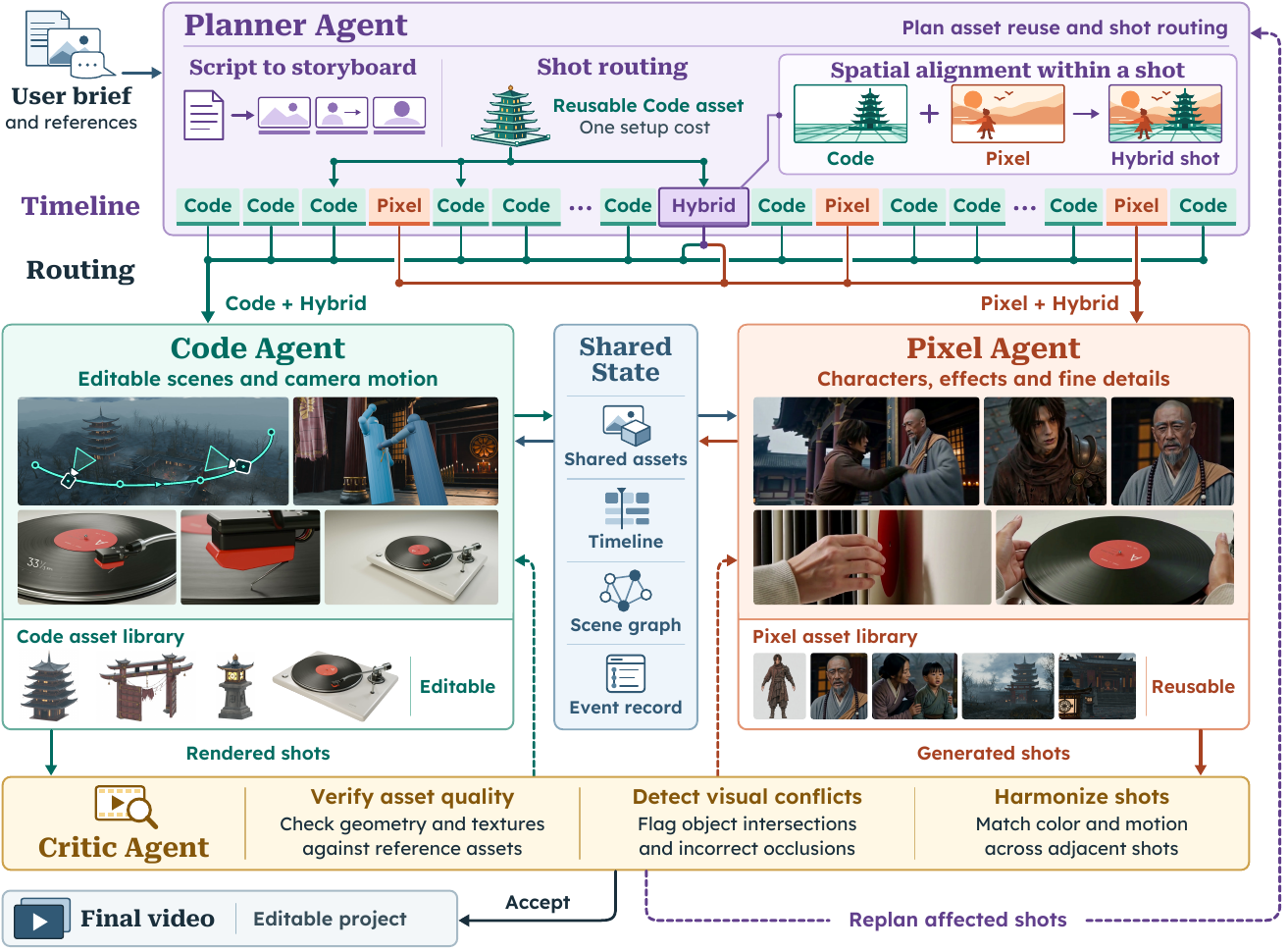}\par
\captionof{figure}{\textbf{From a brief to a film and an editable project.} The planner translates storyboard requirements into shot assignments and shared controls. The Code and Pixel agents coordinate their work through shared assets, a timeline, a scene graph and an event record. The critic checks the cut against the brief and can send affected shots back for replanning.}\label{fig:framework}\end{minipage}\par\addvspace{5pt}

\subsection{Problem formulation and shared state}\label{sec:state}
Long-form video creation is rarely a one-shot synthesis problem: filmmakers inspect an initial cut, refine staging, pacing or story outcomes across multiple rounds and extend finished sequences as the narrative develops. We therefore formulate controllable long-form video production as a sequential, multi-turn process driven by a series of user \emph{requests} $k=1,2,\dots,K$. Each request represents one creative turn in the lifecycle of a film and falls into one of three regimes:
\begin{itemize}
 \setlength{\itemsep}{2pt}\setlength{\parskip}{0pt}\setlength{\topsep}{2pt}
 \item \emph{Initial generation} ($k=1$, starting from an empty project $P_0=\emptyset$): producing a multi-shot film $V_1$ and its underlying editable project state $P_1$ from a creative brief.
 \item \emph{Multi-turn editing} ($k>1$, revision request): modifying targeted visual elements, event timings, viewpoints or narrative outcomes in $P_{k-1}$ while preserving unaffected shots, layers and assets.
 \item \emph{Video continuation} ($k>1$, extension request): appending new scenes or continuing an action in progress beyond the end of $V_{k-1}$ while freezing and preserving every previously delivered frame.
\end{itemize}

At request $k$, the system takes a creative brief $B_k$ and the persisted project state $P_{k-1}$ from the previous turn, and produces a rendered film delivery $V_k$ together with the updated editable project $P_k$ (\fig{framework}):
\begin{equation}
 (B_k,P_{k-1}) \longmapsto (V_k,P_k),\qquad
 P_k=(\mathcal A_k,\mathcal T_k,\mathcal G_k,\mathcal E_k).
 \label{eq:project}
\end{equation}
Here $B_k$ specifies the natural-language script or revision instruction, optional visual references (such as character portraits, product prints or style stills) and delivery constraints (target duration, frame rate and any prefix or elements that must remain fixed). After inspecting $V_k$, the creator can submit a follow-up request $B_{k+1}$ that builds directly on $P_k$ rather than restarting from flattened pixels.

\begingroup\fontsize{10.1}{12.4}\selectfont\setlength{\parskip}{2.9pt}
The editable project state $P_k$ consists of four versioned components.\par\nopagebreak[4]
\topic{Shared assets ($\mathcal A_k$)}
A versioned repository of reusable programmatic and synthesized media, including 3D meshes, procedural sets, camera rigs, rendered motion or layout guides, reference stills, generated video takes, foreground visibility mattes and audio stems. Versioning allows later requests to reuse, branch or composite prior assets without overwriting earlier deliveries.

\topic{Timeline ($\mathcal T_k$)}
A structured multi-track schedule mapping each storyboard shot $i$ to its film interval $I_i=[t^{\mathrm{start}}_i,t^{\mathrm{end}}_i)$, active camera binding, ordered layer stack $L_i$, pixel-origin tag (\texttt{code}, \texttt{pixel} or \texttt{hybrid}) and per-layer source-time clocks and audio stems.

\topic{Scene graph ($\mathcal G_k$)}
An explicit 3D spatial representation relating scene sets, props, movable objects and camera transforms in a common coordinate frame. Decoupling object trajectories from camera paths lets the system revisit a location from a new angle without altering the underlying physical action.

\topic{Event record ($\mathcal E_k$)}
A structured log linking narrative and physical events to their participants, source and film timestamps and discrete state outcomes (such as whether a shot is scored or which destination the driver selects). Because multiple shots and viewpoints can bind to the same record in $\mathcal E_k$, changing a camera preserves the shared event, whereas changing an event's outcome propagates consistently to downstream shots much later in the film.

The agents use this shared state to plan and execute each new request, then check the resulting cut against the events, timing and spatial relationships that must carry over from earlier work.

\subsection{LLM-based planning and shot routing}\label{sec:routing}\label{sec:execution}
Given $B_k$ and $P_{k-1}$, the LLM translates the creative brief into a storyboard and an execution plan. It inspects the assets $\mathcal A_{k-1}$ and scene graph $\mathcal G_{k-1}$ to identify reusable sets, trajectories and takes. For a revision, it determines what to change, which shots and layers depend on the edit and what must remain intact. It then allocates the available takes across shots. When several shots revisit a location, the system can build a single 3D set and render it from multiple viewpoints.

\topic{Routing by creative intent}
Guided by production planning and genre-specific instructions (Appendix~\ref{app:skills}), the LLM selects a production method for each shot or layer (\fig{routing}):
\begin{itemize}
 \setlength{\itemsep}{2pt}\setlength{\parskip}{0pt}\setlength{\topsep}{2pt}
 \item \emph{Programmatic rendering (Code)} is favored for deterministic trajectories, crisp lettering and UI state, multi-view geometric consistency and explicit narrative state changes.
 \item \emph{Video synthesis (Pixel)} is favored for fine surface detail, subtle facial expression and natural contact or soft-body deformation (e.g., skin, fabric and fluids).
 \item \emph{Joint use of Code and Pixel} takes two forms. A render can guide video synthesis, or independently timed layers from both engines can be composited in a single shot.
\end{itemize}
In \emph{After Glow}, a beverage commercial, the opening shot shows a rendered can against a synthesized coastline. The film cuts to a generated close-up of a finger lifting the pull-tab, then returns to the rendered product (\fig{routing}, top). In the aquarium sequence of \emph{After Hours}, Pixel supplies the shoal and Code supplies the whale and gallery, allowing the compositor to match the fish to the light passing through the arched windows (\fig{routing}, middle).

\topic{Executable shot plan}
For each shot $i$, the LLM produces a machine-checkable specification recording its interval $I_i$ on $\mathcal T_k$, camera binding, ordered layer stack $L_i$, guidance inputs, dependency list \texttt{requires}, shared variables and visual verification criteria \texttt{check}. To keep provenance unambiguous, the \texttt{source} field records the origin of the visible pixels: \mbox{\texttt{source = code}} for a direct render, \mbox{\texttt{source = pixel}} for a fully synthesized shot (even when steered by a rendered guide) and \mbox{\texttt{source = hybrid}} only when the final frame composites visible layers from both engines.

\topic{Trial production and replanning}
The system runs a short \emph{trial} on the interval most likely to expose a problem, such as a precisely timed interaction or a cut between venues. If the trial reveals a mismatch in framing or timing, the LLM revises the assignment. For example, it can retain a synthesized background and use Code to control when foreground actors and props make contact.

\fontsize{10.1}{12.55}\selectfont\setlength{\parskip}{3.1pt}

\begingroup
\setlength{\parskip}{4.1pt}
\setlength{\abovedisplayskip}{7pt}
\setlength{\belowdisplayskip}{7pt}
\setlength{\abovedisplayshortskip}{6pt}
\setlength{\belowdisplayshortskip}{6pt}
\subsection{Bidirectional Code and Pixel execution}\label{sec:generation}
The planner organizes related shots into production \emph{groups} that share assets, scene state or execution requirements. Explicit \texttt{requires} dependencies between groups form a directed acyclic graph (DAG), allowing independent groups to execute in parallel. Groups sharing a trajectory read a single motion record. Two specialized agents execute the plan:
\begin{itemize}
 \setlength{\itemsep}{2pt}\setlength{\parskip}{0pt}\setlength{\topsep}{2pt}
 \item The \emph{Code Agent} writes, tests and executes programmatic scene scripts (e.g., Blender, Unity or Python compositing programs) that update $\mathcal G_k$, render camera views, layers or motion guides and register outputs in $\mathcal A_k$.
 \item The \emph{Pixel Agent} retrieves visual references or invokes video synthesis, registers resulting takes in $\mathcal A_k$ and records observed action timings and spatial anchors in $\mathcal E_k$. The system verifies the source file and frame index of each observation before passing it to downstream groups.
\end{itemize}

\par\addvspace{5pt}\noindent\hspace*{.032\linewidth}\begin{minipage}{.936\linewidth}\par\addvspace{5pt}\noindent\begin{minipage}{\linewidth}
\centering\includegraphics[width=\linewidth]{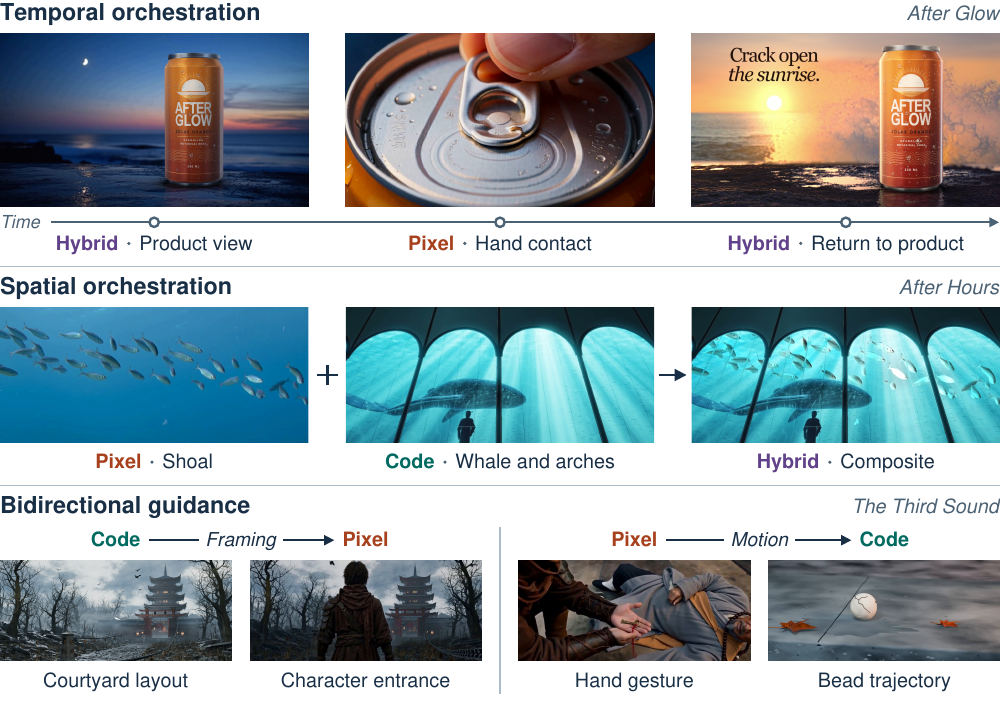}\par
\captionof{figure}{\textbf{Spatiotemporal orchestration of Code and Pixel.} In \emph{After Glow}, a synthesized close-up links two shots of a rendered can and its reflection against a synthesized coastline. In \emph{After Hours}, the rendered whale and arches occlude the generated shoal. In \emph{The Third Sound}, the rendered courtyard frames the synthesized entrance, and the actor's gesture guides the rendered bead's motion across the cut at 111~s.}\label{fig:routing}\end{minipage}\par\addvspace{5pt}\end{minipage}\par
\topic{Bidirectional production order}
Guidance between Code and Pixel flows in both directions. In the martial arts film \emph{The Third Sound}, a rendered courtyard establishes the framing for a synthesized character entrance (\emph{Code~$\to$~Pixel}, \fig{routing}, bottom left). Later, a gesture in the synthesized footage determines the initial direction and speed of a rendered bead, shaping its bounce and the timing of its impact sound (\emph{Pixel~$\to$~Code}, \fig{routing}, bottom right). Once all groups finish, the system assembles the shots and audio stems on the timeline $\mathcal T_k$.

\subsection{Spatiotemporal alignment}\label{sec:temporal}\label{sec:spatial}
Hybrid shots and multi-turn edits require precise synchronization across independently generated visual layers and audio stems.

\topic{Event clocks}
For each layer in $L_i$ and each associated audio stem, let $\ell$ index the source and $I_{i\ell}\subseteq I_i$ denote its active interval. At unit speed, $\tau_{i\ell}(t)=t-b_{i\ell}$ maps film time $t$ to source time. Aligning an event in $\mathcal E_k$ observed at source time $u$ to a required film time $t_e$ sets the offset $b_{i\ell}=t_e-u$. To delay a coupled subset of layers and audio stems $D$ by $\delta$ without disturbing co-occurring actions, the system updates only their entries in $\mathcal T_k$:
\begin{equation}
 (I'_{i\ell},\tau'_{i\ell}(t))=
 \begin{cases}
  ((I_{i\ell}+\delta)\cap I_i,\ \tau_{i\ell}(t-\delta)),& \ell\in D,\\
  (I_{i\ell},\ \tau_{i\ell}(t)),& \ell\notin D ,
 \end{cases}\label{eq:time}
\end{equation}
where $I+\delta$ translates a half-open interval. The layers in $D$ and their paired audio stems shift together. Until they become active, the underlying layers remain visible and the other audio stems continue on their original timelines.

\topic{Spatial correspondence and programmatic compositing}
For each visible layer $\ell$, a spatial mapping $W_{i\ell}(x,t)$ maps output pixel $x$ to source image $X_{i\ell}\in\mathcal A_k$, while an aligned alpha matte $a_{i\ell}(x,t)$ controls visibility. Starting from an opaque base $Y_{i,0}$, straight RGB values are composited back to front \citep{porter}:
\begin{equation}
 Y_{i,\ell}(x,t)=a_{i\ell}(x,t)\,X_{i\ell}\!\left(W_{i\ell}(x,t),\tau'_{i\ell}(t)\right)
 +(1-a_{i\ell}(x,t))\,Y_{i,\ell-1}(x,t),
 \label{eq:composite}
\end{equation}
retaining $Y_{i,\ell-1}$ outside the layer's active interval or spatial domain. The Code Agent constructs the spatial mappings $W_{i\ell}$ and visibility masks $a_{i\ell}$ for each shot according to camera motion and scene geometry. For static views, it can align layers by cropping and scaling and refine foreground masks through empty-frame differencing. In \emph{After Hours}, the agent aligns the generated shoal with the gallery view. As the whale swims behind the arched windows, the rendered whale and window frames determine which parts of the shoal remain visible (\fig{routing}, middle).

\endgroup
\subsection{Critic-guided verification and replanning}\label{sec:turns}
Before any delivery $V_k$ is released, an independent Critic Agent inspects the assembled cut in a fresh session given the brief $B_k$, reference assets and requested changes. Its audit covers three classes of invariants: (1) asset and geometric fidelity against $\mathcal A_k$, (2) intra-shot occlusion, contact and motion smoothness, and (3) cross-cut color, lighting and narrative-decision consistency (such as verifying that a recorded user decision persists across an intervening cutaway; Section~\ref{sec:editing}, \fig{editing}).

\topic{Evidence-driven coarse-to-fine diagnosis}
The critic begins with uniform samples across the cut and around shot boundaries, then selectively requests consecutive frames, enlarged spatial crops, earlier versions or underlying project records ($\mathcal G_k$, $\mathcal E_k$ and script excerpts) whenever a constraint is ambiguous. This coarse-to-fine protocol lets the critic pinpoint subtle spatial or temporal violations---such as a misaligned multi-object crossing---without inspecting every frame upfront.

\topic{Local repair and replanning}
The critic uses the diagnosis to choose between two responses.
\begin{itemize}
 \setlength{\itemsep}{2pt}\setlength{\parskip}{0pt}\setlength{\topsep}{2pt}
 \item \emph{Local repair} is selected when the required action is already present in the source media and the defect can be isolated spatially or temporally. In \emph{City}, two trains must meet near the midpoint of a bridge outside a restaurant window just as a diner lifts the noodles to their highest point. The critic finds that they meet too far from the center of the bridge. At the exact midpoint, the noodles would hide both train noses from the restaurant camera. The Code Agent selects a nearby crossing point that keeps both headlights visible at the same instant.
 \item \emph{Replanning} is triggered when the assigned source cannot satisfy the constraint. The critic returns the affected shots to the Planner Agent, which may alter source routing (\texttt{code}/\texttt{pixel}/\texttt{hybrid}), layer decomposition or production order.
\end{itemize}
In both cases, the scheduler re-executes only the targeted groups, readers of modified state and their downstream dependents, updating minimal frame intervals. A fresh critic pass verifies the revised cut against both the new brief and preserved constraints before releasing $(V_k,P_k)$.

\par\endgroup

\begingroup\fontsize{10.1}{12.55}\selectfont\setlength{\parskip}{3.1pt}
\section{Experiments}\label{sec:experiments}
We examine how \mbox{Polyphony} coordinates scene elements and actions across shots, supports successive edits to a film and continues unfinished actions beyond the original cut. We then compare its results with those of single-modality baselines and its editing workflow with that of a general-purpose coding agent.

\subsection{Experimental setup}\label{sec:setup}
\topic{Models, engines and agent configuration}
The Planner, Code, Pixel and Critic agents use GPT-6.3~Astra and a library of 19 production skills (Appendix~\ref{app:skills}). Each Critic review starts in a fresh session with sampled frames, reference assets and project records. We use Blender, Unity, GLSL and Python for rendering and compositing, \mbox{TRELLIS.2} \citep{trellis2} for reusable meshes and MiniMax~H3 \citep{minimaxh3} for video synthesis.

\topic{Frame rates} The basketball dunk and broadcast use separate 60~fps timelines. All other \mbox{Polyphony} productions run at 24~fps.
\par\endgroup

\begingroup\fontsize{10.1}{12.55}\selectfont\setlength{\parskip}{3.1pt}
\subsection{Long-form video generation}\label{sec:longform}\label{sec:applications}\label{sec:narrative}
\definecolor{NFcode}{HTML}{006C60}
\definecolor{NFpixel}{HTML}{A33C19}
\definecolor{NFink}{HTML}{1D3958}
\definecolor{NFgray}{HTML}{425664}
\newcommand{\nfLabel}[2]{{\sffamily\fontsize{8}{9.5}\selectfont\bfseries\color{#1}#2}}
\newcommand{\nfPara}[1]{\par\noindent{\sffamily\bfseries\color{NFink}#1.}\enspace\ignorespaces}
\captionsetup{hypcap=false,skip=5pt,singlelinecheck=false}
\newcommand{\nfCap}[2]{\captionof{figure}{#2}\label{fig:narrative-#1}}
\newenvironment{nfFigure}{\par\noindent\begin{minipage}{\linewidth}\setlength{\parskip}{0pt}}{\end{minipage}\par}

\topic{Reusable sets and multi-camera staging}
Long-form production requires recurring locations, objects and characters to remain consistent across changes in viewpoint and action. In \emph{Sci-Fi Sequence} (\fig{longform}, top), the asset library combines a procedural truck with five TRELLIS.2 meshes, including the carrier hull and wreckage. The shared set preserves their relative positions across camera changes, while portrait references keep the cast recognizable across expressions. The truck's lights fold down in a close-up and remain folded in the subsequent wide shot as the vehicle passes under a beam.

In \emph{The Third Sound} (\fig{longform}, middle), the camera moves out from beneath the eaves to reveal the steps, gate and tower. A second camera on the same set places a lantern in the foreground. The rendered view guides the synthesis of the character's entrance.

\topic{Separating action, camera and venue}
In \emph{Basketball} (\fig{longform}, bottom), three cameras capture the same dunk from broadcast, first-person and rim-level viewpoints. All three views share the same player and ball trajectories. We then hold the action and camera path fixed and move the dunk between an indoor arena, a sunlit park and a seaside court at sunset. Unity integrates H3-generated spectators into the arena and a moving H3 ocean texture into the seaside scene. The park uses a procedural court and sky.

\par\addvspace{5pt}\noindent\hspace*{.016\linewidth}\begin{minipage}{.968\linewidth}\setlength{\parskip}{0pt}
\scenerowheader[pillbg]{pillfg}{Sci-Fi Sequence}{Reusable assets, shared set and cast references across shots}
\begin{minipage}[c]{.232\linewidth}\centering
\includegraphics[width=.49\linewidth]{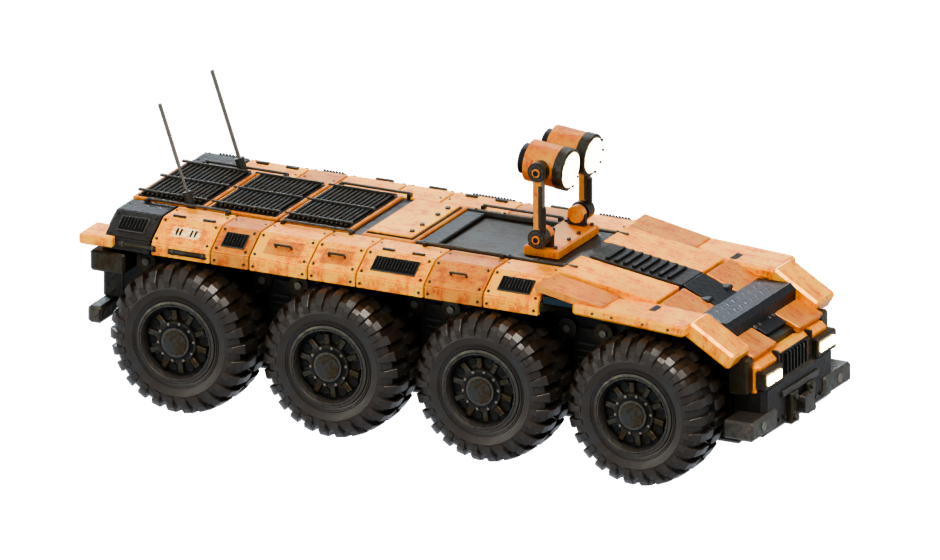}\hfill\includegraphics[width=.49\linewidth]{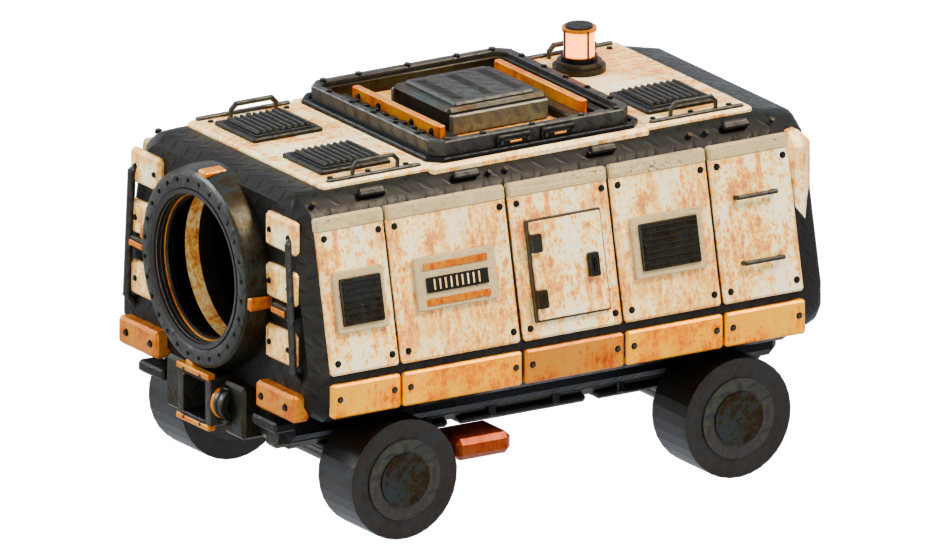}\par\vspace{1.6pt}
\includegraphics[width=.49\linewidth]{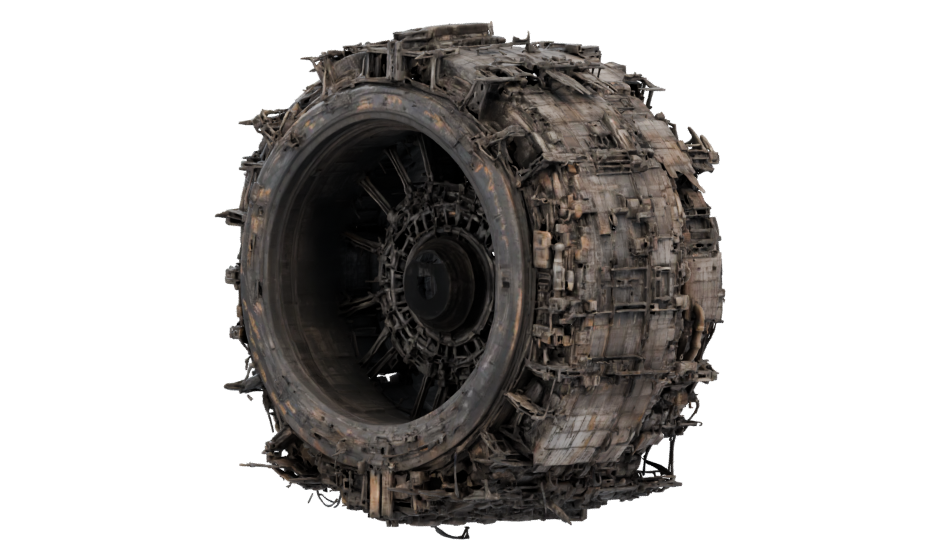}\hfill\includegraphics[width=.49\linewidth]{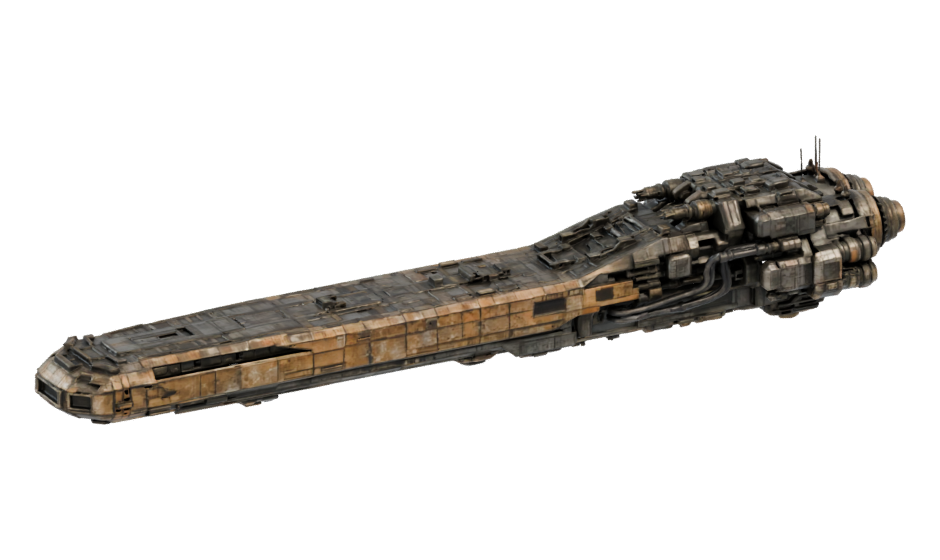}
\end{minipage}\hfill
\begin{minipage}[c]{.253\linewidth}\includegraphics[width=1\linewidth]{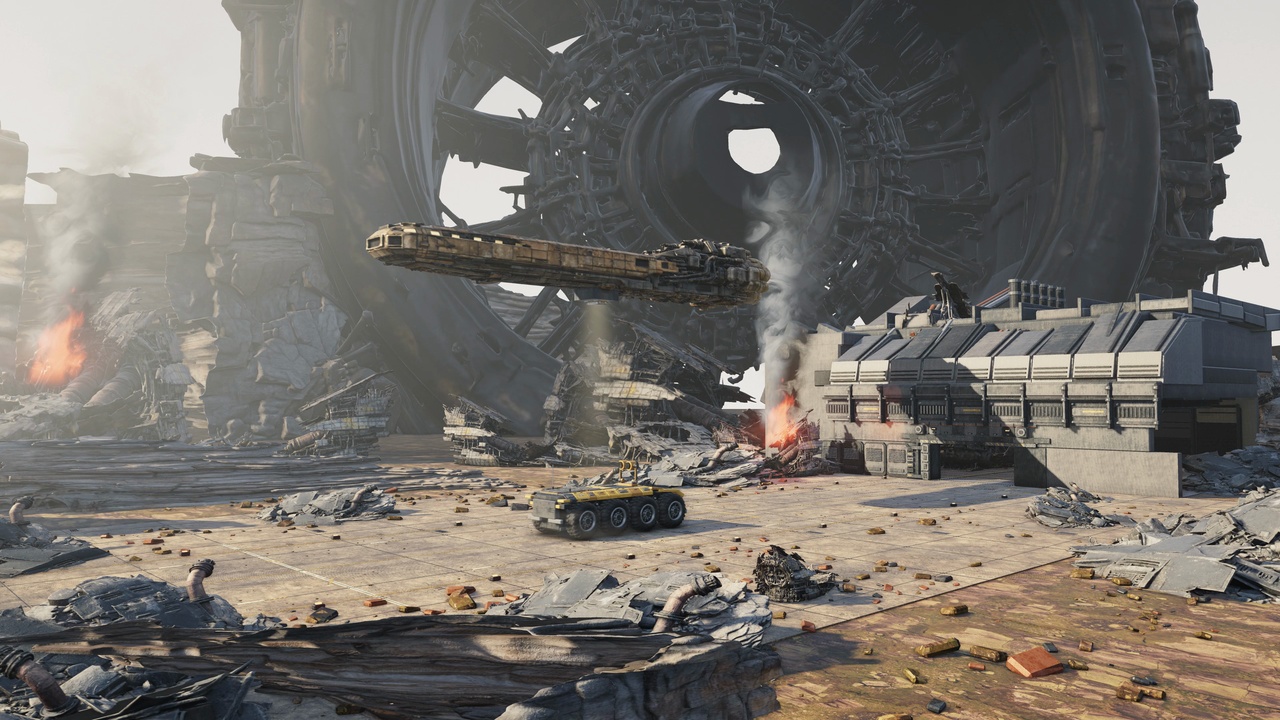}\end{minipage}\hfill
\begin{minipage}[c]{.275\linewidth}\includegraphics[width=.49\linewidth]{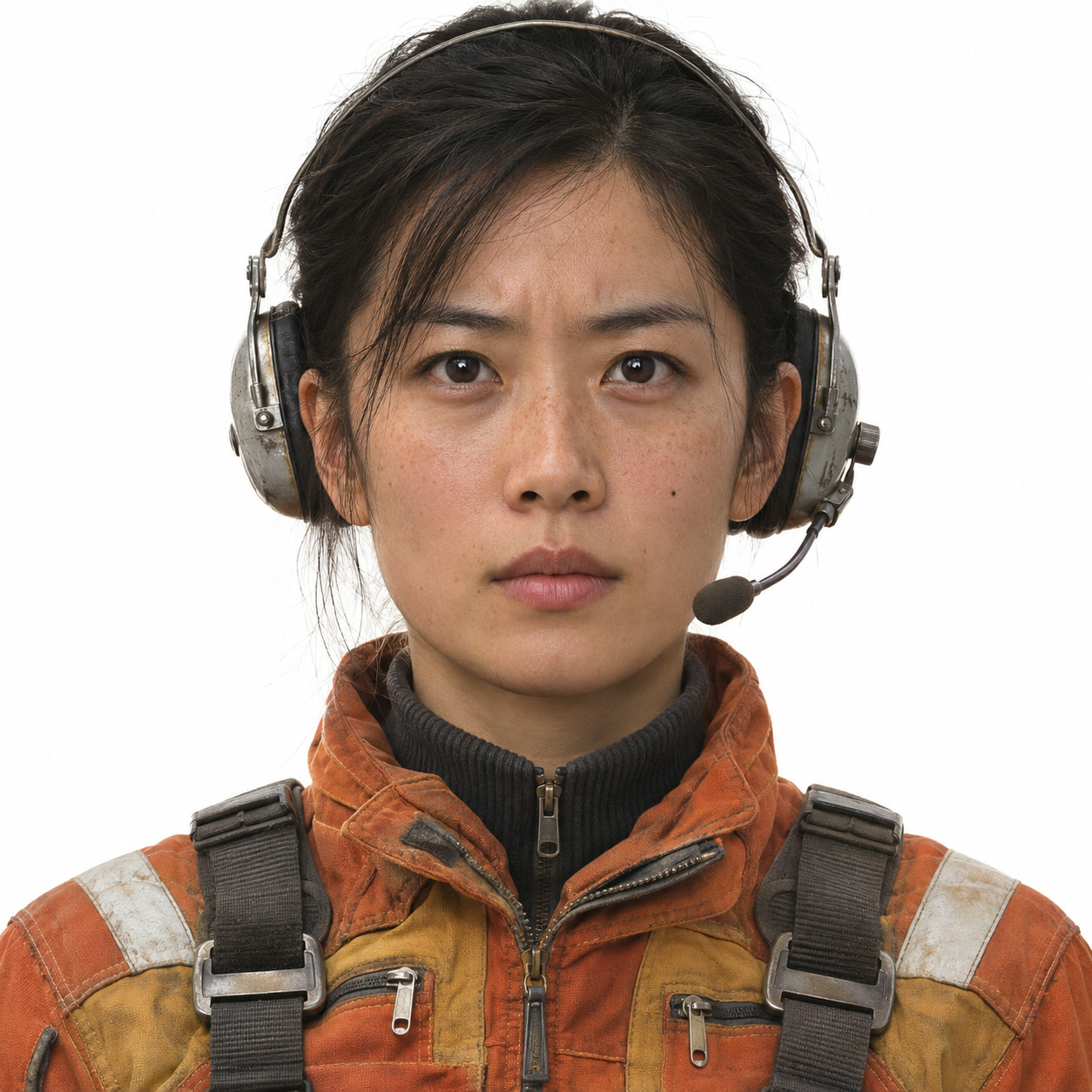}\hfill\includegraphics[width=.49\linewidth]{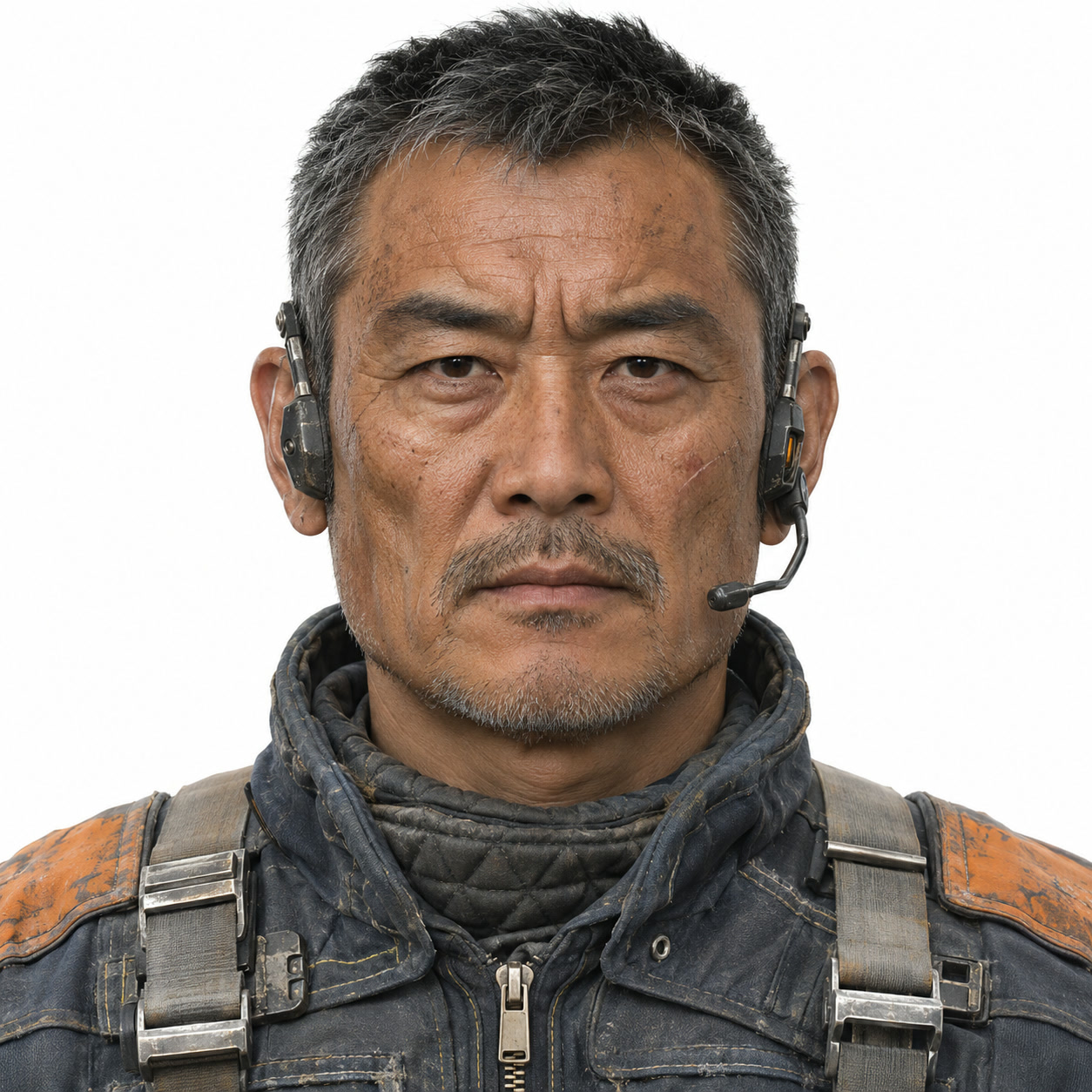}\end{minipage}\hfill
\begin{minipage}[c]{.216\linewidth}\includegraphics[width=1\linewidth]{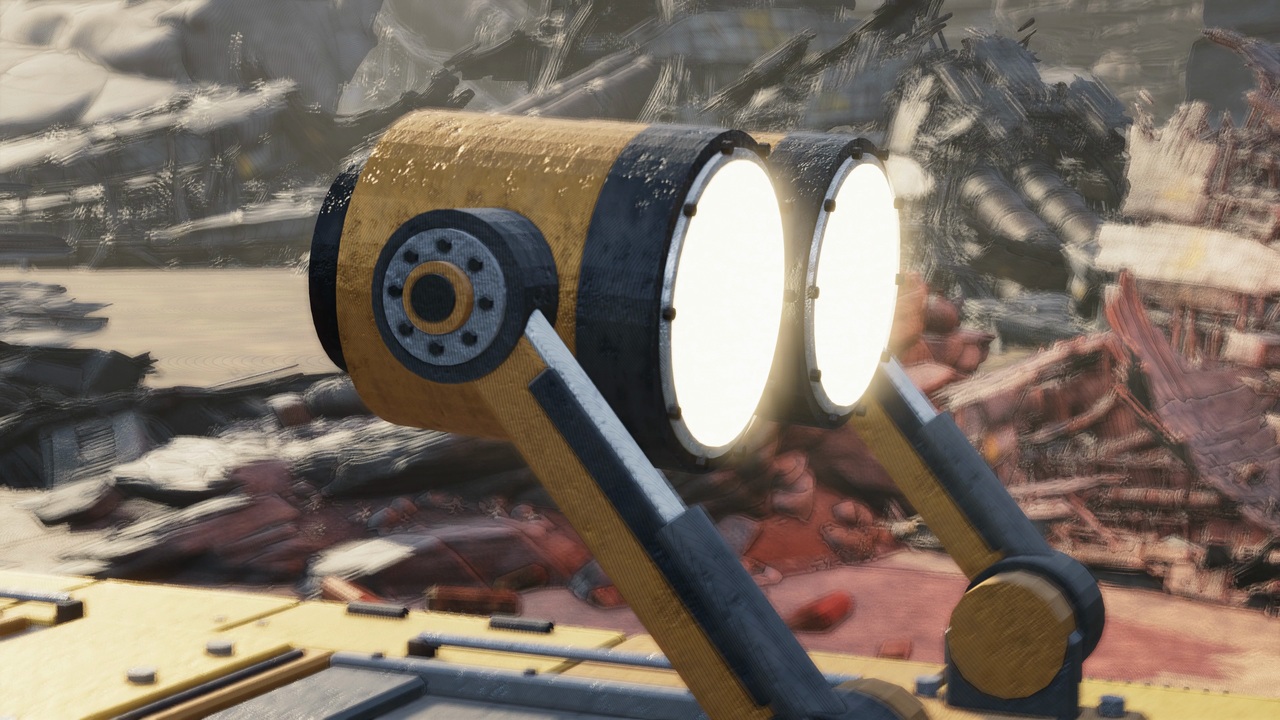}\par\vspace{2pt}\includegraphics[width=1\linewidth]{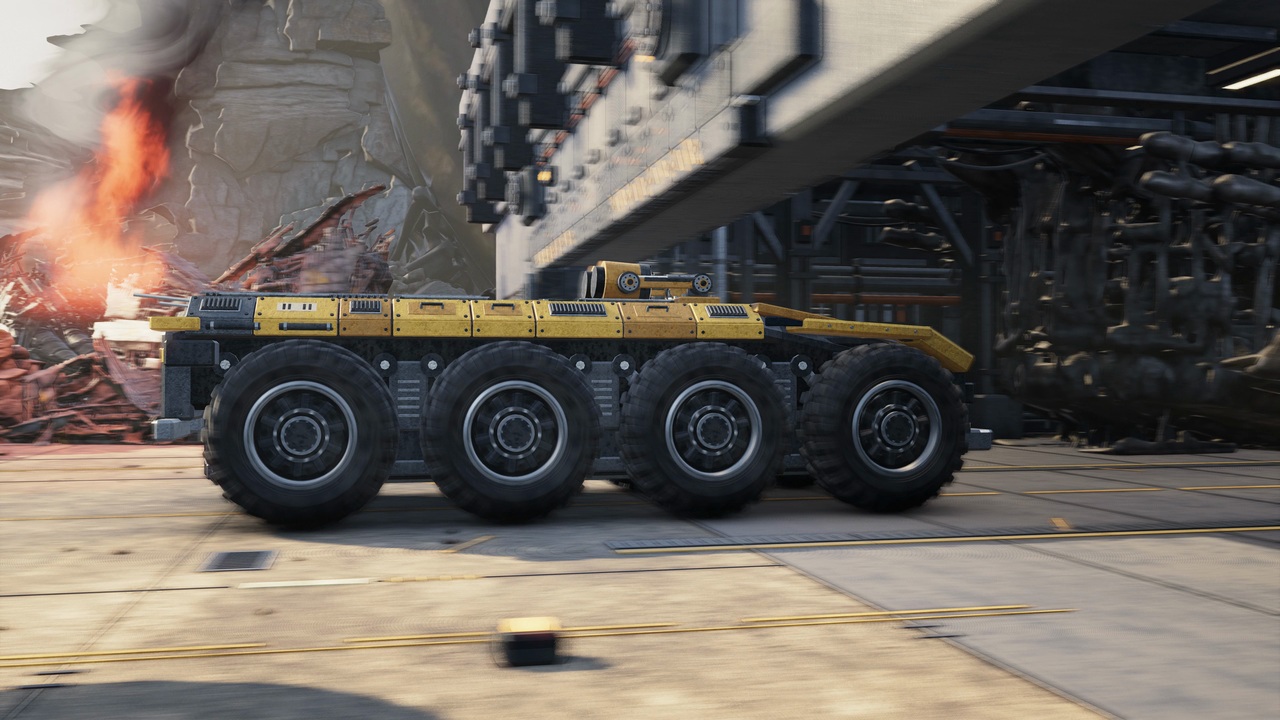}\end{minipage}\par\vspace{2pt}
\makebox[.232\linewidth]{\nfLabel{NFcode}{3D assets}}\hfill
\makebox[.253\linewidth]{\nfLabel{NFink}{Shared virtual set}}\hfill
\makebox[.275\linewidth]{\nfLabel{NFpixel}{Cast references}}\hfill
\makebox[.216\linewidth]{\nfLabel{NFink}{Consecutive shots}}\par\vspace{5pt}

\scenerowheader[pillcodebg]{pillcodefg}{The Third Sound}{Virtual camera planning on one shared courtyard set}
\begin{minipage}[c]{.365\linewidth}
\begin{tikzpicture}[inner sep=0pt,outer sep=0pt]
\node[anchor=south west] at (0,0){\includegraphics[width=1\linewidth]{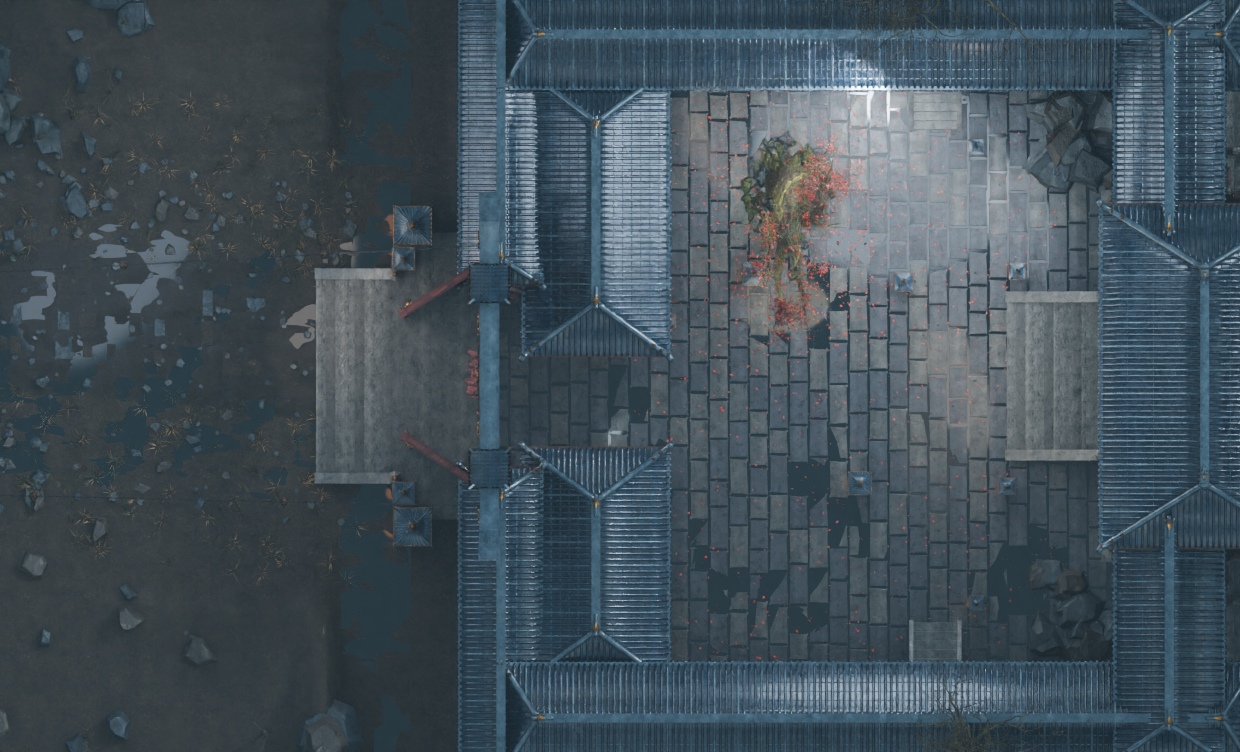}};
\begin{scope}[x=\linewidth,y=.60645\linewidth]
\draw[black!60,line width=3pt] plot[smooth] coordinates {(.122947,.563527)(.180624,.547686)(.25207,.523785)(.30911,.505063)(.350271,.492562)(.397753,.480416)(.424582,.474327)(.478071,.463151)(.542108,.467565)(.621087,.501612)(.694316,.519232)};
\draw[white,line width=1.4pt] plot[smooth] coordinates {(.122947,.563527)(.180624,.547686)(.25207,.523785)(.30911,.505063)(.350271,.492562)(.397753,.480416)(.424582,.474327)(.478071,.463151)(.542108,.467565)(.621087,.501612)(.694316,.519232)};
\draw[cyan!60!white,line width=2.1pt] plot[smooth] coordinates {(.30911,.505063)(.350271,.492562)(.397753,.480416)(.424582,.474327)(.478071,.463151)(.542108,.467565)};
\foreach \x/\y in {.122947/.563527,.694316/.519232}
\filldraw[fill=NFink,draw=white,line width=.7pt] (\x,\y) circle[radius=2.6pt];
\foreach \x/\y in {.30911/.505063,.542108/.467565}
\filldraw[fill=NFcode,draw=white,line width=.8pt] (\x,\y) circle[radius=3.3pt];
\node[anchor=south,text=white,fill=NFcode,inner sep=2pt,font=\sffamily\bfseries\footnotesize] at (.30911,.565){In};
\node[anchor=north,text=white,fill=NFcode,inner sep=2pt,font=\sffamily\bfseries\footnotesize] at (.542108,.405){Out};
\end{scope}
\end{tikzpicture}
\end{minipage}\hfill
\begin{minipage}[c]{.306\linewidth}
\includegraphics[width=1\linewidth]{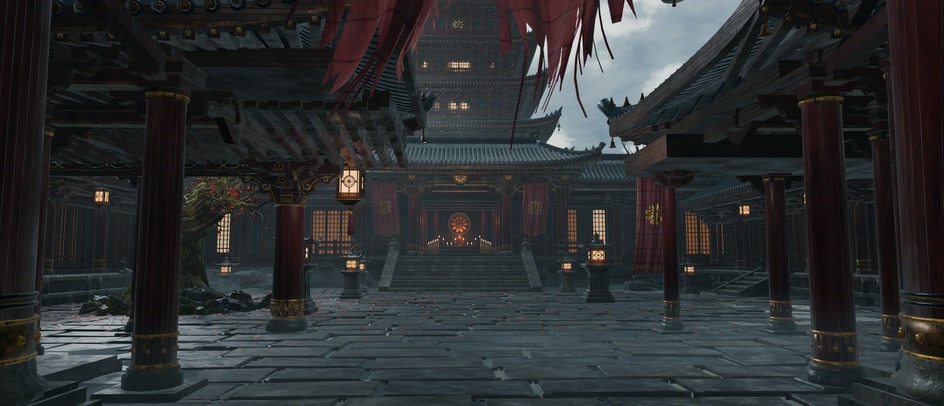}\par\vspace{2.5pt}\includegraphics[width=1\linewidth]{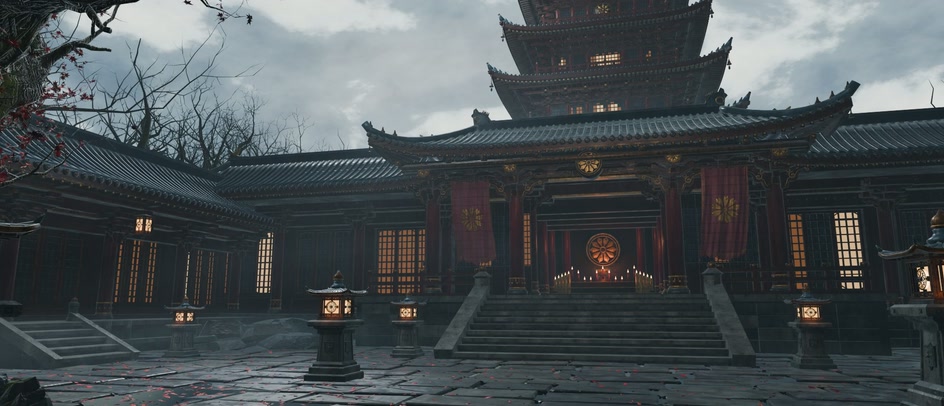}
\end{minipage}\hfill
\begin{minipage}[c]{.306\linewidth}
\includegraphics[width=1\linewidth]{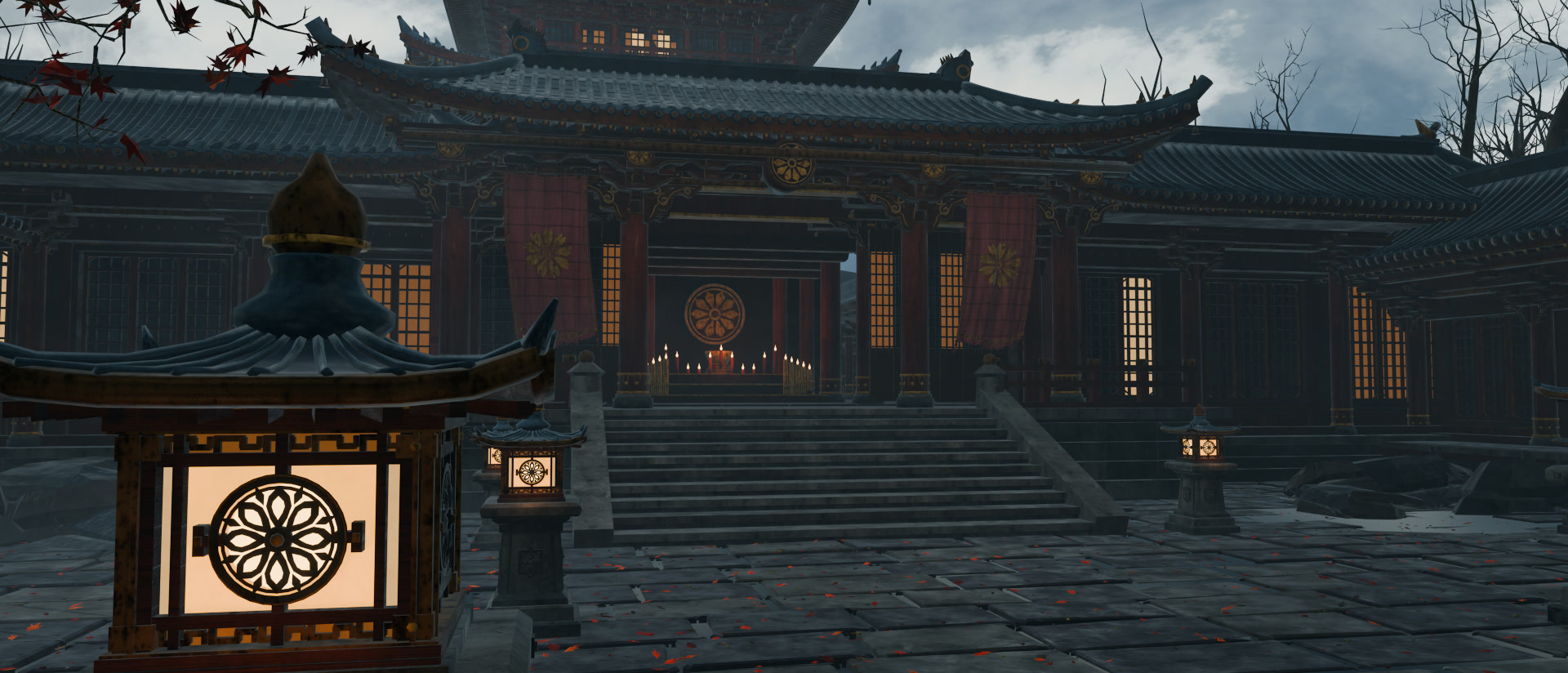}\par\vspace{2.5pt}\includegraphics[width=1\linewidth]{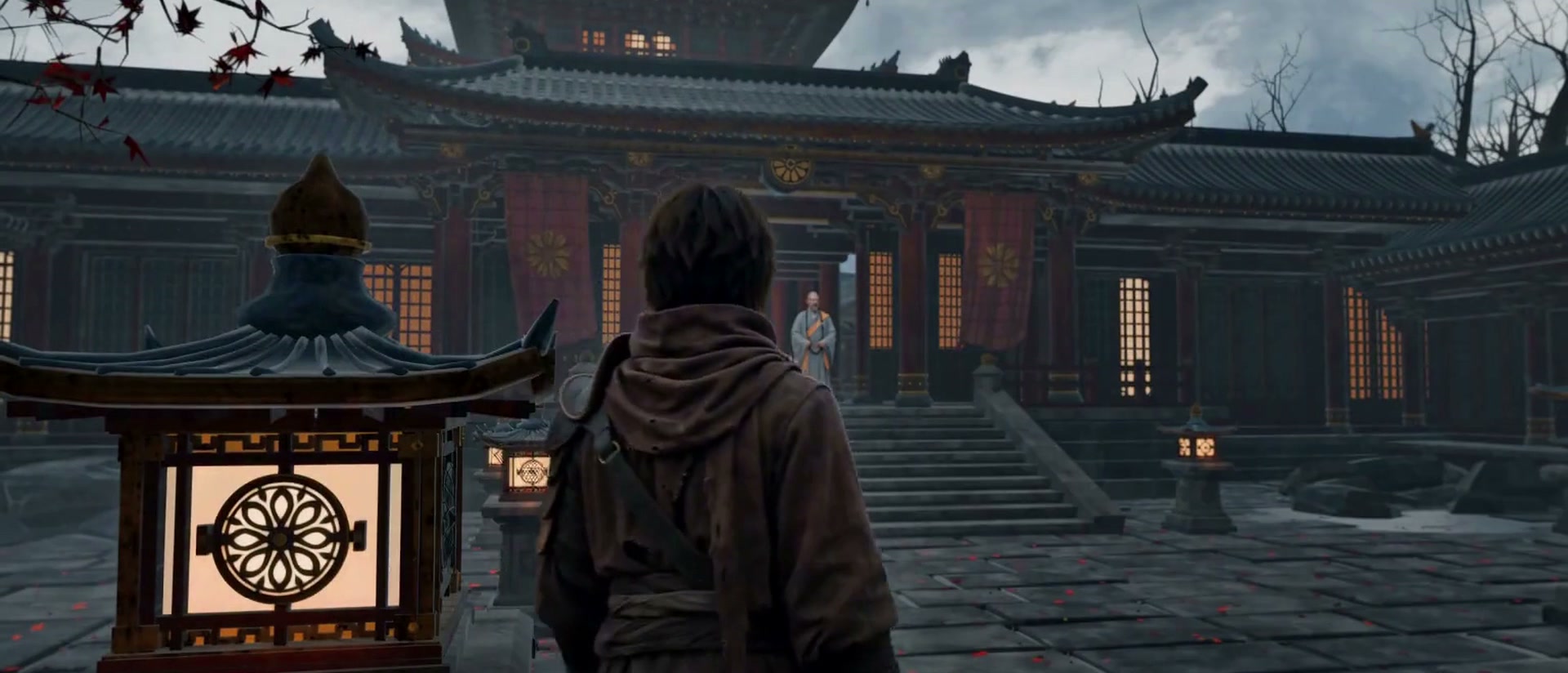}
\end{minipage}\par\vspace{2.5pt}
\makebox[.365\linewidth]{\nfLabel{NFink}{Camera path}}\hfill
\makebox[.306\linewidth]{\nfLabel{NFcode}{Selected camera move}}\hfill
\makebox[.306\linewidth]{\nfLabel{NFpixel}{Alternate coverage}}\par\vspace{4.5pt}

\scenerowheader[pillpixelbg]{pillpixelfg}{Basketball}{One dunk across cameras and venues}
\setlength{\tabcolsep}{0pt}
\begin{tabular*}{\linewidth}{@{\extracolsep{\fill}}ccc@{}}
\nfLabel{NFink}{Broadcast}&\nfLabel{NFink}{First person (Orange 5)}&\nfLabel{NFink}{Rim camera}\\[1pt]
\includegraphics[width=.329\linewidth]{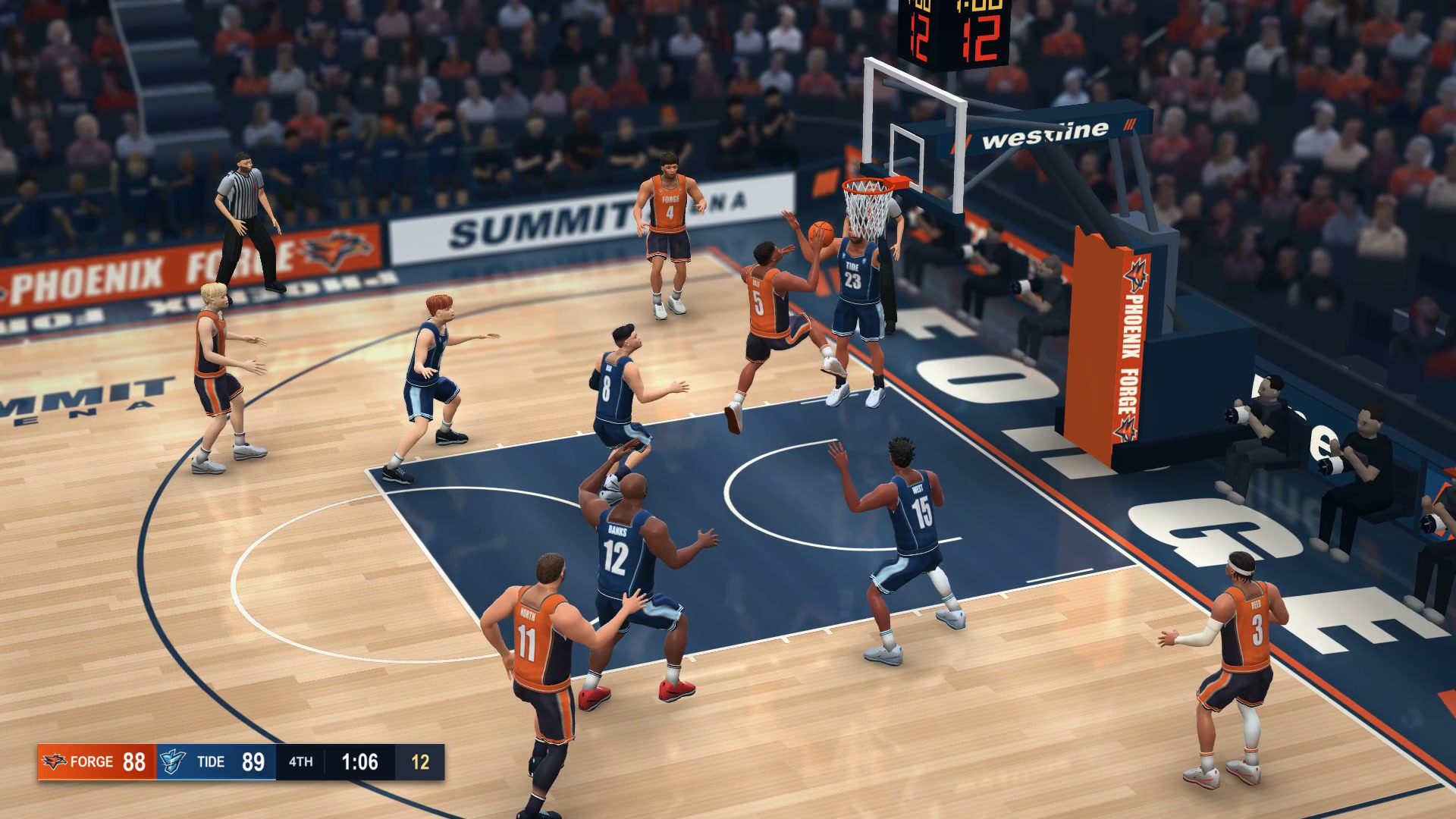}&\includegraphics[width=.329\linewidth]{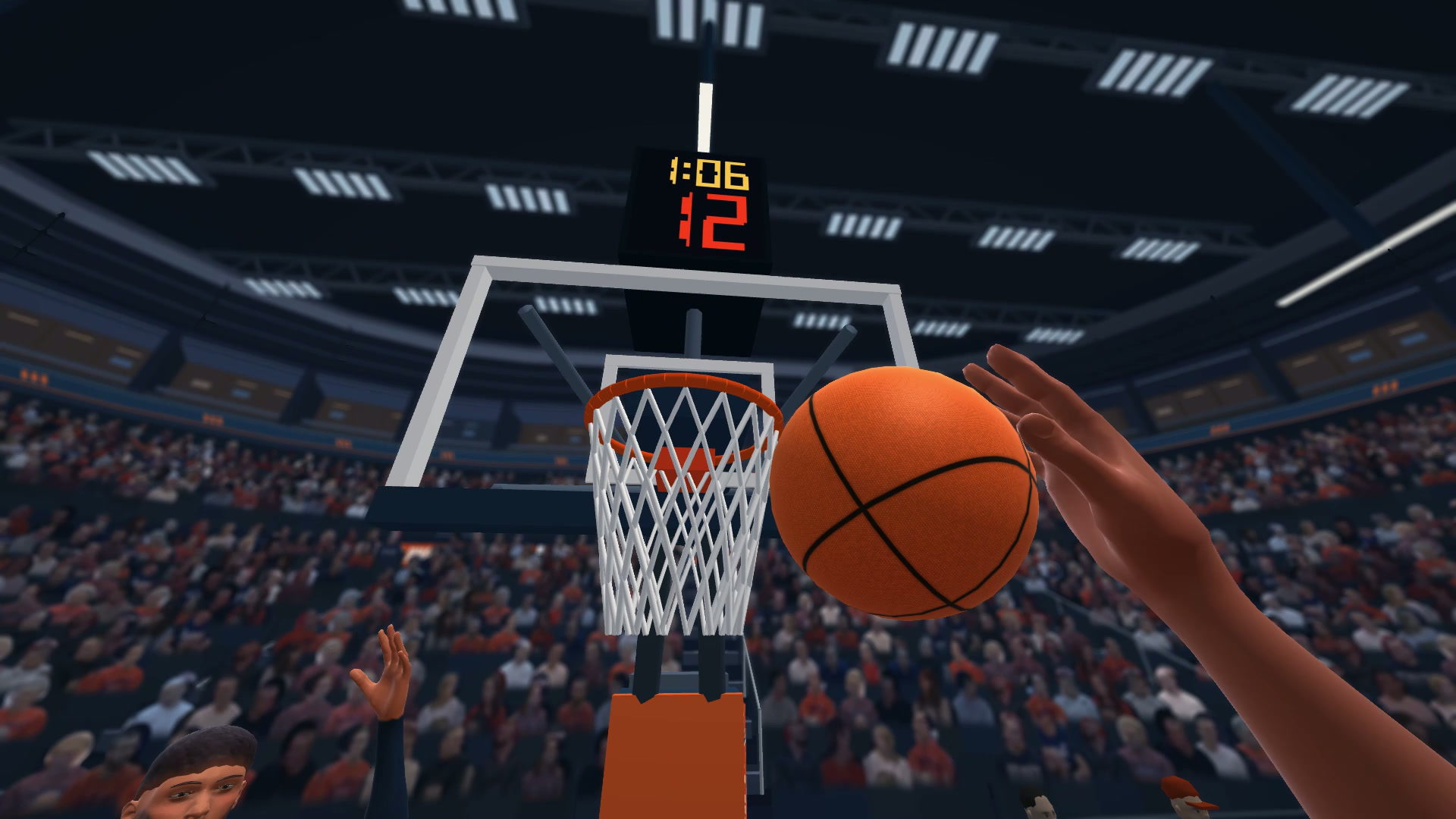}&\includegraphics[trim=380bp 152bp 324bp 244bp,clip,width=.329\linewidth]{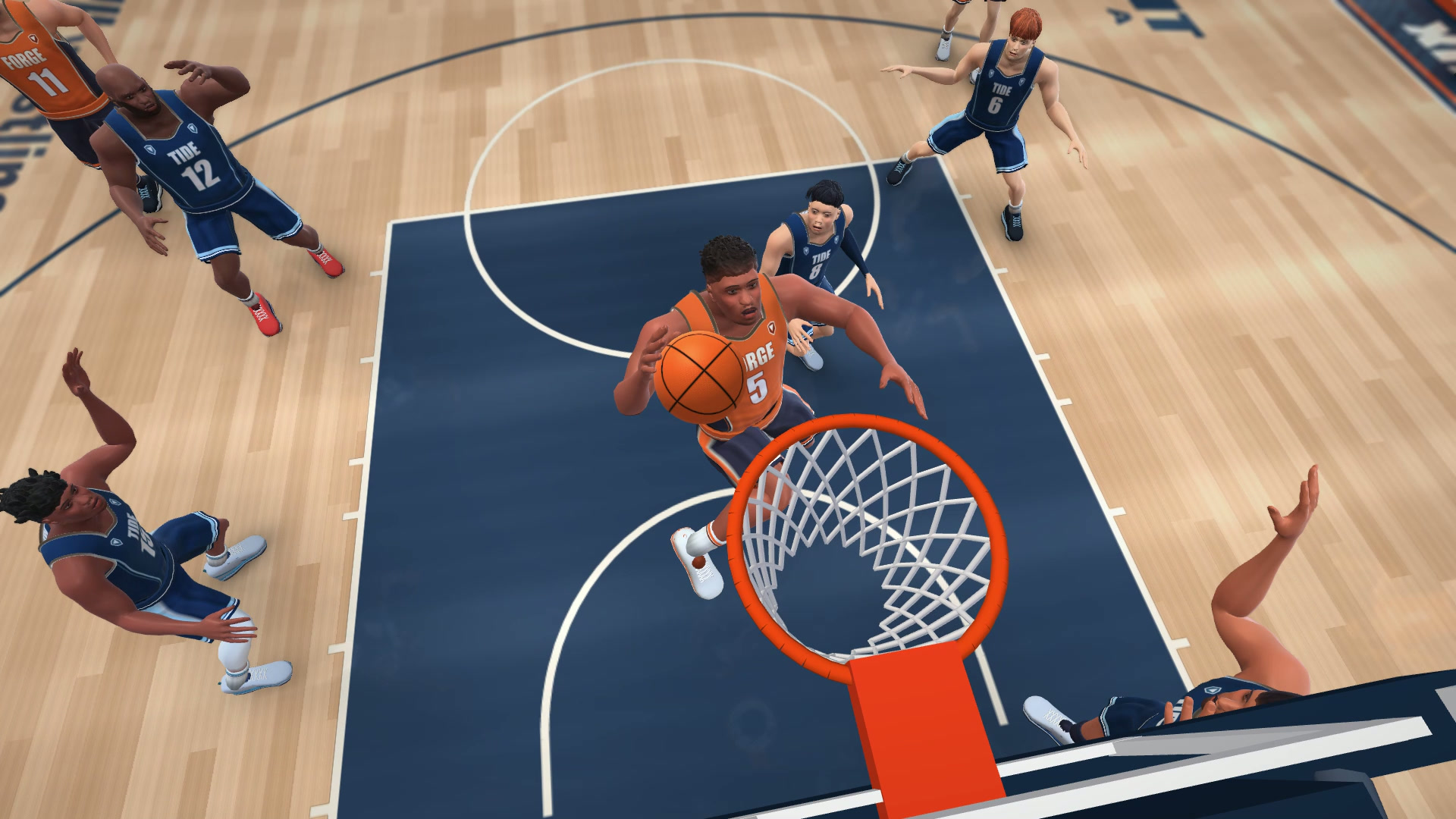}\\[1pt]
\nfLabel{NFcode}{Indoor arena}&\nfLabel{NFcode}{Sunlit park}&\nfLabel{NFcode}{Seaside at sunset}\\[1pt]
\includegraphics[width=.329\linewidth]{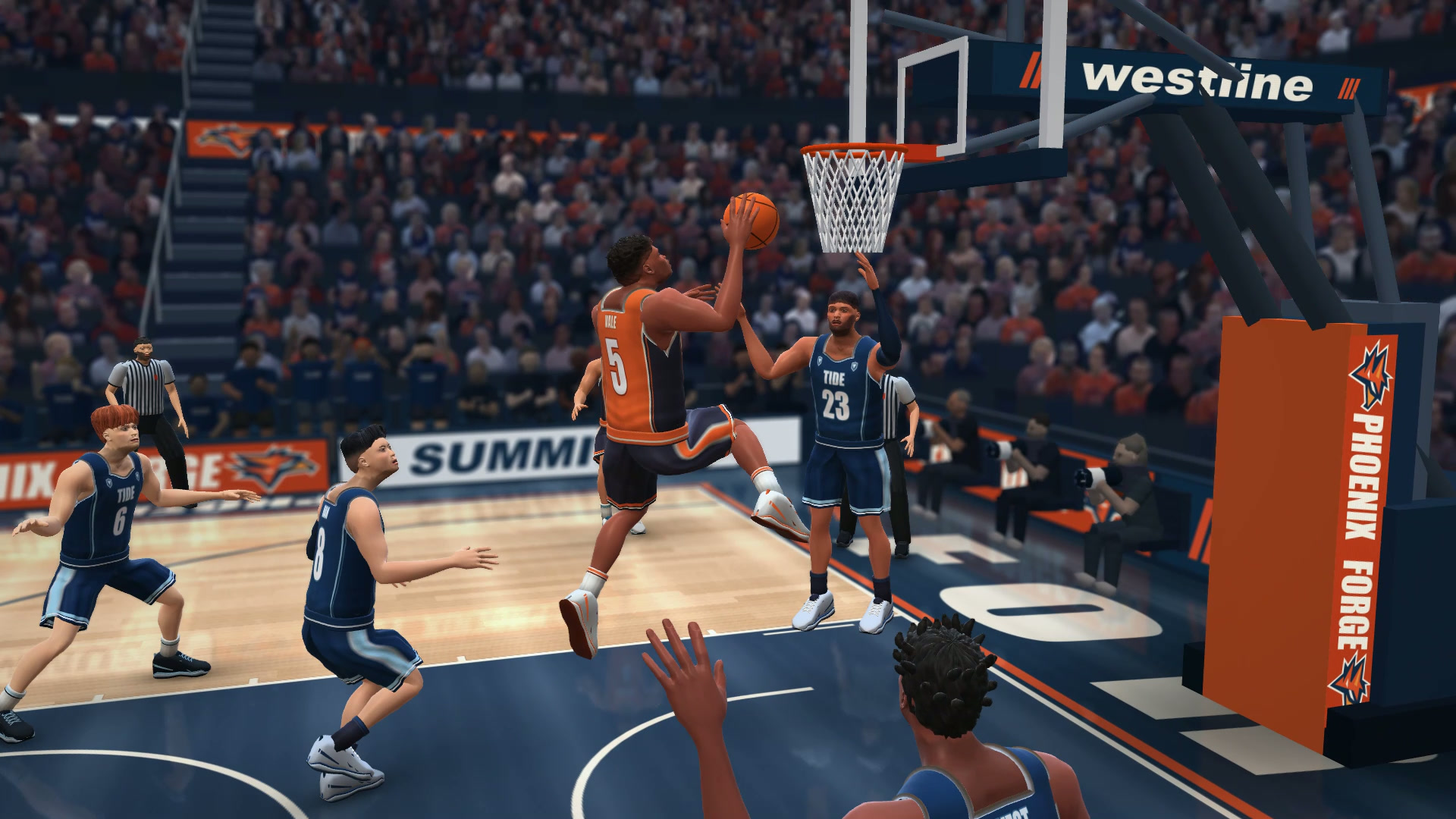}&\includegraphics[width=.329\linewidth]{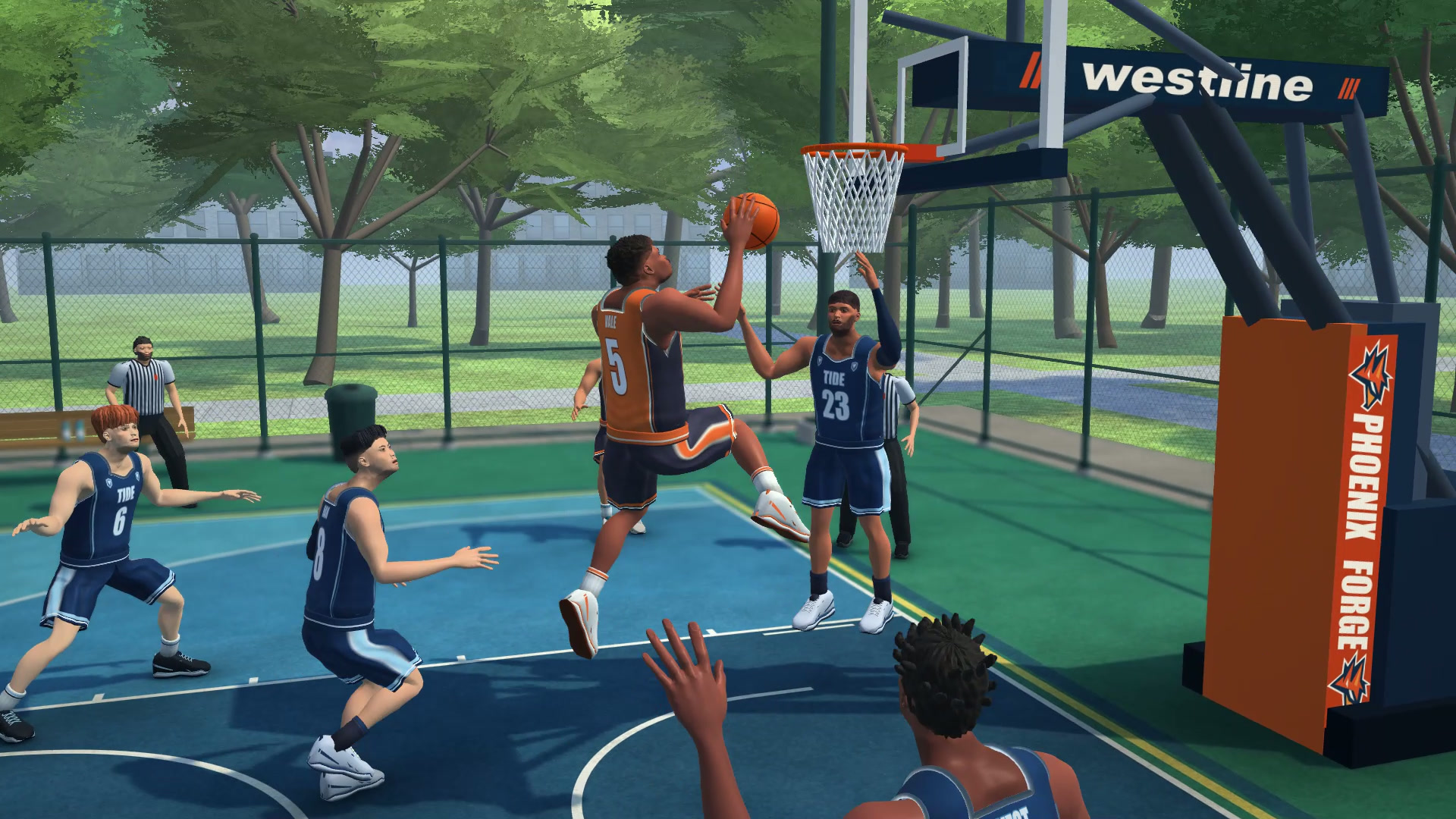}&\includegraphics[width=.329\linewidth]{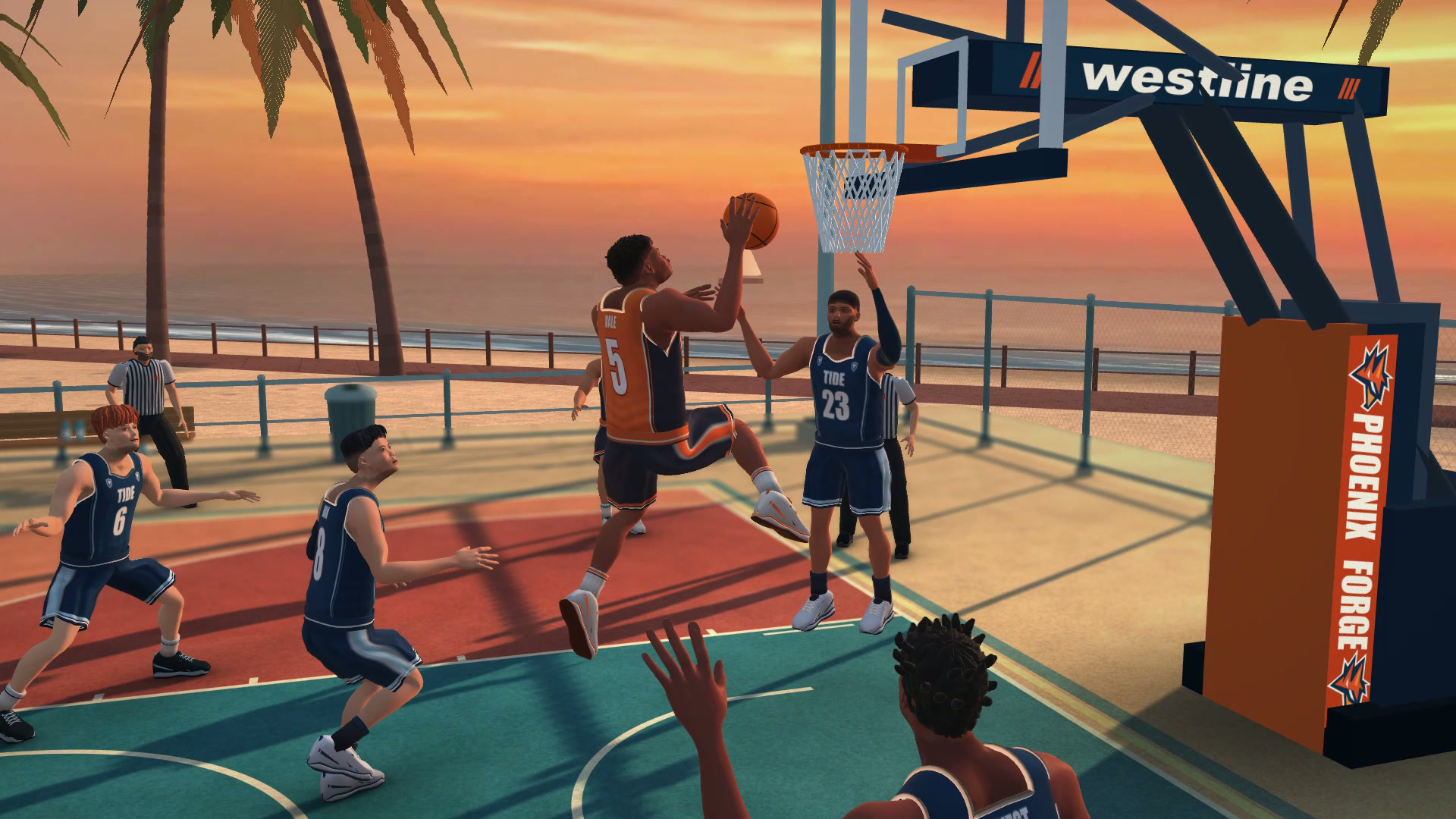}
\end{tabular*}\par\vspace{2pt}
\captionof{figure}{\textbf{Scene and motion consistency across viewpoints.} The truck's lights fold down and stay down after the cut. Two cameras share a courtyard set. The same player and ball trajectories define the dunk across three views and three venues.}\label{fig:longform}\label{fig:narrative-assets}\label{fig:narrative-scout}\label{fig:release}
\end{minipage}\par\addvspace{6pt}

\normalsize\setlength{\parskip}{4.1pt plus .3pt minus .25pt}
\begingroup\fontsize{10.2}{12.85}\selectfont\topic{Motion timing and performance detail}
In \emph{The Third Sound}, the actor's hand gesture at frame~2,663 determines the initial velocity of the rendered bead in the next frame (\fig{routing}, bottom). In \emph{Sci-Fi Sequence}, the timing is specified in advance. A rendered motion proxy \citep{videococo,worldmax} sets the takeoff and landing times, while H3 supplies finer details such as knee flexion and hand contact (\fig{narrative-hybrid}). At frame~88 of shot~58, the fingers grasp the handle on cue, but H3 introduces a silver shaft absent from the original prop.
\par\endgroup

\par\addvspace{5pt}\noindent\begin{minipage}{\linewidth}\setlength{\parskip}{0pt}
\scenerowheader[pillbg]{pillfg}{Sci-Fi Sequence}{Code provides the motion guide and H3 generates the entire frame}
\setlength{\tabcolsep}{0pt}
\begin{tabular*}{\linewidth}{@{\extracolsep{\fill}}lcc@{}}
 & \nfLabel{NFcode}{Code \enspace / \enspace Rendered guide} & \nfLabel{NFpixel}{Pixel \enspace / \enspace Generated take}\\[3pt]
\nfLabel{NFink}{In flight} & \raisebox{-.47\height}{\includegraphics[width=.44\linewidth]{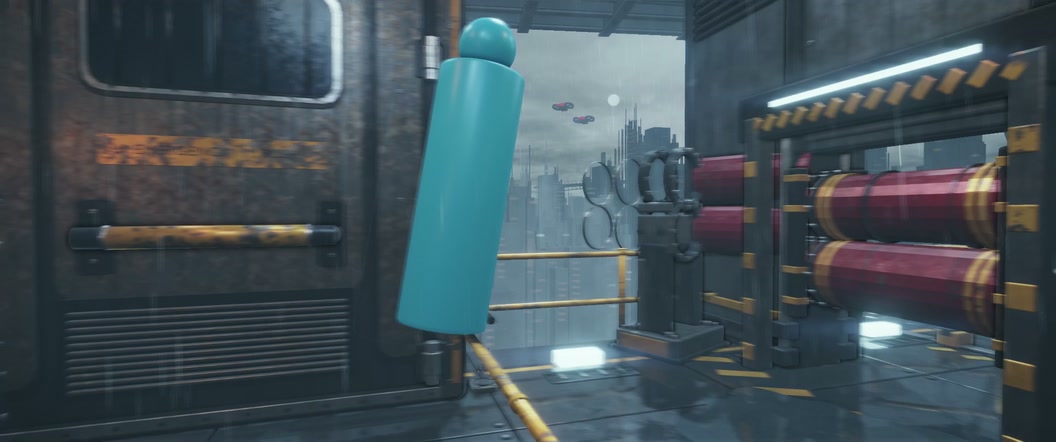}} & \raisebox{-.47\height}{\includegraphics[width=.44\linewidth]{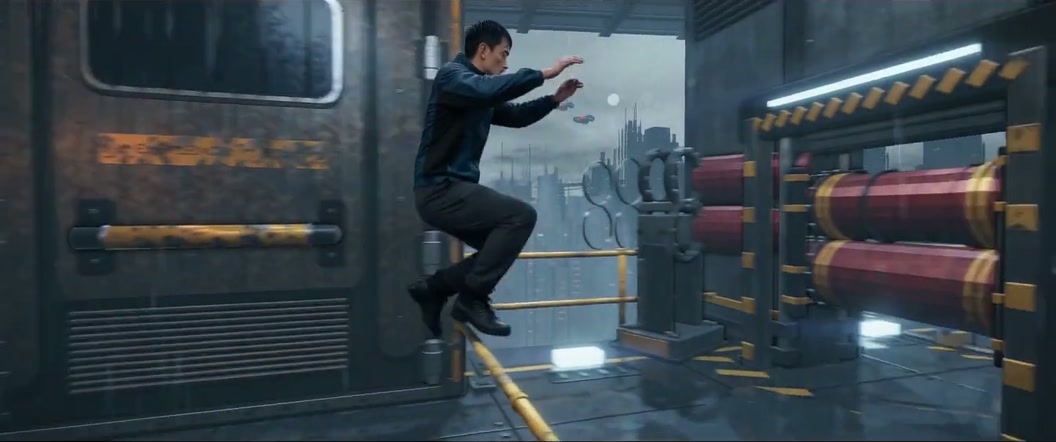}}\\\noalign{\vskip 4pt}
\nfLabel{NFink}{Landing} & \raisebox{-.47\height}{\includegraphics[width=.44\linewidth]{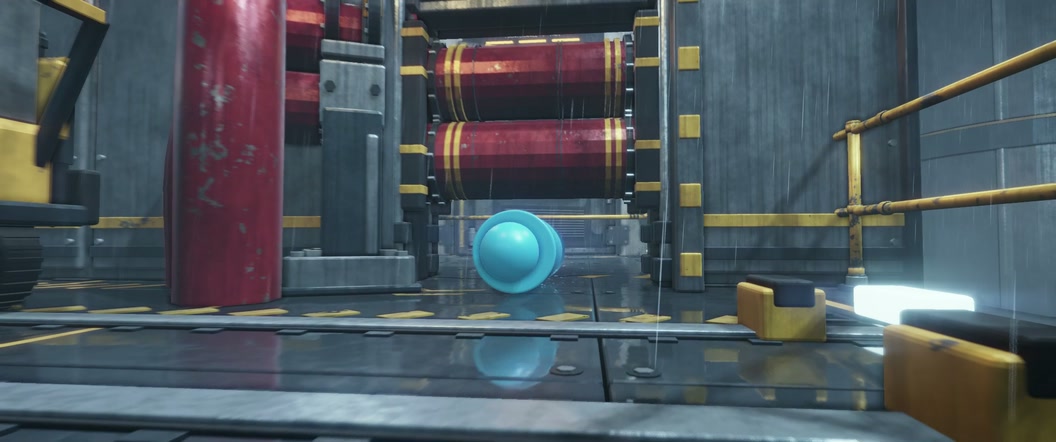}} & \raisebox{-.47\height}{\includegraphics[width=.44\linewidth]{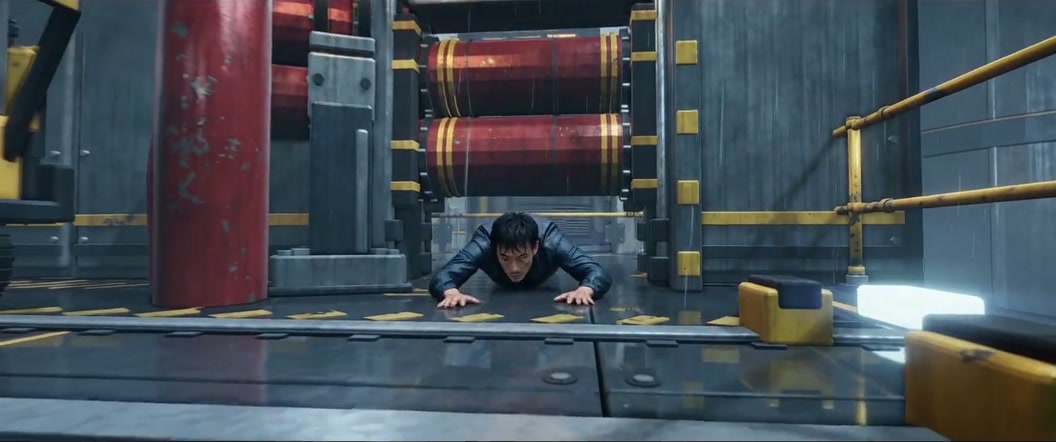}}\\\noalign{\vskip 4pt}
\nfLabel{NFink}{Contact} & \raisebox{-.47\height}{\includegraphics[width=.44\linewidth,trim=413bp 64bp 385bp 165bp,clip]{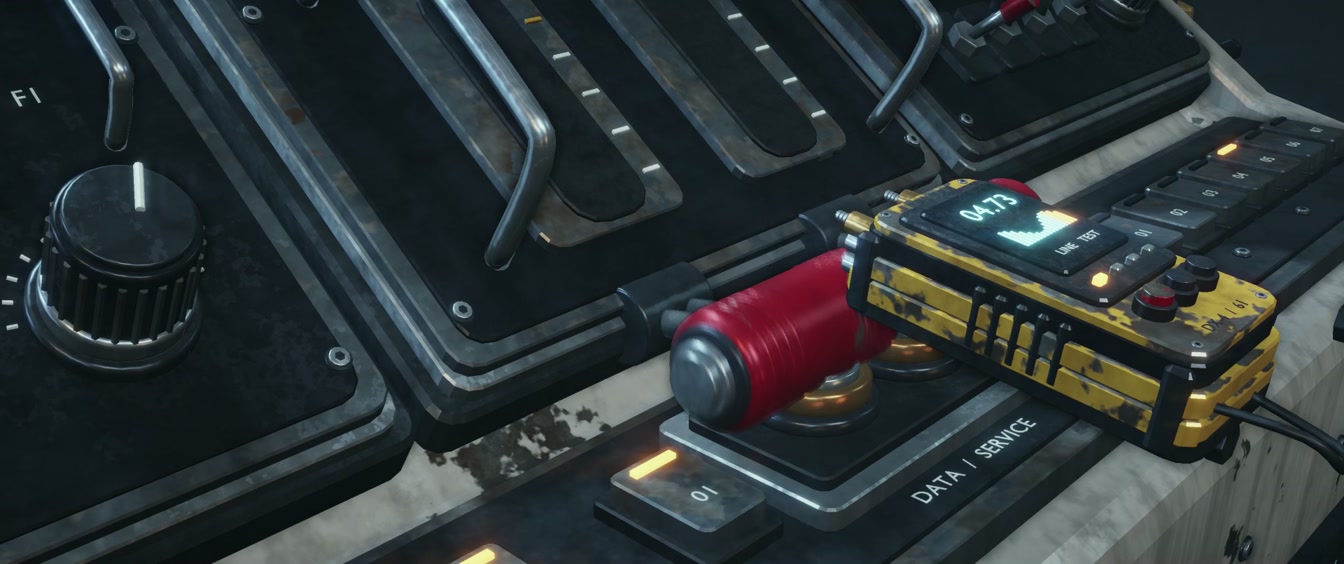}} & \raisebox{-.47\height}{\includegraphics[width=.44\linewidth,trim=413bp 64bp 385bp 165bp,clip]{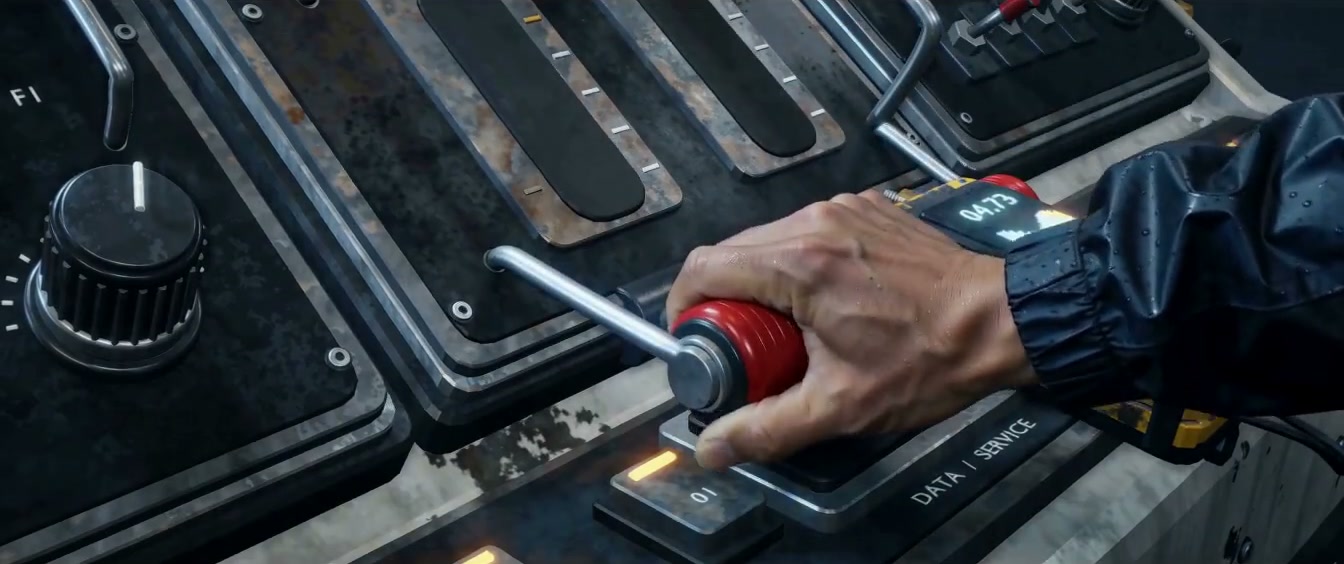}}
\end{tabular*}\par\vspace{3pt}
\nfCap{hybrid}{\textbf{Precise timing of synthesized actions.} H3 follows the rendered guide for takeoff, landing and hand contact but adds a silver shaft to the handle.}
\end{minipage}\par\addvspace{6pt}

\par\endgroup

\subsection{Multi-turn iterative editing}\label{sec:editing}\label{sec:long}
\topic{Revisiting an earlier edit}
In \emph{The Third Sound}, successive edits open the gate, move the camera closer and switch the scene to night (\fig{motivation}). A subsequent request closes the gate while retaining the camera and lighting choices made in later rounds. \mbox{Polyphony} updates both gate leaves in the shared scene graph for all three views (\fig{courtyard}). All 176 other meshes retain their transforms across the six renders.

\par\noindent\begin{minipage}{\linewidth}
\captionsetup{skip=2.5pt}\renewcommand{\arraystretch}{1.0}
\setlength{\parskip}{0pt}\setlength{\tabcolsep}{0pt}
\scenerowheader[pillcodebg]{pillcodefg}{The Third Sound}{Shared gate state across viewpoints and lighting conditions}
\newcommand{\gatecol}[1]{{\sffamily\bfseries\footnotesize\color{pillfg}#1}}
\newcommand{\gaterow}[1]{{\sffamily\bfseries\footnotesize\color{pillcodefg}#1}}
\begin{tabular*}{\linewidth}{@{\extracolsep{\fill}}lccc@{}}
&\gatecol{Exterior, day}&\gatecol{Exterior, night}&\gatecol{Reverse angle, night}\\[1.5pt]
\gaterow{Open}&\raisebox{-.46\height}{\includegraphics[width=.303\linewidth,trim=0bp 48bp 0bp 48bp,clip]{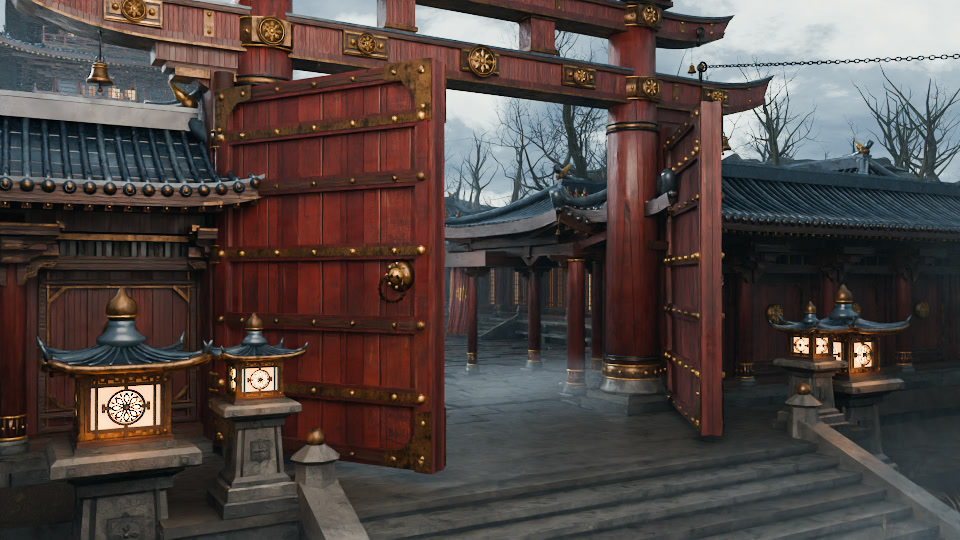}}&\raisebox{-.46\height}{\includegraphics[width=.303\linewidth,trim=0bp 48bp 0bp 48bp,clip]{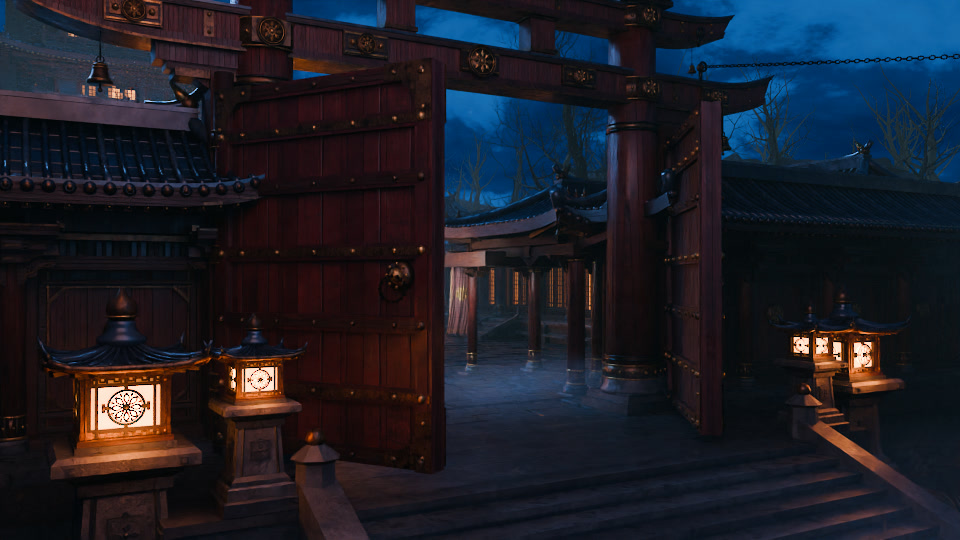}}&\raisebox{-.46\height}{\includegraphics[width=.303\linewidth,trim=0bp 48bp 0bp 48bp,clip]{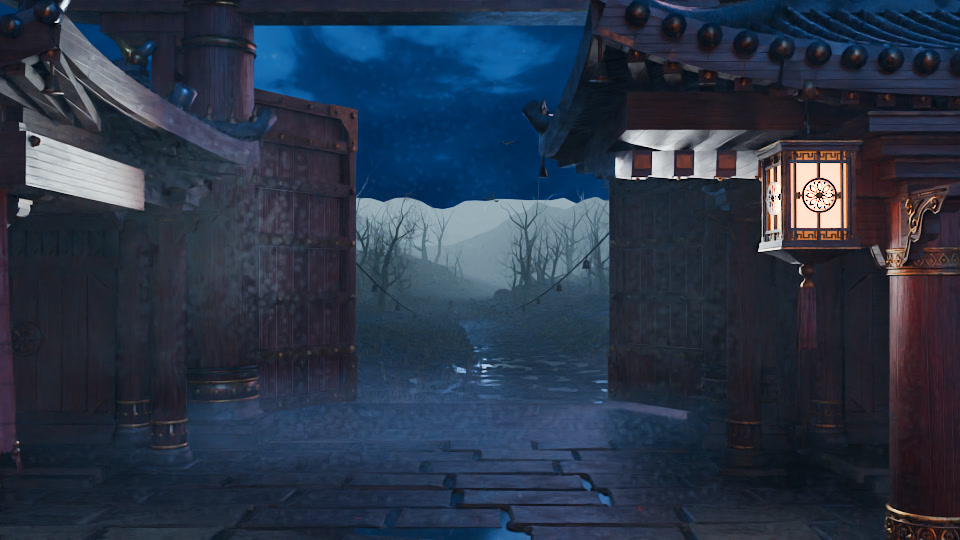}}\\\noalign{\vskip 2pt}
\gaterow{Closed}&\raisebox{-.46\height}{\includegraphics[width=.303\linewidth,trim=0bp 48bp 0bp 48bp,clip]{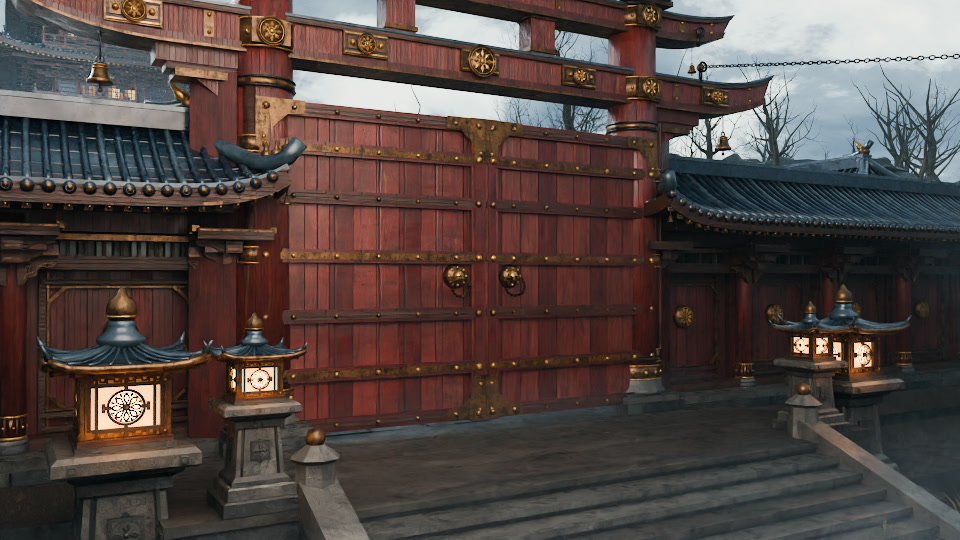}}&\raisebox{-.46\height}{\includegraphics[width=.303\linewidth,trim=0bp 48bp 0bp 48bp,clip]{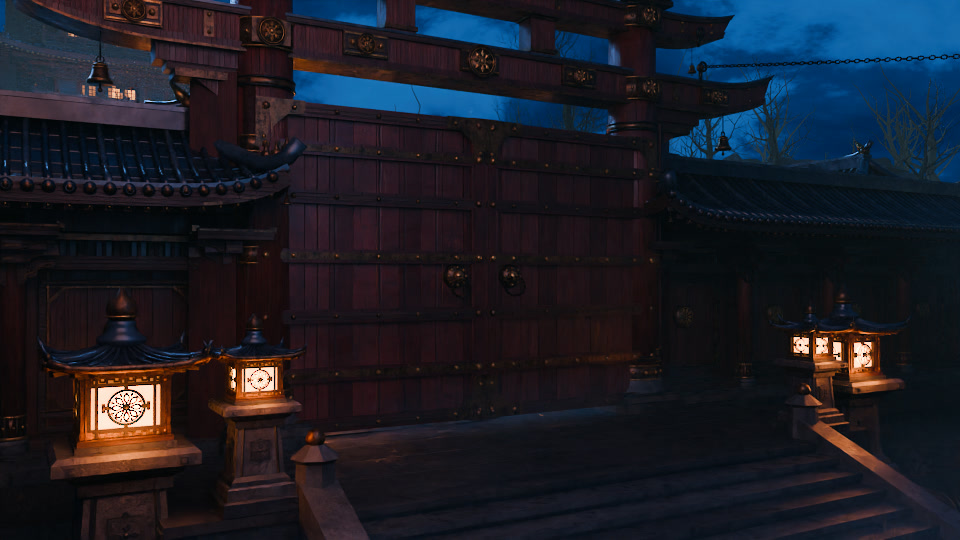}}&\raisebox{-.46\height}{\includegraphics[width=.303\linewidth,trim=0bp 48bp 0bp 48bp,clip]{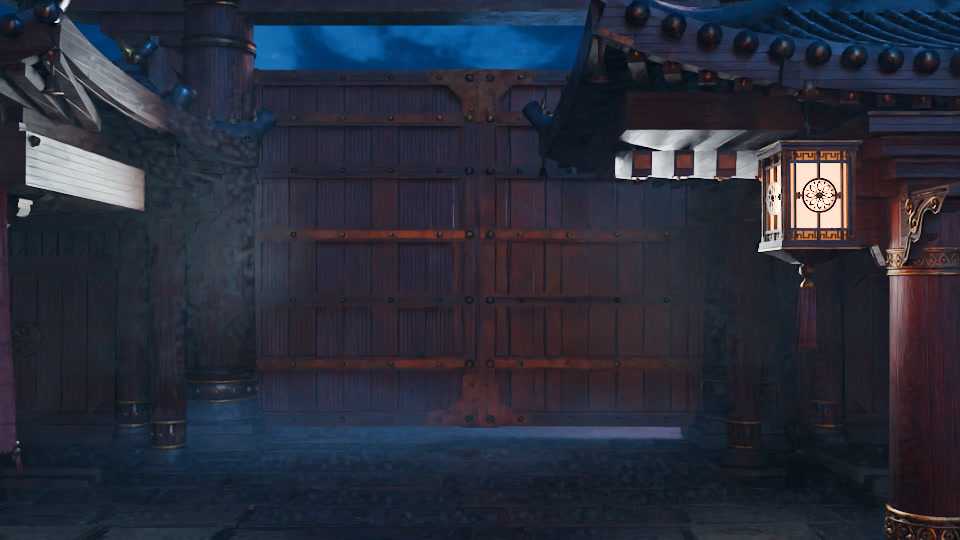}}
\end{tabular*}\par
\captionof{figure}{\textbf{Independent control of object state and lighting.} Closing the gate in all three views preserves the camera positions and lighting chosen in earlier edits.}\label{fig:courtyard}
\end{minipage}\par

\topic{Propagating a decision across cuts}
In \emph{Departure} (\fig{editing}), the office route crosses the bridge. Selecting home updates the navigation display and triggers a three-point turn. The new route changes both the windshield view and the path seen in exterior shots. All 45 static objects, including the road and terrain, retain their geometry and placement.

\noindent\begin{minipage}{\linewidth}
\setlength{\parskip}{0pt}\setlength{\tabcolsep}{0pt}
\scenerowheader[pillbg]{pillfg}{Departure}{One road, two destinations \enspace / \enspace 24 fps}
\newcommand{\routehead}[1]{{\sffamily\bfseries\footnotesize\color{pillfg}#1}}
\begin{tabular*}{\linewidth}{@{\extracolsep{\fill}}lcccc@{}}
&\routehead{Guidance / 487}&\routehead{Exterior / 945}&\routehead{Cabin / 1,120}&\routehead{Rear view / 1,220}\\[2pt]
\routehead{Office}&\raisebox{-.46\height}{\includegraphics[viewport=32 503 672 863,clip,width=.228\linewidth]{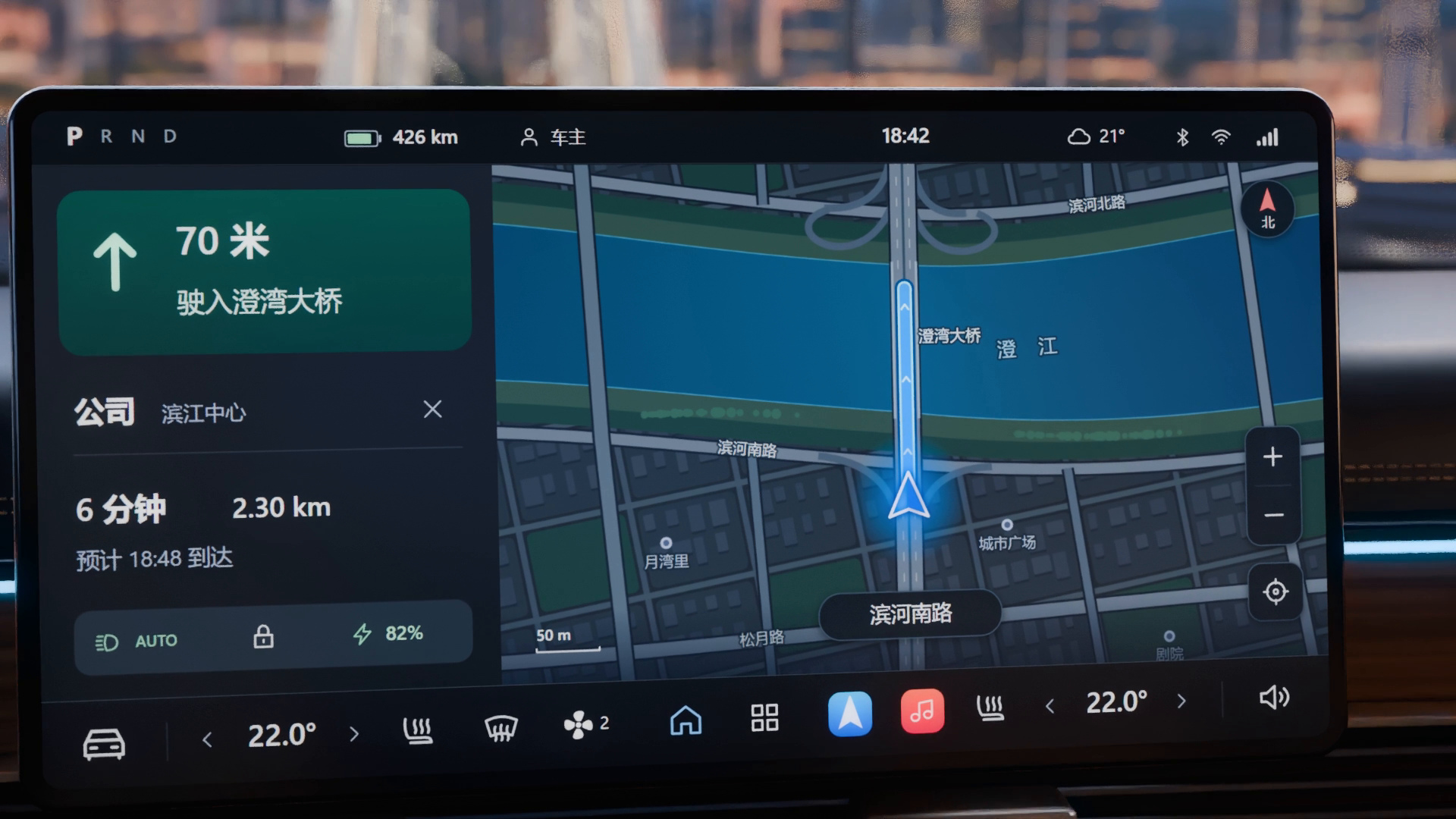}}&\raisebox{-.46\height}{\includegraphics[width=.228\linewidth]{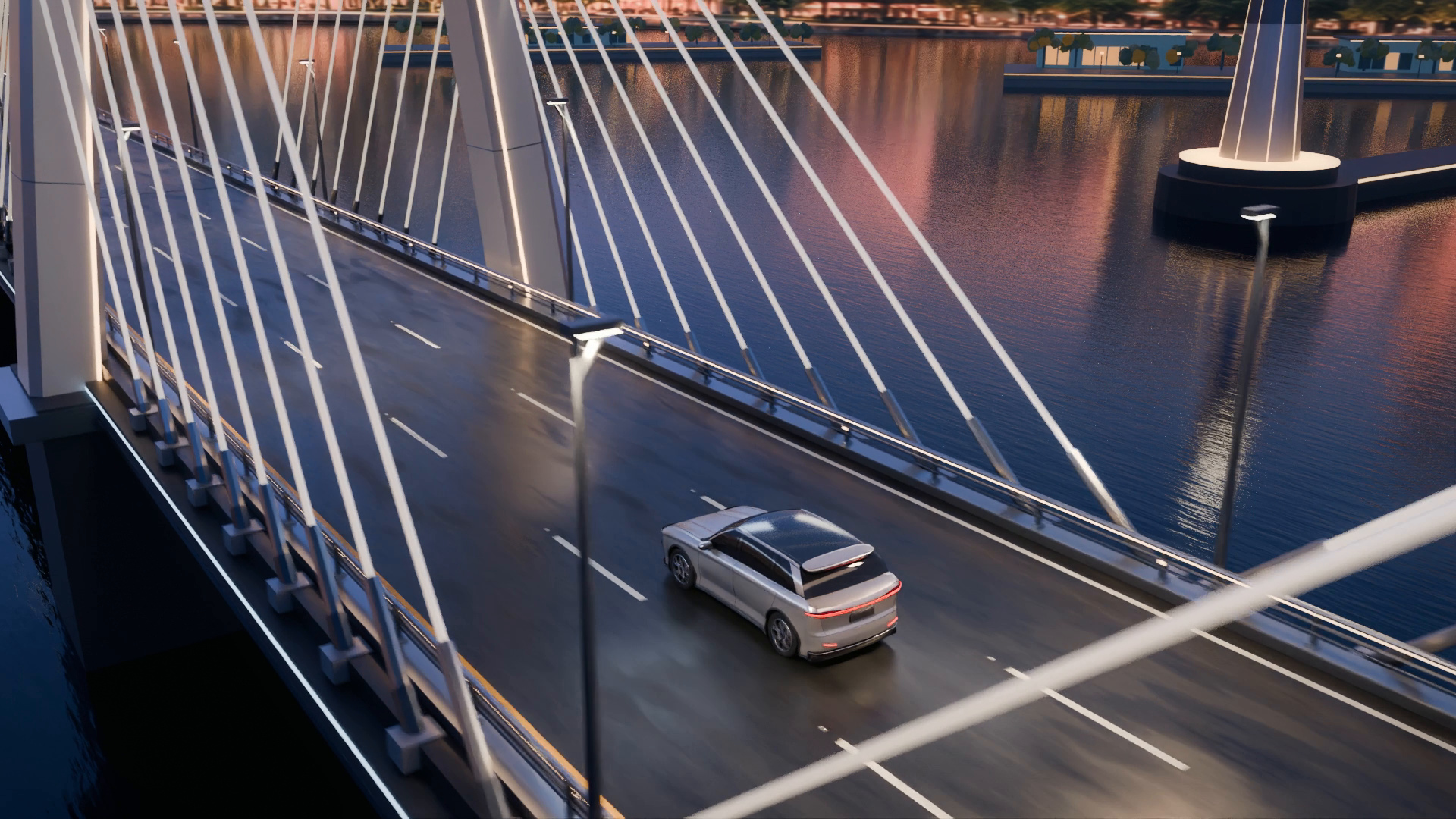}}&\raisebox{-.46\height}{\includegraphics[width=.228\linewidth]{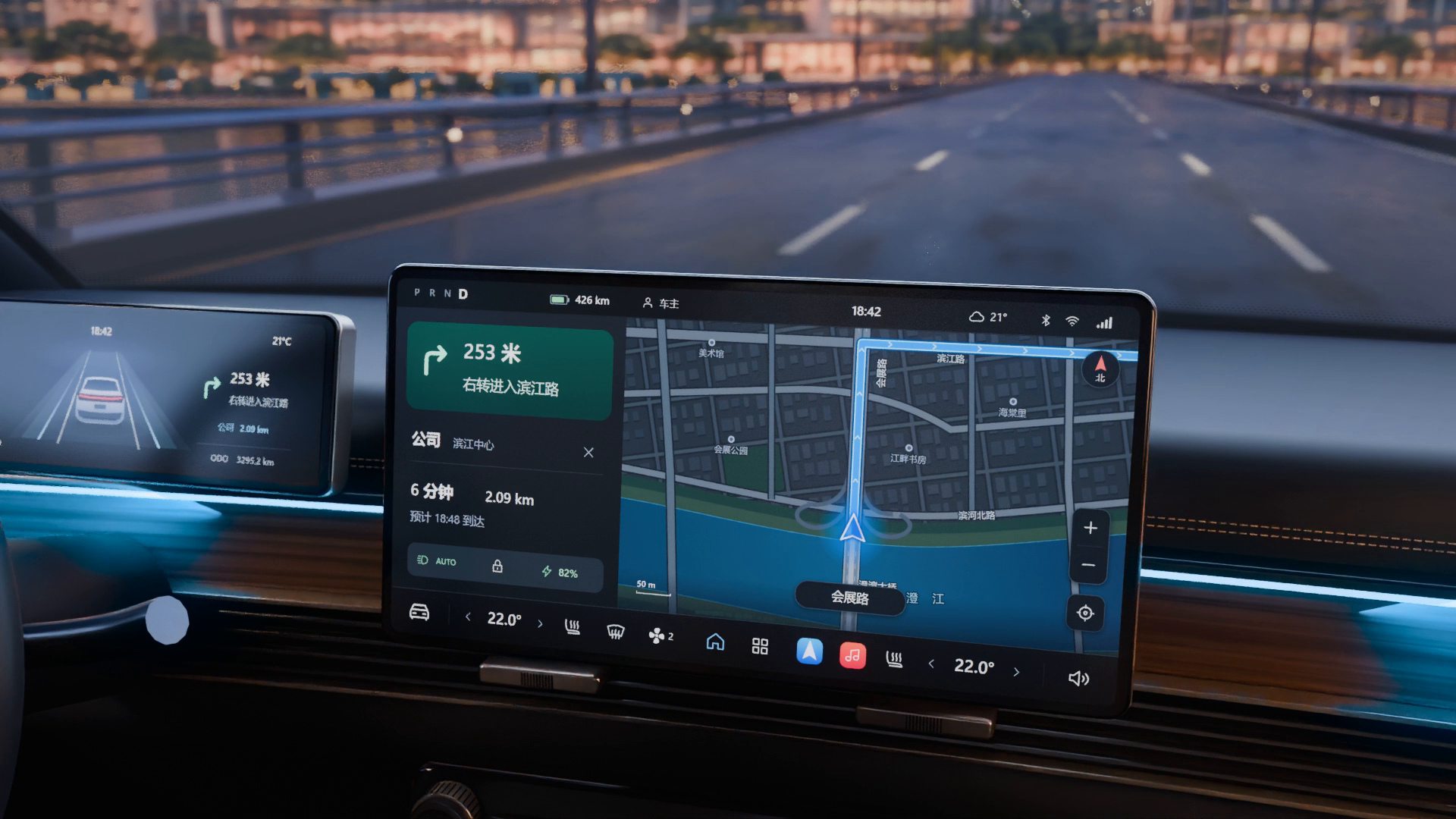}}&\raisebox{-.46\height}{\includegraphics[width=.228\linewidth]{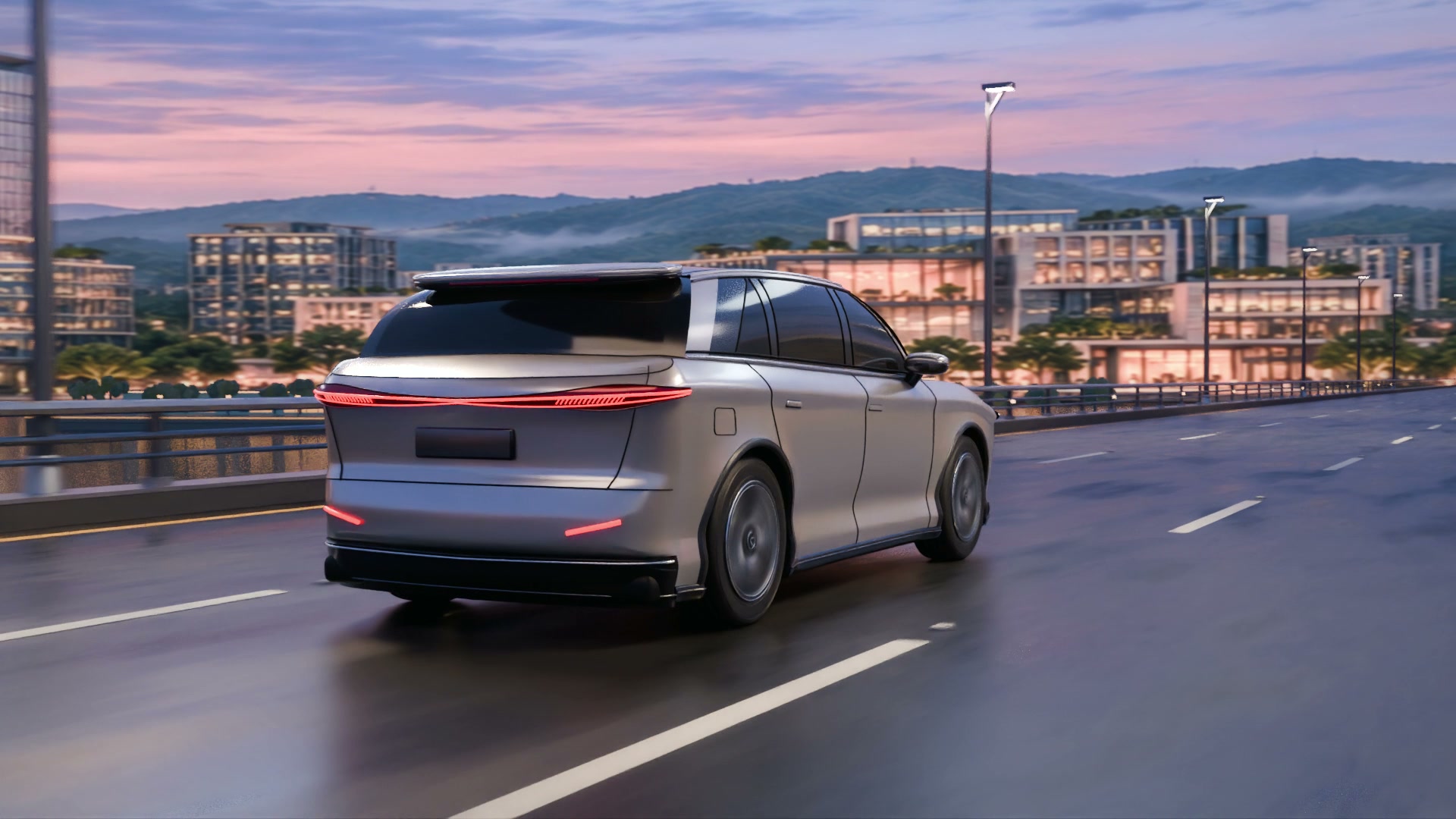}}\\\noalign{\vskip 2pt}
\routehead{Home}&\raisebox{-.46\height}{\includegraphics[viewport=32 503 672 863,clip,width=.228\linewidth]{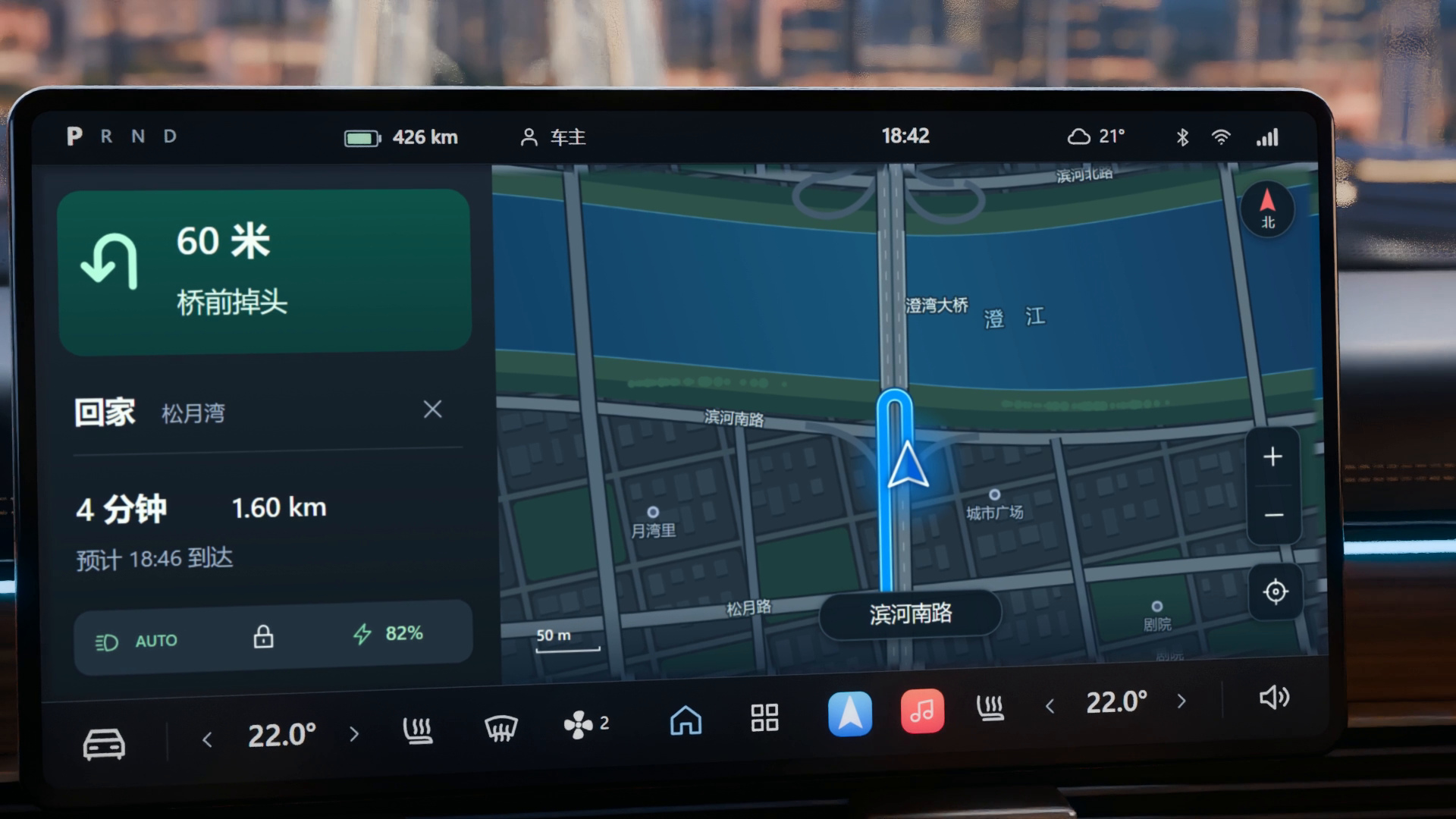}}&\raisebox{-.46\height}{\includegraphics[width=.228\linewidth]{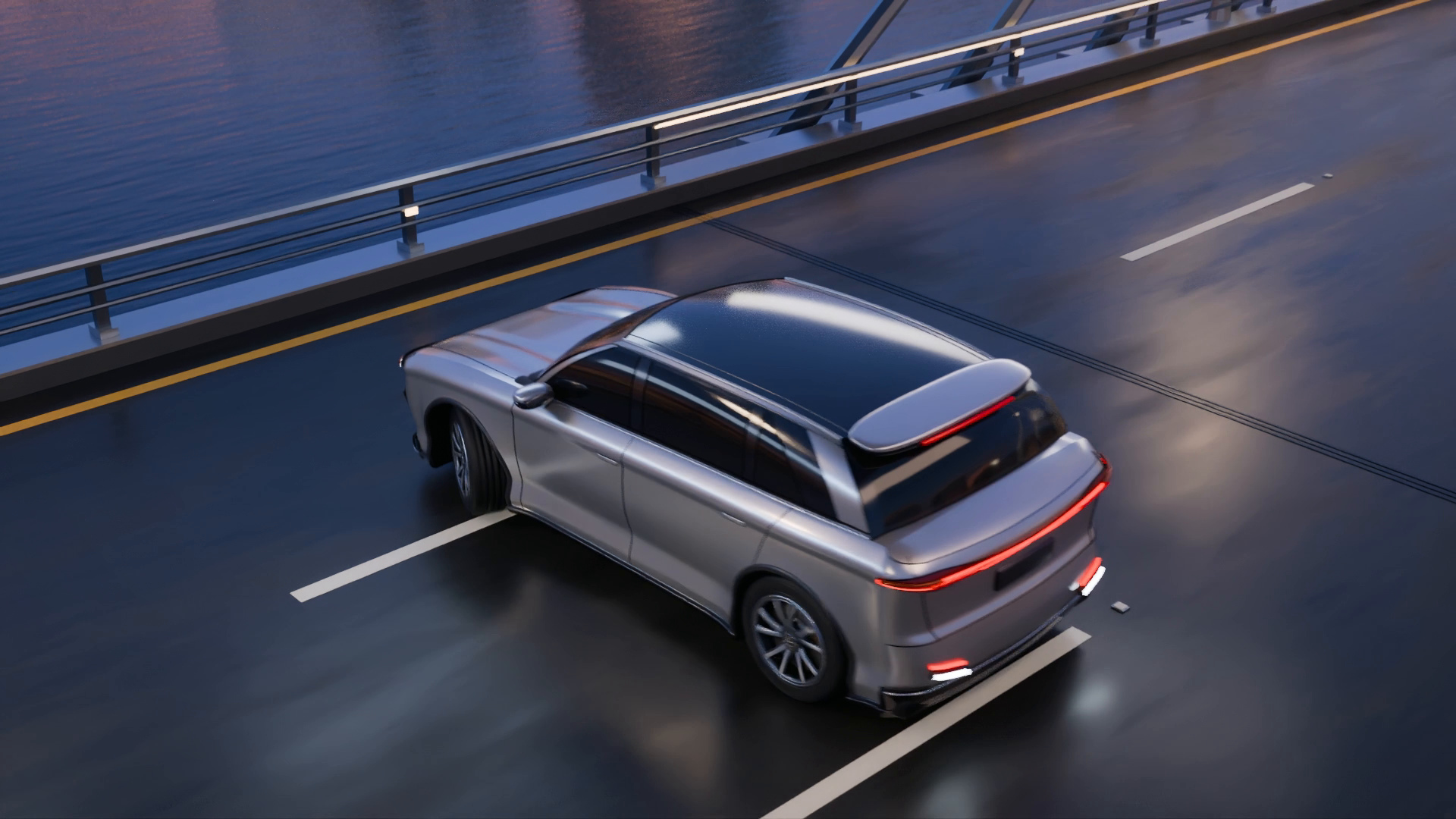}}&\raisebox{-.46\height}{\includegraphics[width=.228\linewidth]{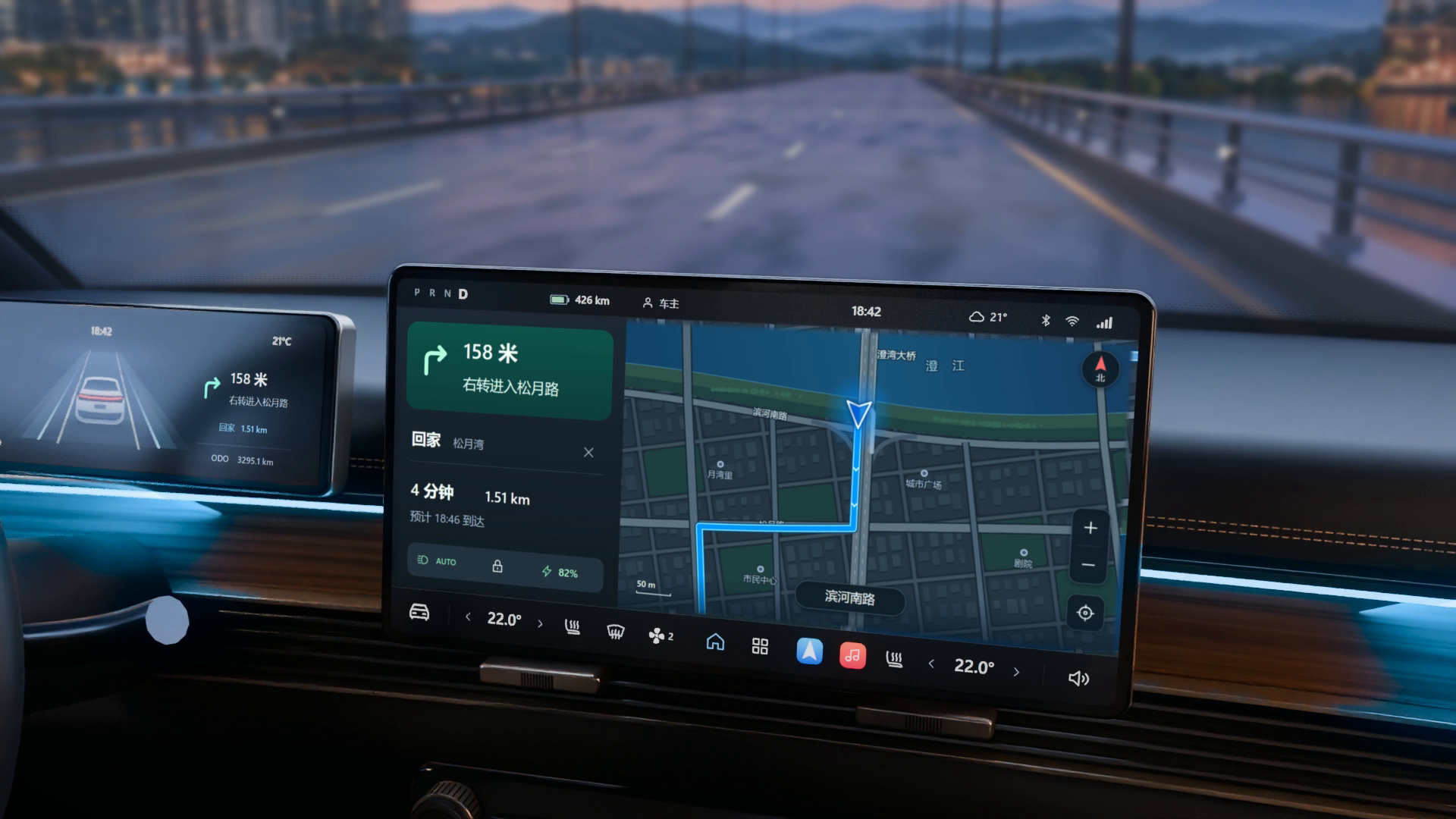}}&\raisebox{-.46\height}{\includegraphics[width=.228\linewidth]{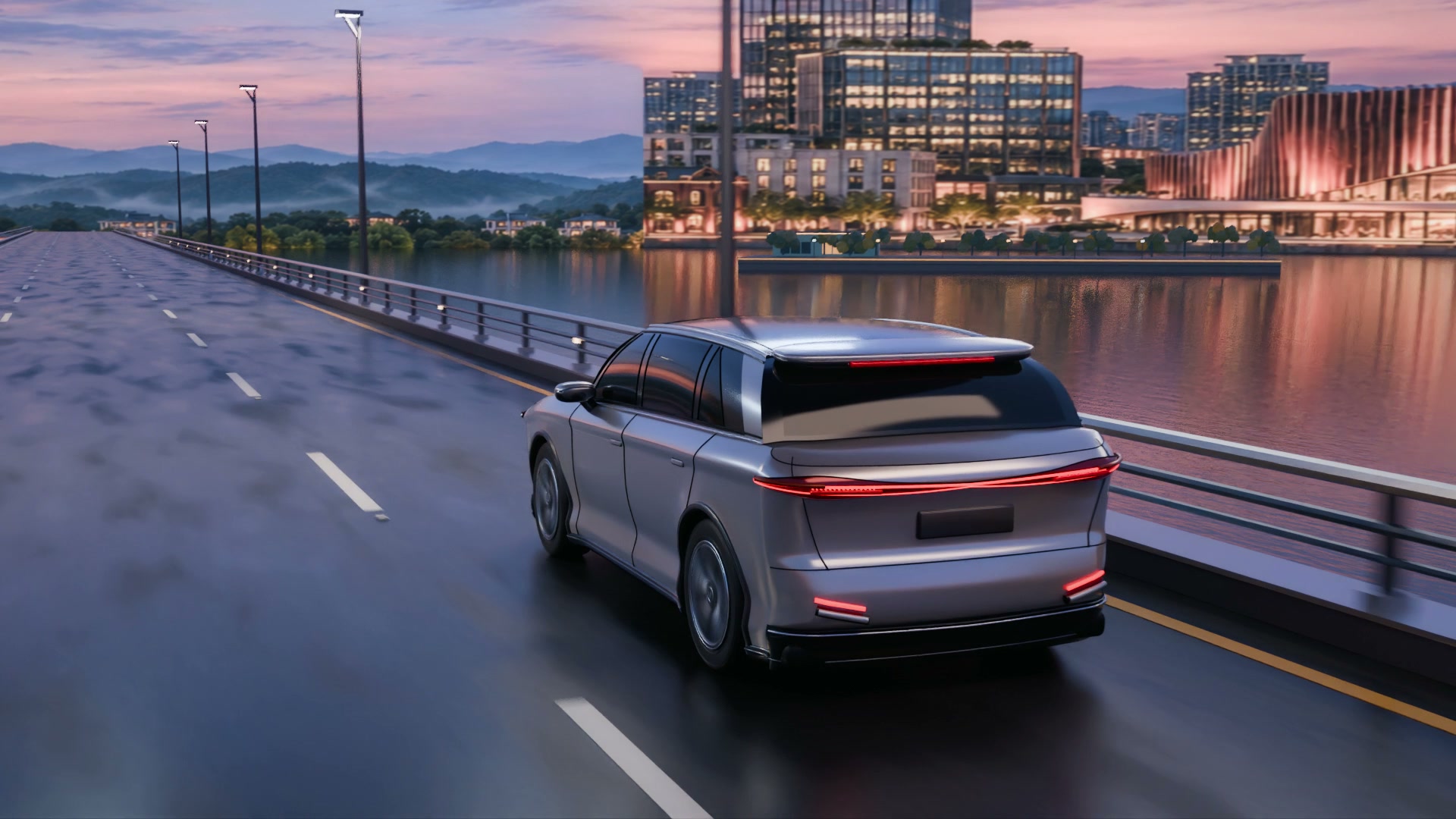}}
\end{tabular*}\par\vspace{4pt}
\begin{minipage}[t]{.196\linewidth}\centering
\includegraphics[width=\linewidth,trim=124bp 756bp 124bp 254bp,clip]{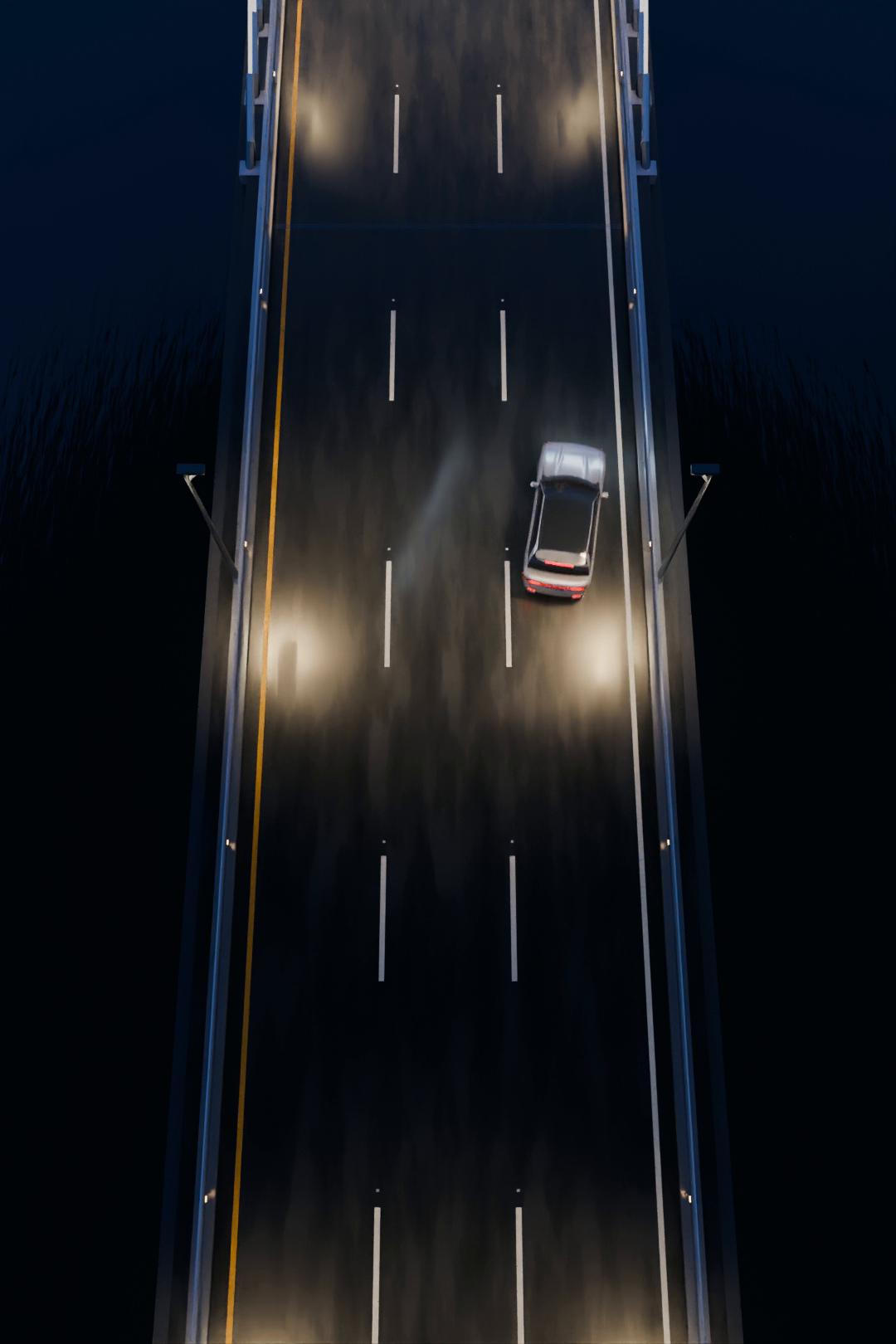}\par\vspace{1pt}
{\sffamily\bfseries\footnotesize\color{pillcodefg}Approach}\end{minipage}\hfill\begin{minipage}[t]{.196\linewidth}\centering
\includegraphics[width=\linewidth,trim=124bp 756bp 124bp 254bp,clip]{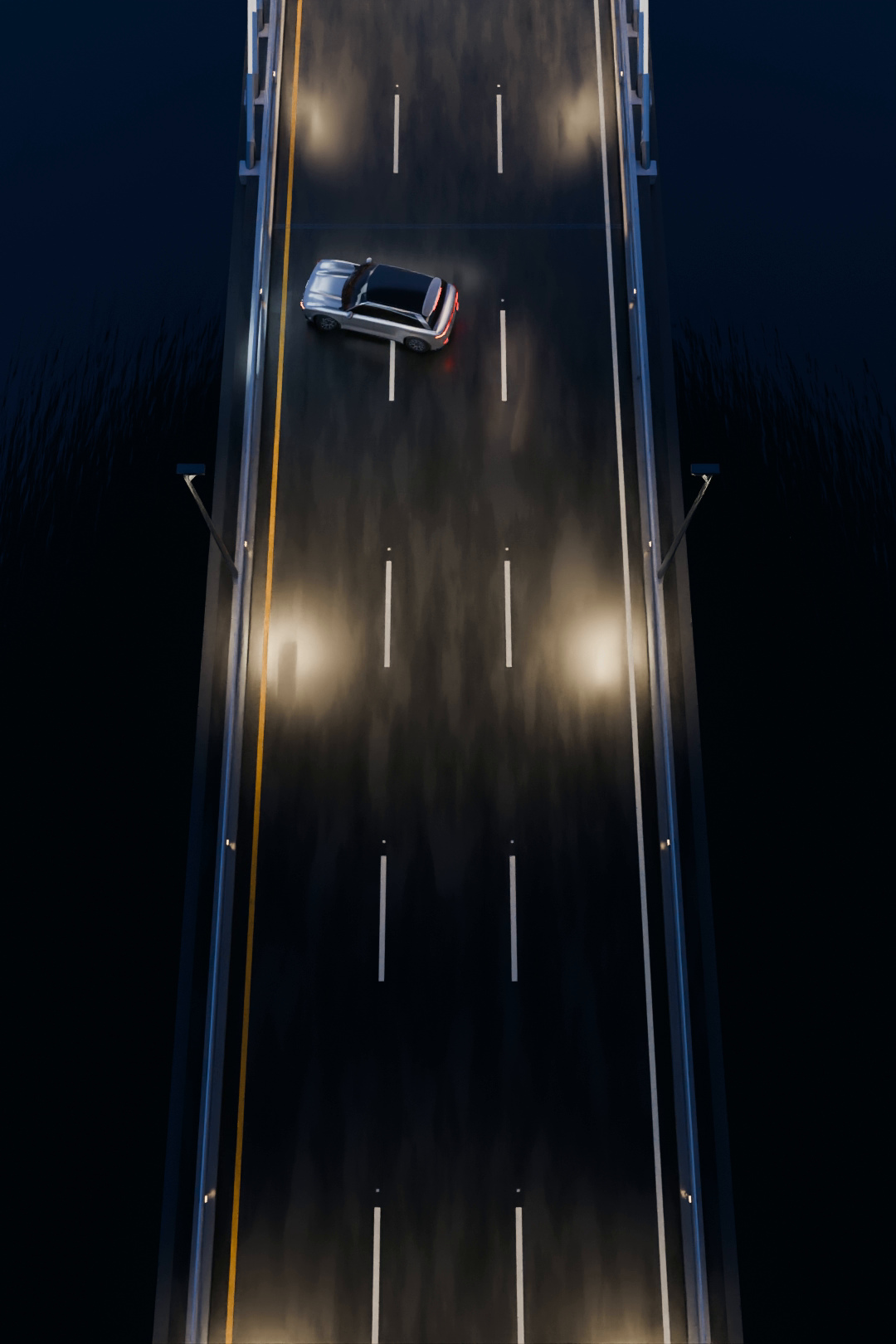}\par\vspace{1pt}
{\sffamily\bfseries\footnotesize\color{pillcodefg}First stop}\end{minipage}\hfill\begin{minipage}[t]{.196\linewidth}\centering
\includegraphics[width=\linewidth,trim=124bp 756bp 124bp 254bp,clip]{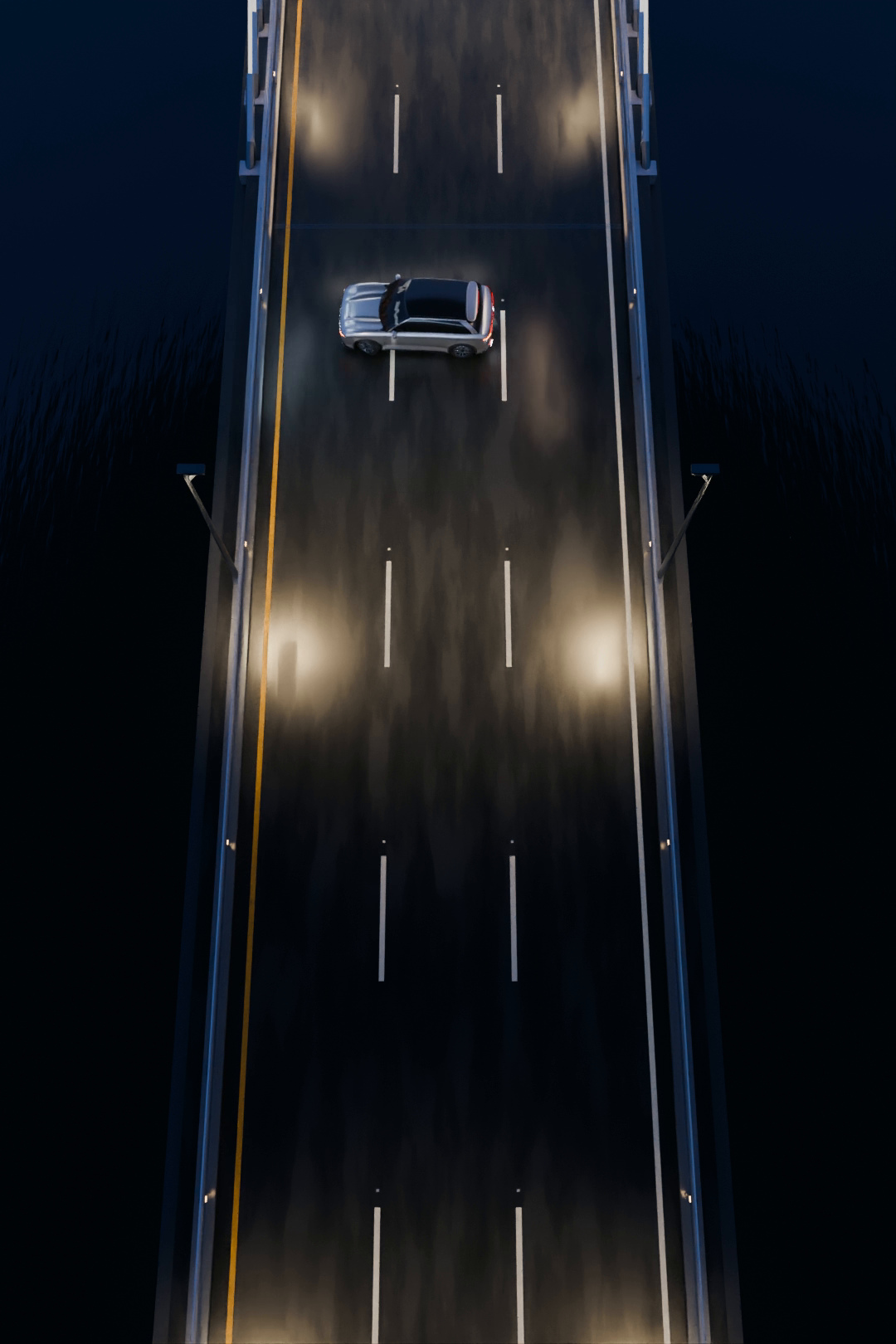}\par\vspace{1pt}
{\sffamily\bfseries\footnotesize\color{pillcodefg}Reverse}\end{minipage}\hfill\begin{minipage}[t]{.196\linewidth}\centering
\includegraphics[width=\linewidth,trim=124bp 756bp 124bp 254bp,clip]{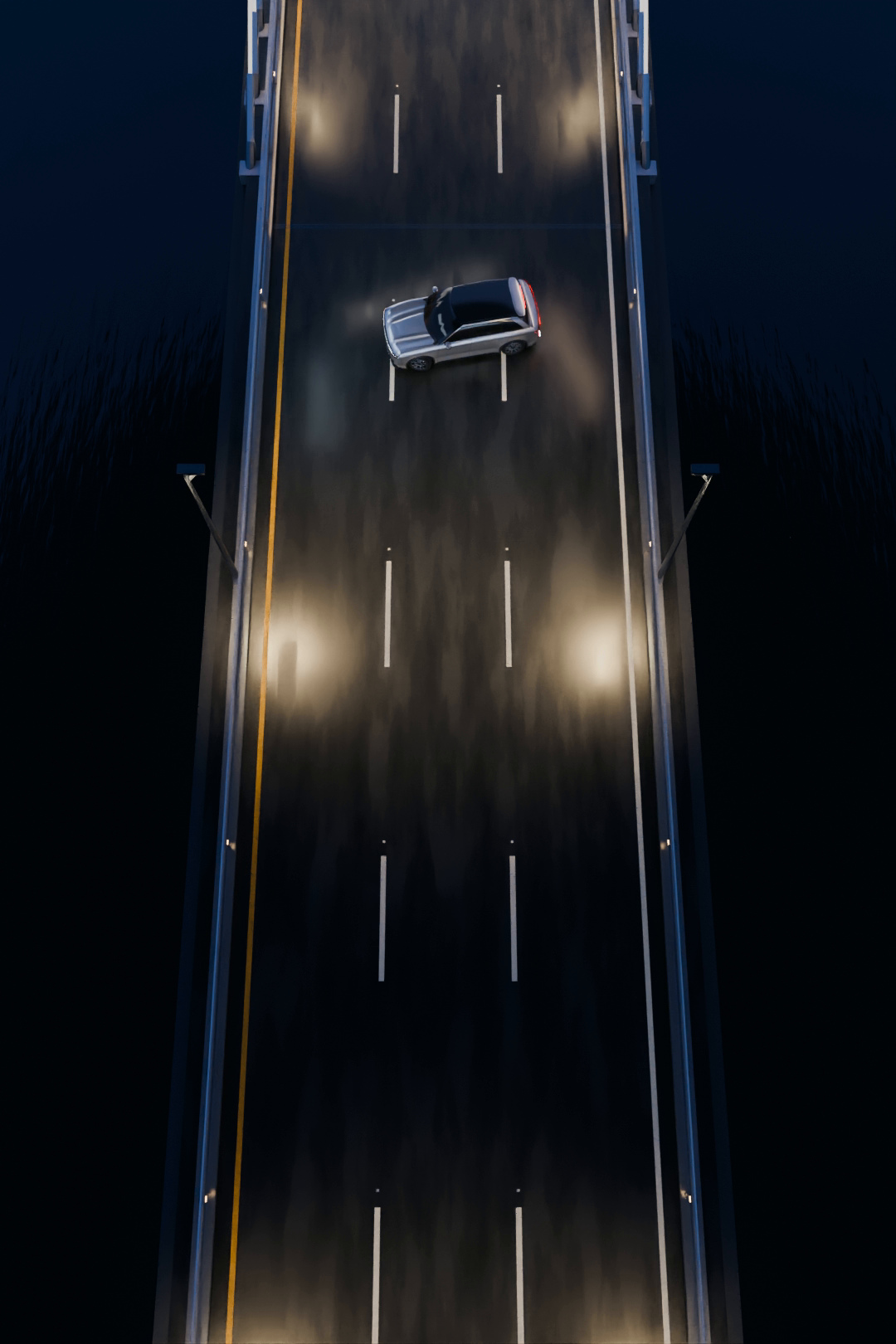}\par\vspace{1pt}
{\sffamily\bfseries\footnotesize\color{pillcodefg}Second stop}\end{minipage}\hfill\begin{minipage}[t]{.196\linewidth}\centering
\includegraphics[width=\linewidth,trim=124bp 756bp 124bp 254bp,clip]{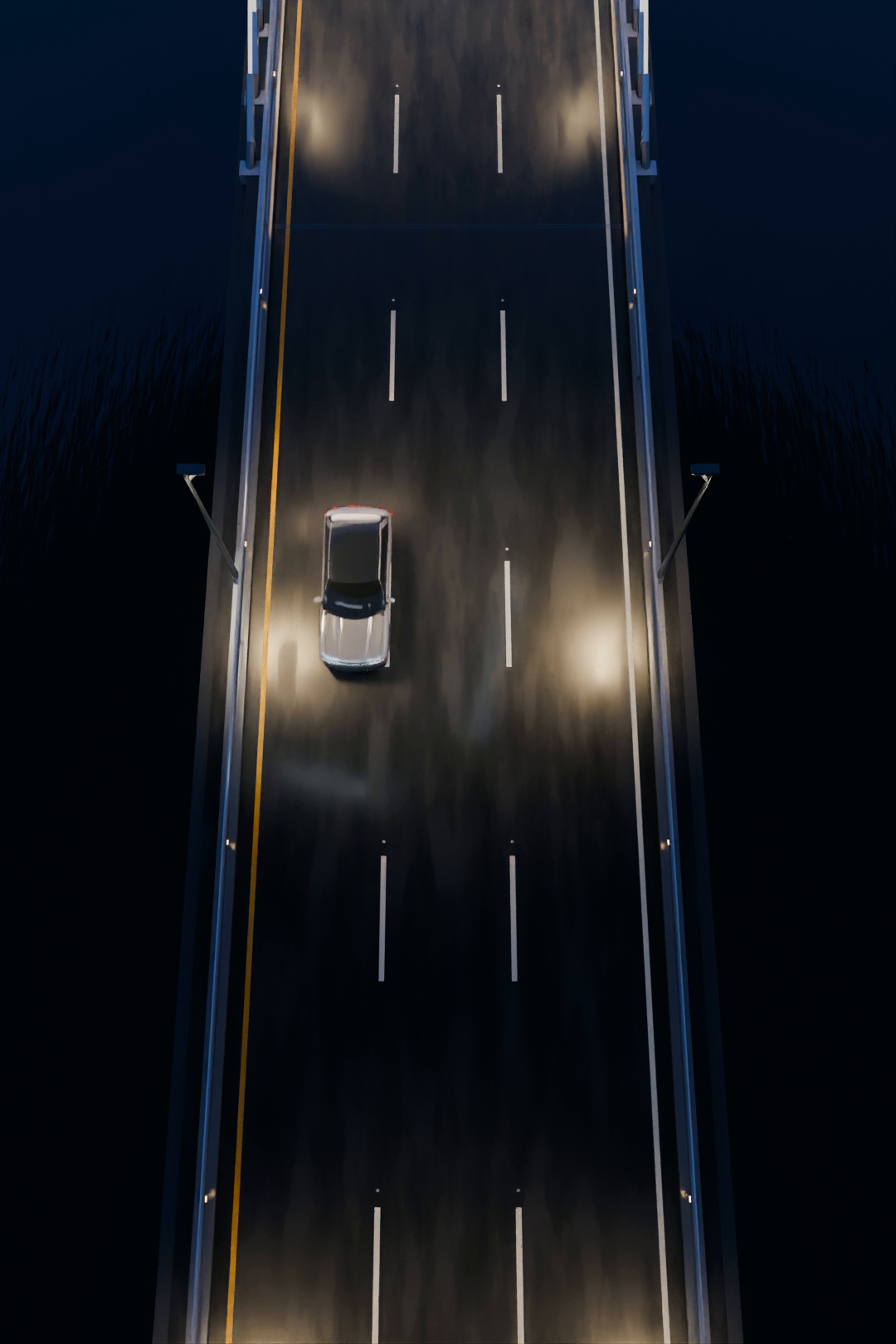}\par\vspace{1pt}
{\sffamily\bfseries\footnotesize\color{pillcodefg}Drive back}\end{minipage}\par
\captionof{figure}{\textbf{Precise trajectory control across shots.} Changing the destination updates the navigation display and the car's path in both interior and exterior shots. The lower row traces the three-point turn.}\label{fig:editing}
\end{minipage}\par\addvspace{4pt}

\subsection{Multi-shot video continuation}\label{sec:continuation}\label{sec:continue}

\topic{Continuing a scene from a previous delivery}
In \emph{After Hours}, the first delivery follows a whale swimming east past the gallery's arched windows. A later request calls for the whale to swim back. With all delivered frames frozen, \mbox{Polyphony} appends the westward passage using the same gallery geometry, whale model, generated shoal and lighting (\fig{whale}). In the wide shot, the whale passes behind the window frames as camera-aligned light shafts match the shoal to the gallery lighting.

\par\addvspace{4pt}\noindent\begin{minipage}{\linewidth}
\setlength{\parskip}{0pt}\setlength{\tabcolsep}{0pt}
\scenerowheader[pillcodebg]{pillcodefg}{After Hours}{Outbound and return passages through the same gallery}
\newcommand{\whlabel}[2][pillfg]{{\sffamily\bfseries\footnotesize\color{#1}#2}}
\begin{tabular*}{\linewidth}{@{\extracolsep{\fill}}cccc@{}}
\multicolumn{2}{c}{\whlabel[pillcodefg]{Outbound pass \enspace $\longrightarrow$}}&
\multicolumn{2}{c}{\whlabel{$\longleftarrow$ \enspace Return pass}}\\[1pt]
\includegraphics[width=.245\linewidth]{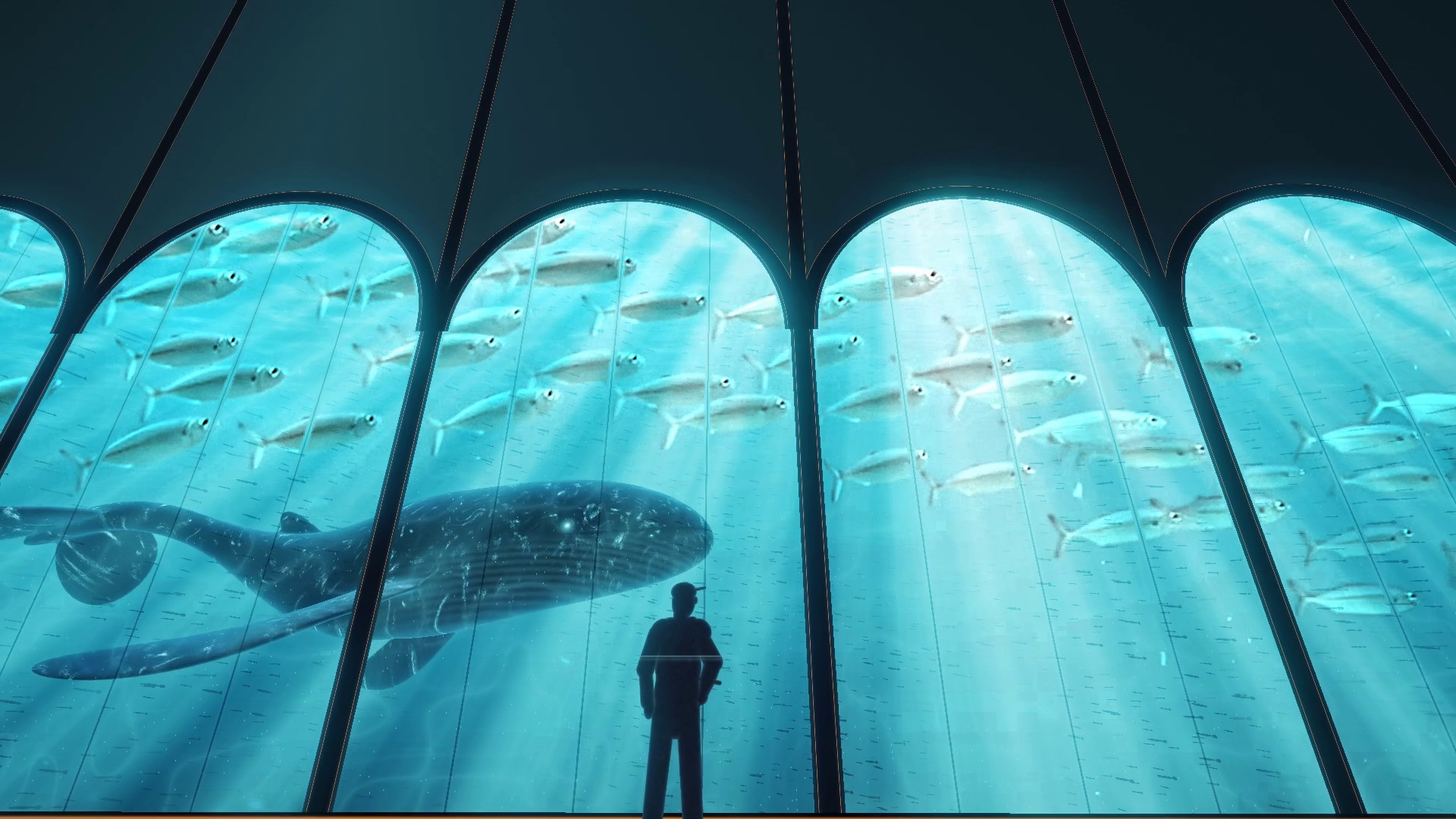}&\includegraphics[width=.245\linewidth]{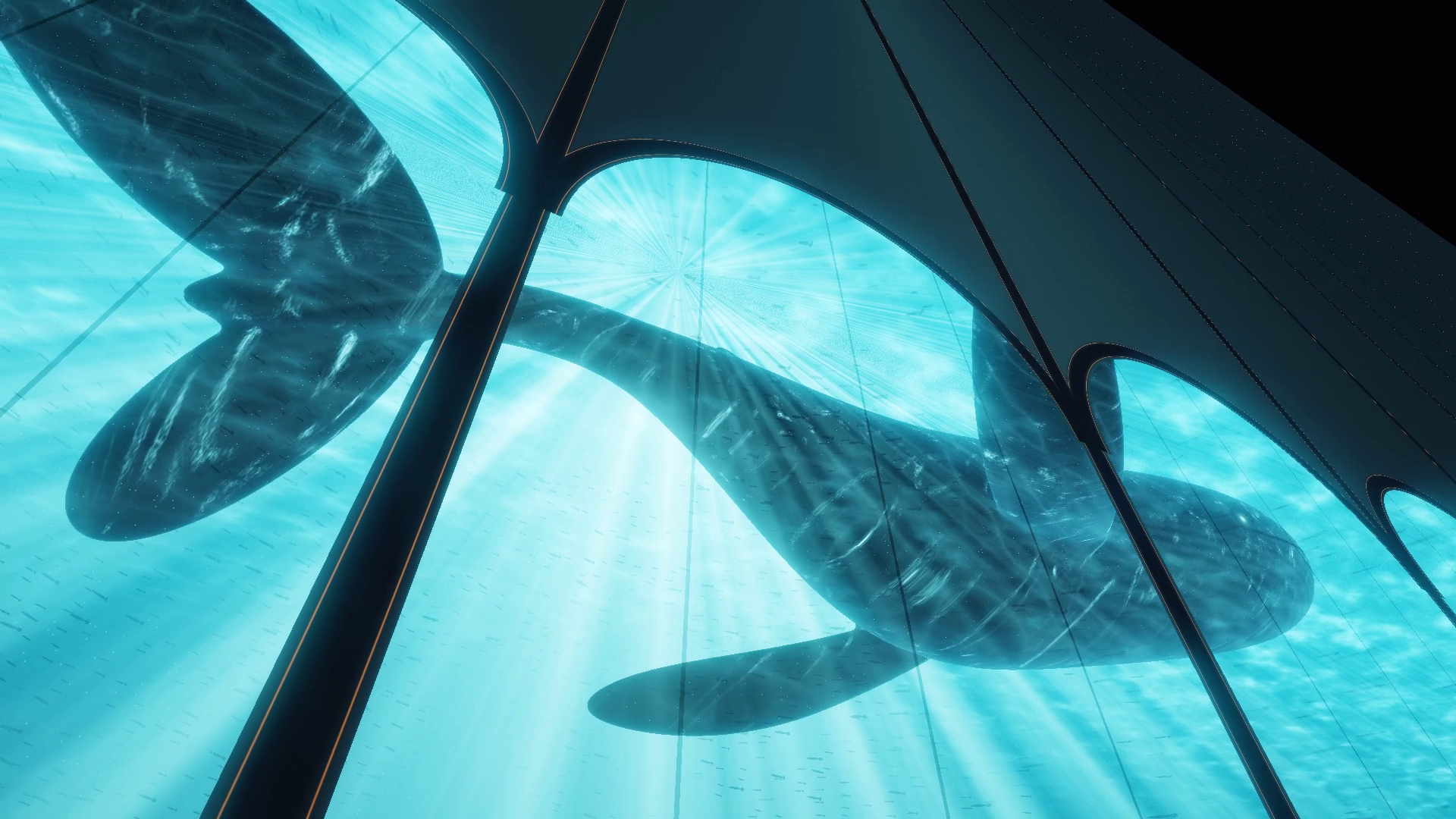}&\includegraphics[width=.245\linewidth]{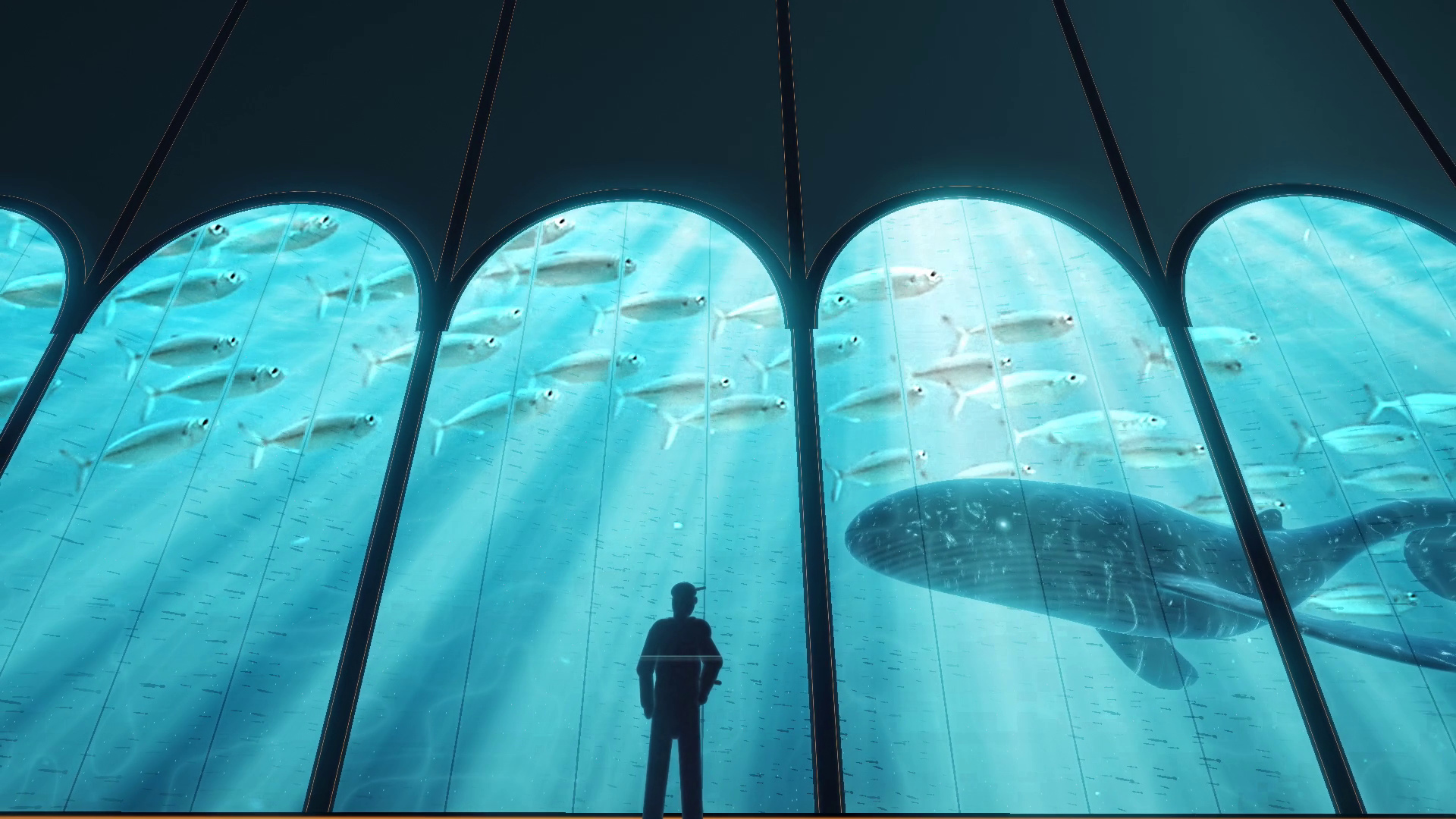}&\includegraphics[width=.245\linewidth]{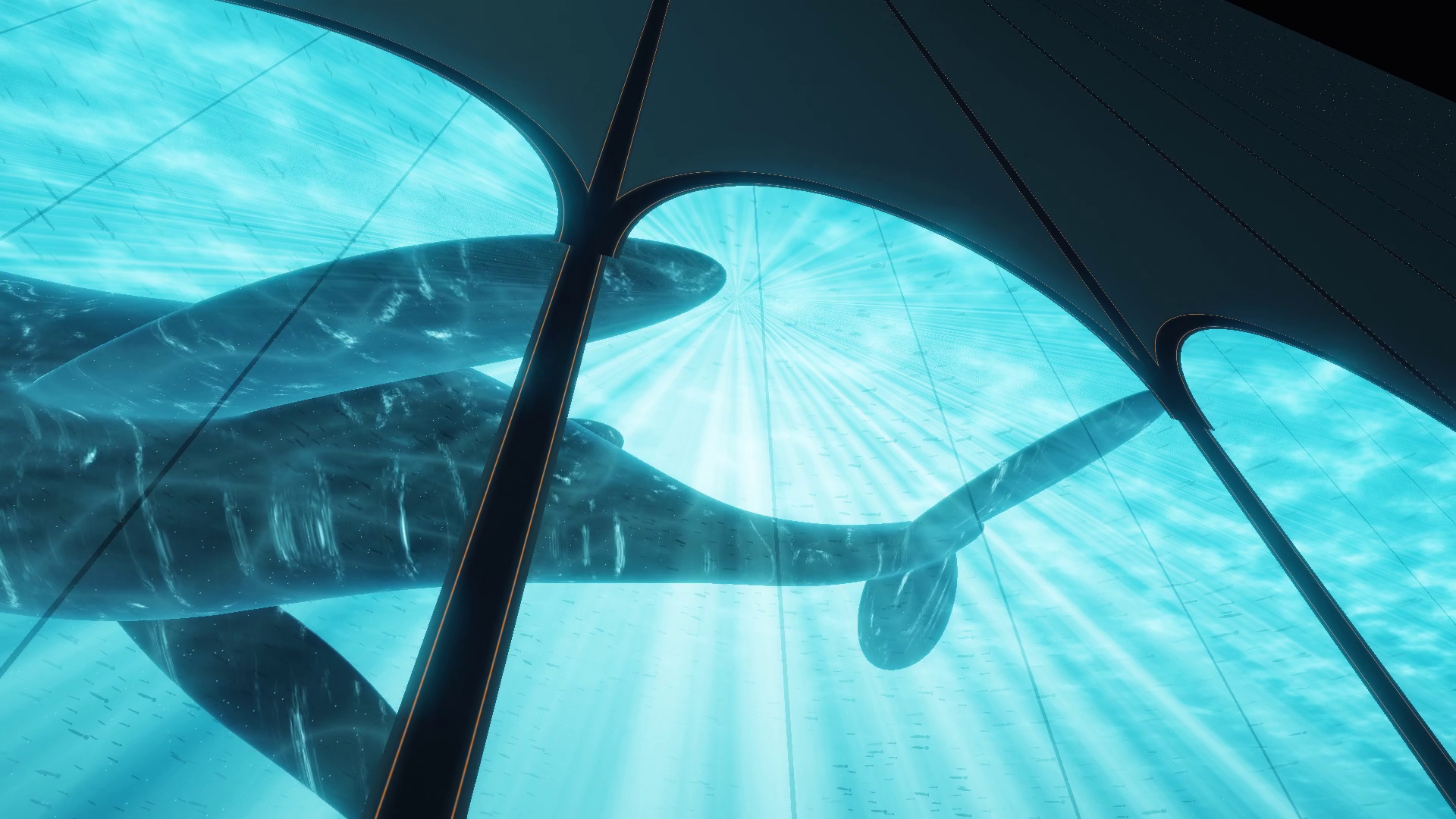}\\[2pt]
\whlabel{Generated shoal}&\whlabel{Rendered lighting}&\whlabel[pillpixelfg]{New foreground only}&\whlabel[pillcodefg]{Water restored}\\[1pt]
\includegraphics[width=.245\linewidth]{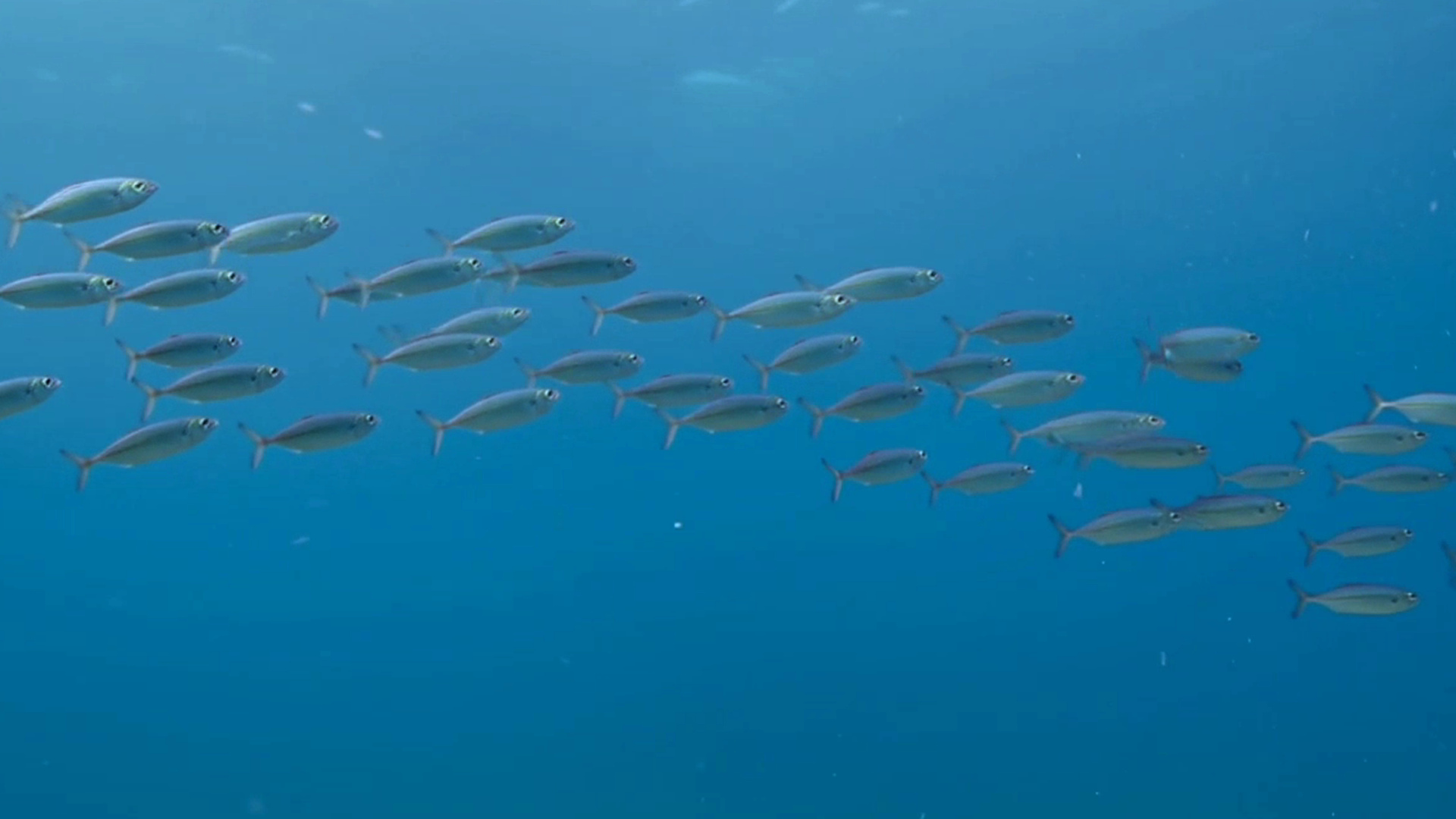}&\includegraphics[width=.245\linewidth]{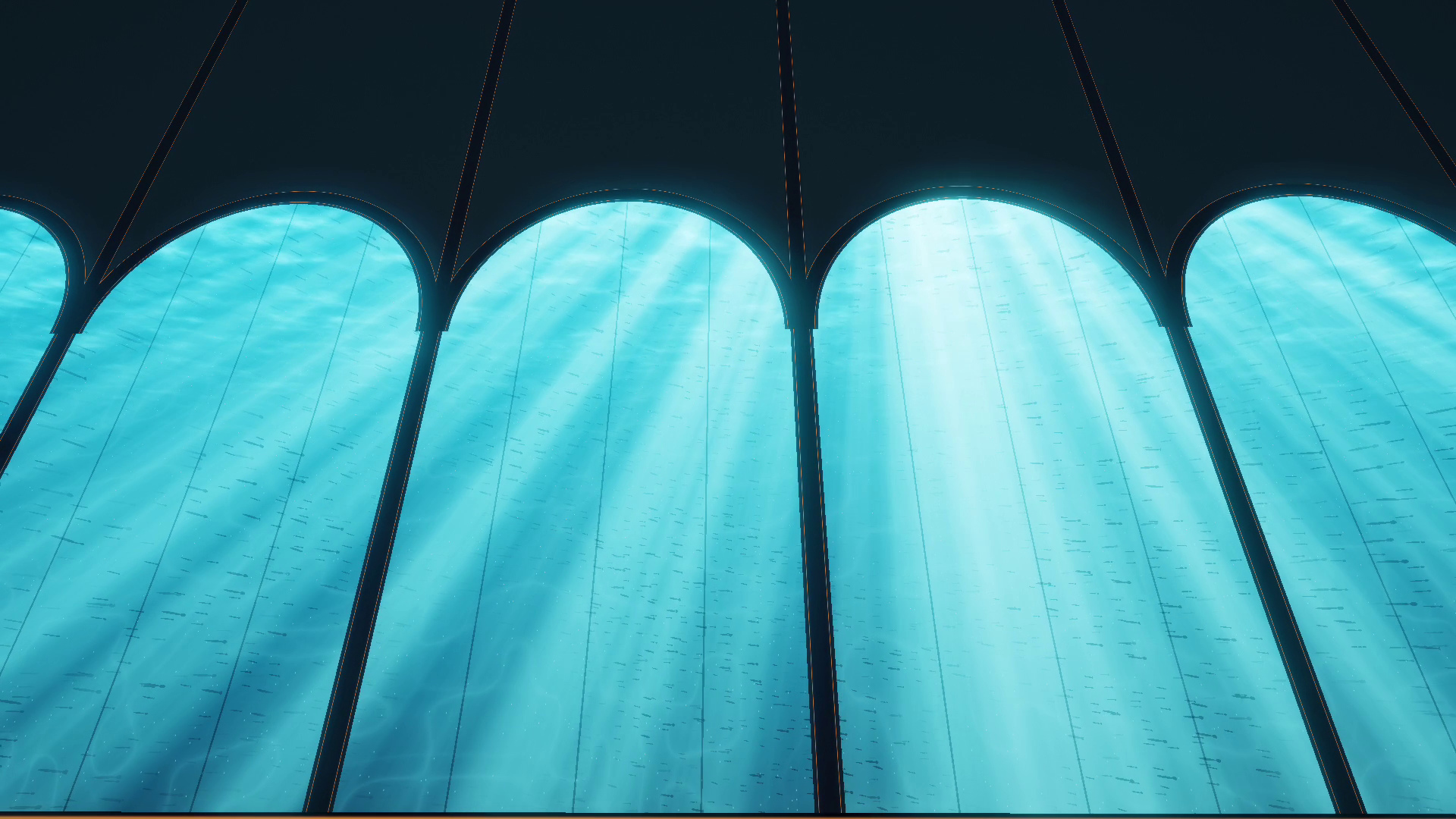}&\includegraphics[width=.245\linewidth]{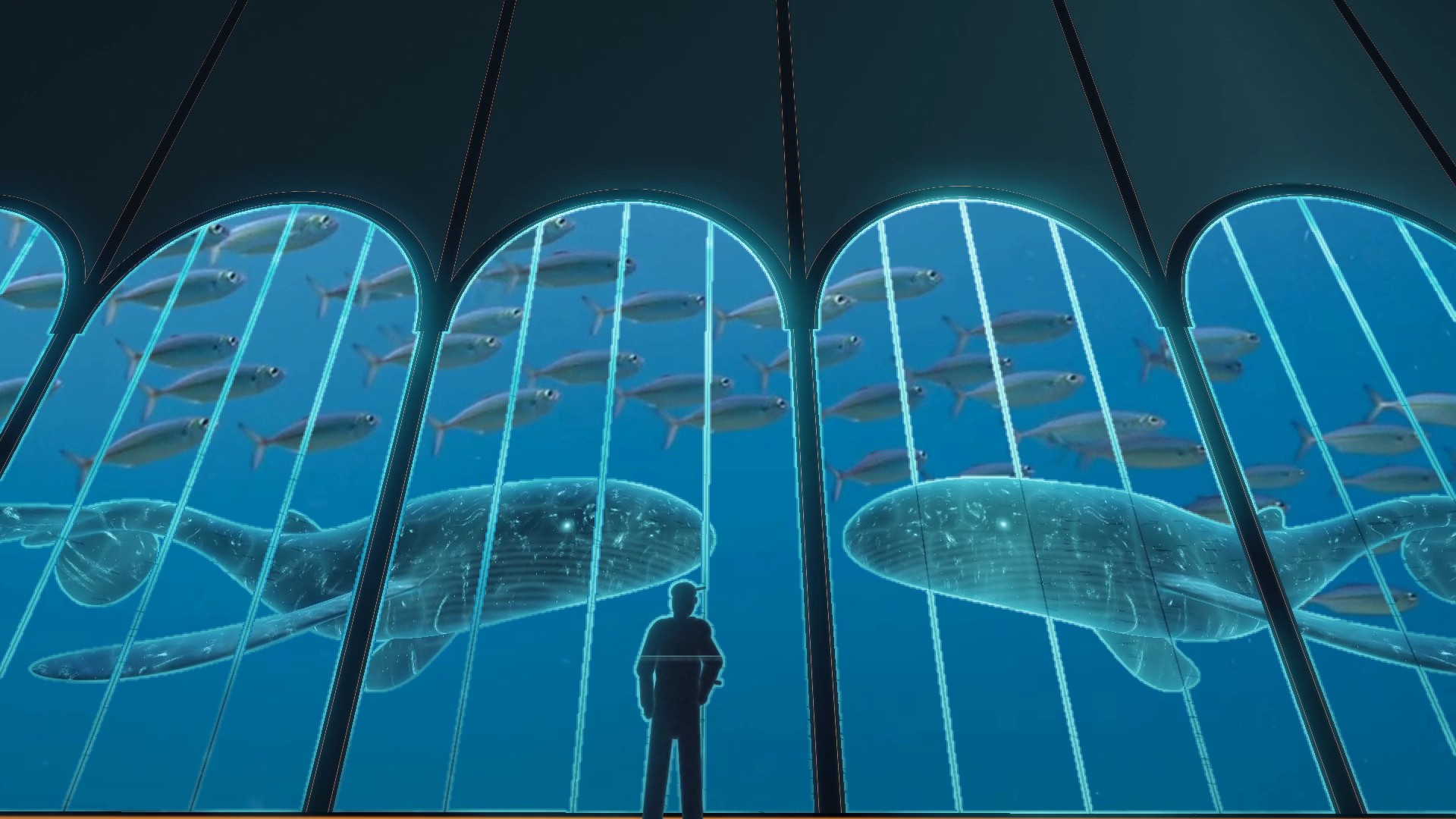}&\includegraphics[width=.245\linewidth]{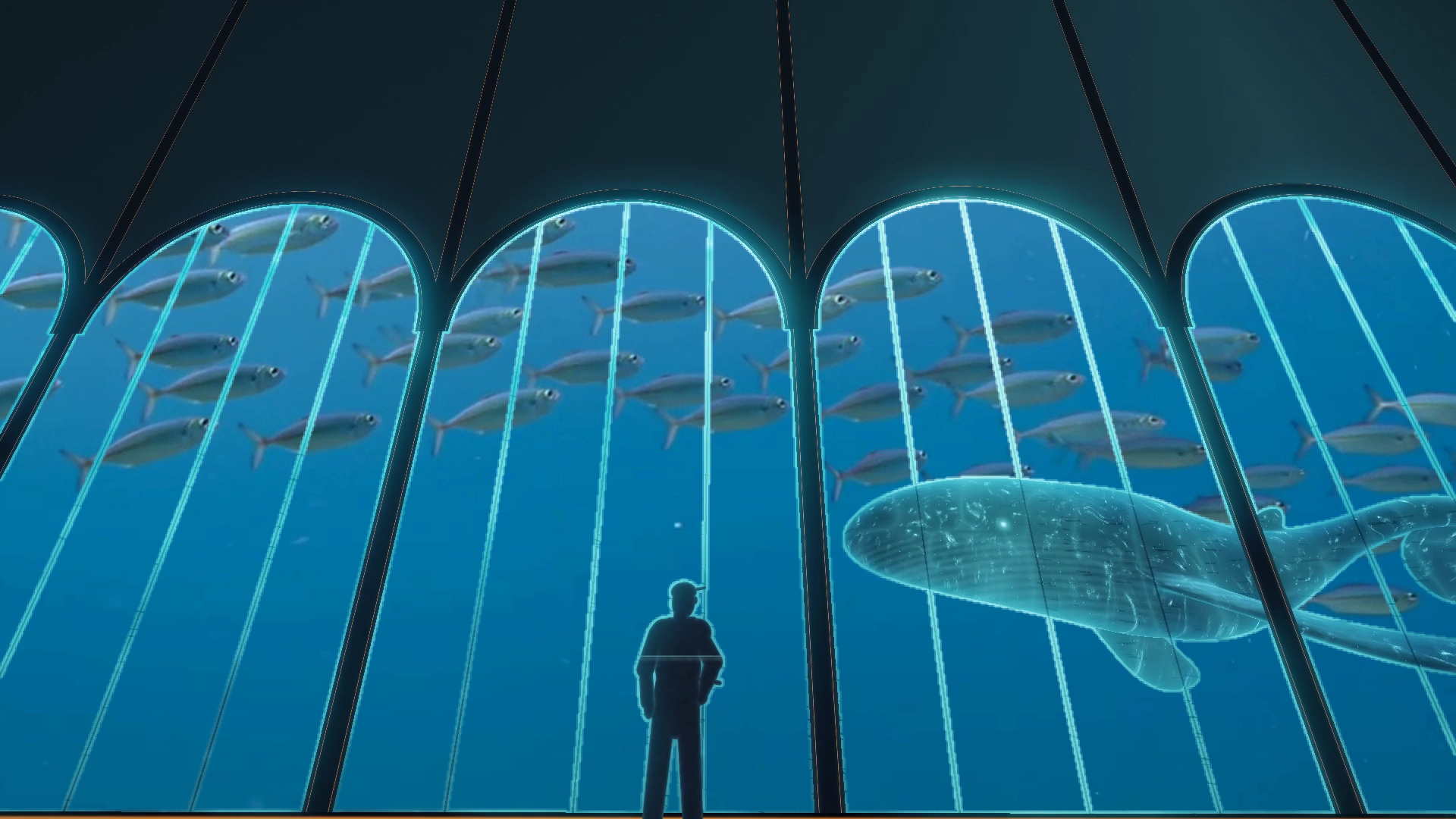}
\end{tabular*}\par
\captionof{figure}{\textbf{Spatial continuity and background recovery.} The return sequence preserves the gallery lighting and keeps the shoal behind the whale. A separate comparison without lighting correction (bottom right) shows how restoring the newly exposed water removes the original silhouette.}\label{fig:whale}
\end{minipage}\par\addvspace{4pt}

\topic{Restoring the view behind the whale}
In a separate test, we reconstruct the return view from the outbound frames. Overlaying the returning whale alone leaves the original silhouette visible in all 192 frames of the wide shot (\fig{whale}, \emph{New foreground only}). Updating the masks and recompositing the area covered by either whale position restores the water and matches a full reconstruction sample for sample.

\topic{Extending a broadcast in successive deliveries}
We extend a 60~fps Unity-and-H3 basketball broadcast from 5:00 to 10:00 and then to 11:17.6. Each extension begins with a pass in flight. \mbox{Polyphony} completes the committed pass and plans the subsequent possessions. The two extensions add 18,000 and 4,656 frames, bringing the game from 18 possessions to 35 and finally 39.

\topic{Resuming a pass in flight}
Forge~11 releases the first inbound pass at frame~17,982 with the score at 81--84. The first delivery ends 17 frames later, before the catch (\fig{handoff}). To resume play, \mbox{Polyphony} replays the controls in $P_1$ to recover player poses, velocities and the ball trajectory. It blends player and camera motion into the new play and renders only the extension. Forge~5 catches the ball at frame~18,017 and starts the drive that leads to a tying three-pointer at frame~18,839.

\par\addvspace{6pt}\noindent\begin{minipage}{\linewidth}\setlength{\parskip}{0pt}
\scenerowheader[pillcodebg]{pillcodefg}{Basketball Broadcast (60~fps)}{Mid-flight pass continuation across the 5:00 delivery boundary}
\centering
\begin{tikzpicture}
\definecolor{extensionplay}{HTML}{624391}
\node[anchor=south west,inner sep=0pt,outer sep=0pt] (play) at (0,0){\includegraphics[width=.96\linewidth]{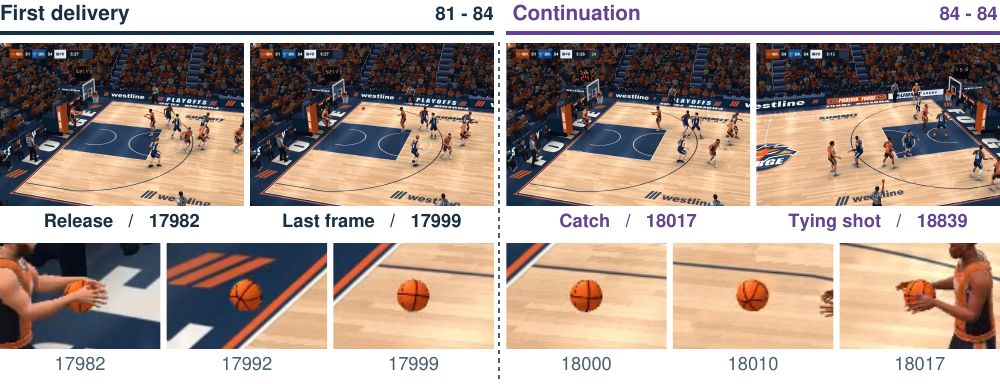}};
\begin{scope}[x={(play.south east)},y={(play.north west)}]
\node[anchor=base east,inner sep=0pt,outer sep=0pt,text=extensionplay,font=\sffamily\bfseries\fontsize{8.54}{9}\selectfont] at (.901,0.9456522){81 - 84};
\draw[extensionplay,line width=.68pt,-latex] (.909,0.9631424) -- (.932,0.9631424);
\end{scope}
\end{tikzpicture}\par
\captionof{figure}{\textbf{Extending long videos without interrupting ongoing actions.} The extension preserves the first five minutes and picks up the pass in midair (dashed line), following play through the catch and the tying shot.}\label{fig:handoff}
\end{minipage}\par\addvspace{5pt}

At 10:00 the teams are tied at 94--94 and a second inbound pass is in flight. Tide~8 receives the ball at frame~36,017. The final 77.6~s take the game to 99--98. During this extension, \mbox{Polyphony} inserts two H3-generated player reactions between baskets and inbounds, followed by a final reaction to the game-winning shot. Arena audio continues across cuts.

\topic{Continuity at the two boundaries}
We inspected 36 frames around each boundary and measured ball motion from the recorded 3D coordinates of the ball's center. Across the first boundary, the ball traveled 14.37~cm, compared with a median frame-to-frame displacement of 14.57~cm elsewhere in the same pass. The corresponding distances at the second boundary were 15.25~cm and 15.44~cm. Decoded YUV digests confirmed exact preservation of all 18,000 and 36,000 previously delivered frames, respectively. The mixer retained the original audio and applied a 175~ms crossfade at each join.
\par

\begingroup\fontsize{10.1}{12.6}\selectfont\subsection{Comparative evaluation}\label{sec:compare}\label{sec:source}\label{sec:direct}
We compare \mbox{Polyphony} (\emph{Ours} in figures and tables) with two single-modality baselines across three productions. We then compare the workflows of \mbox{Polyphony} and \emph{Direct Codex}, a single-session coding agent, on successive revisions to \emph{City}.

\topic{Single-modality baselines}
We derive shot-level briefs from selected \mbox{Polyphony} sequences and provide the same creative instructions to both baselines. \fig{comparisons} compares the resulting programmatic renders (\emph{Code only}) and native MiniMax~H3 takes (\emph{H3 only}) with the corresponding \mbox{Polyphony} shots.
\begin{itemize}
 \setlength{\itemsep}{1pt}\setlength{\leftmargin}{1em}\setlength{\parskip}{0pt}\setlength{\topsep}{2pt}
 \item \emph{City (two actions in one view)}: The task was to delay the train by three seconds without changing the noodle lift. \emph{Code only} and \mbox{Polyphony} both achieve the requested delay of 72 frames at 24~fps, while \emph{H3 only} retains the original timing. In \emph{Code only}, the noodles rise in rigid parallel strands. \mbox{Polyphony} shifts the train and its sound together, preserving the natural motion of the noodle lift and the dining sounds.
 \item \emph{After Glow (hand contact and label fidelity)}: \emph{Code only} renders the product lettering clearly but produces less natural finger motion during the pull. \emph{H3 only} captures the contact but distorts the small print on the can. \mbox{Polyphony} uses a synthesized close-up for the pull and returns to the rendered can and its reflection against moving ocean spray.
 \item \emph{Basketball (fixed overhead view)}: We render the dunk in \fig{longform} as a five-second shot. At 2.25~s, \emph{Code only} and \mbox{Polyphony} show the ball at the rim from above. \emph{H3 only} follows the player from below.
\end{itemize}

\par\addvspace{4pt}\noindent\begin{minipage}{\linewidth}\setlength{\parskip}{0pt}\centering
\newcommand{\cgrid}[3]{\noindent\makebox[.328\linewidth][c]{#1}\hfill\makebox[.328\linewidth][c]{#2}\hfill\makebox[.328\linewidth][c]{#3}\par}
\newcommand{\cmphead}[1]{{\sffamily\small\bfseries\color{pillfg}#1}}
\newcommand{\cdelay}[1]{{\sffamily\footnotesize\bfseries\color{pillfg}#1\,s}}
\cgrid{\cmphead{Code only}}{\cmphead{H3 only}}{\cmphead{Ours}}\vspace{3pt}
\scenerowheader[pillbg]{pillfg}{City}{Original views \enspace / \enspace Requested train delay of 3.00~s}
\cgrid{\includegraphics[width=.328\linewidth,viewport=0 150 1920 966,clip]{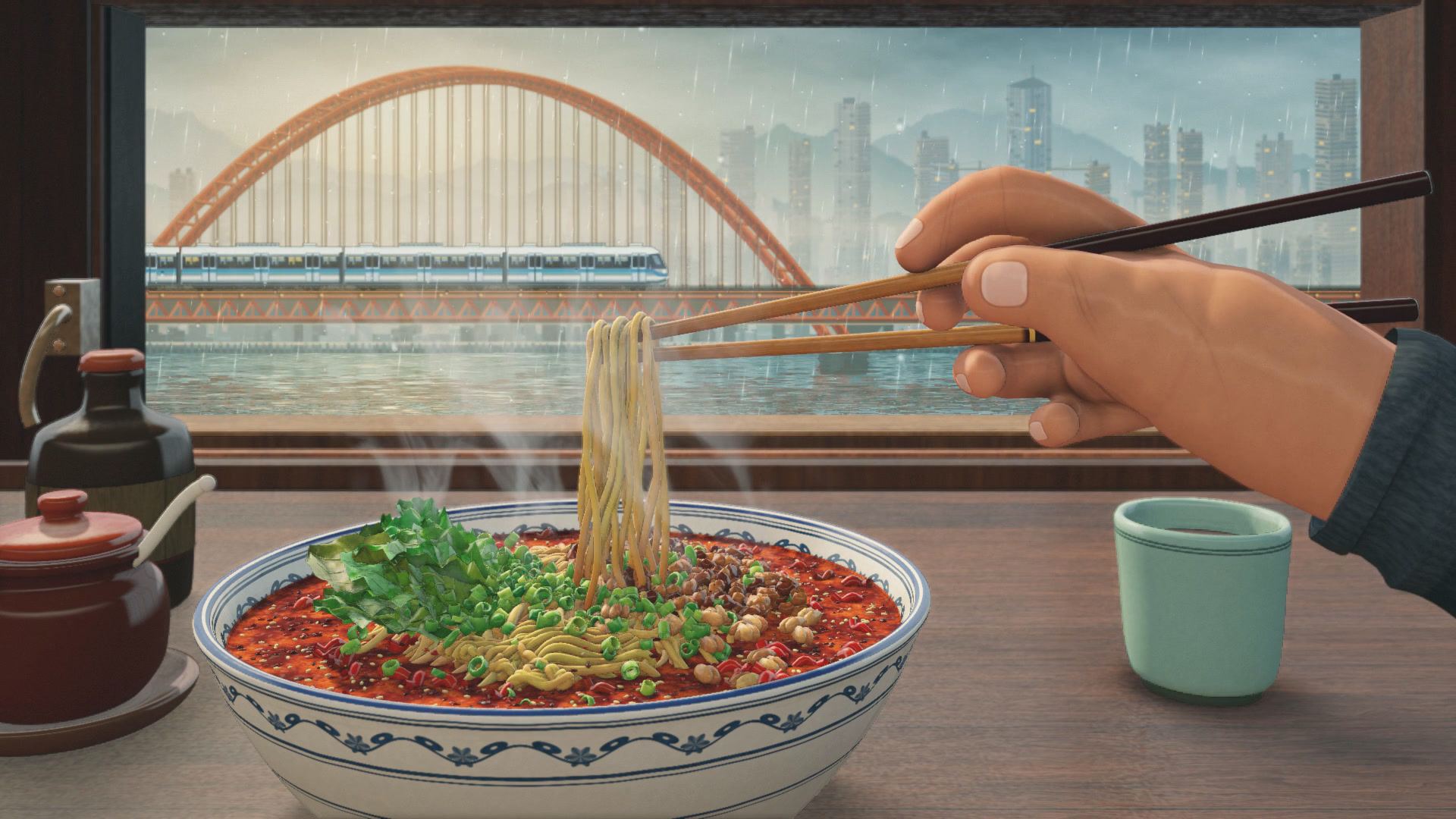}}{\includegraphics[width=.328\linewidth,viewport=0 95 1344 666.2,clip]{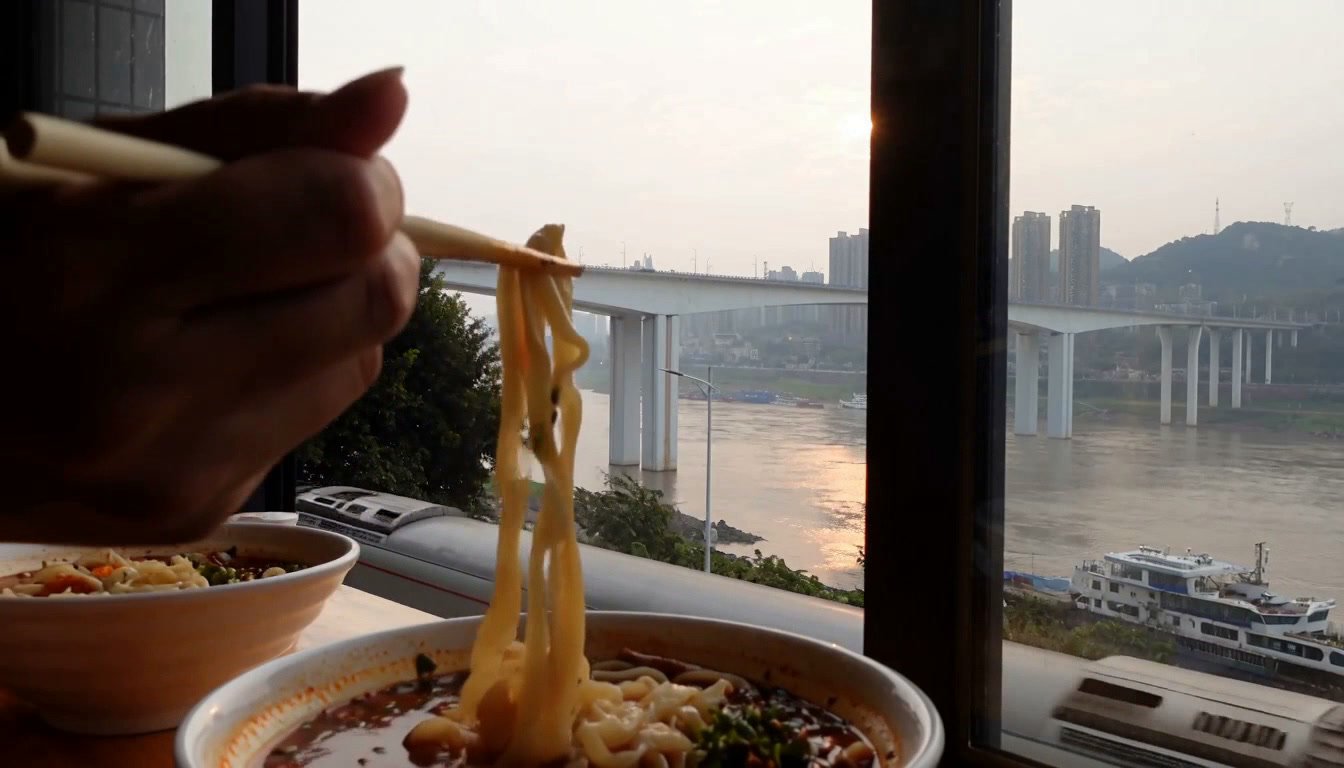}}{\includegraphics[width=.328\linewidth,viewport=0 0 1920 816,clip]{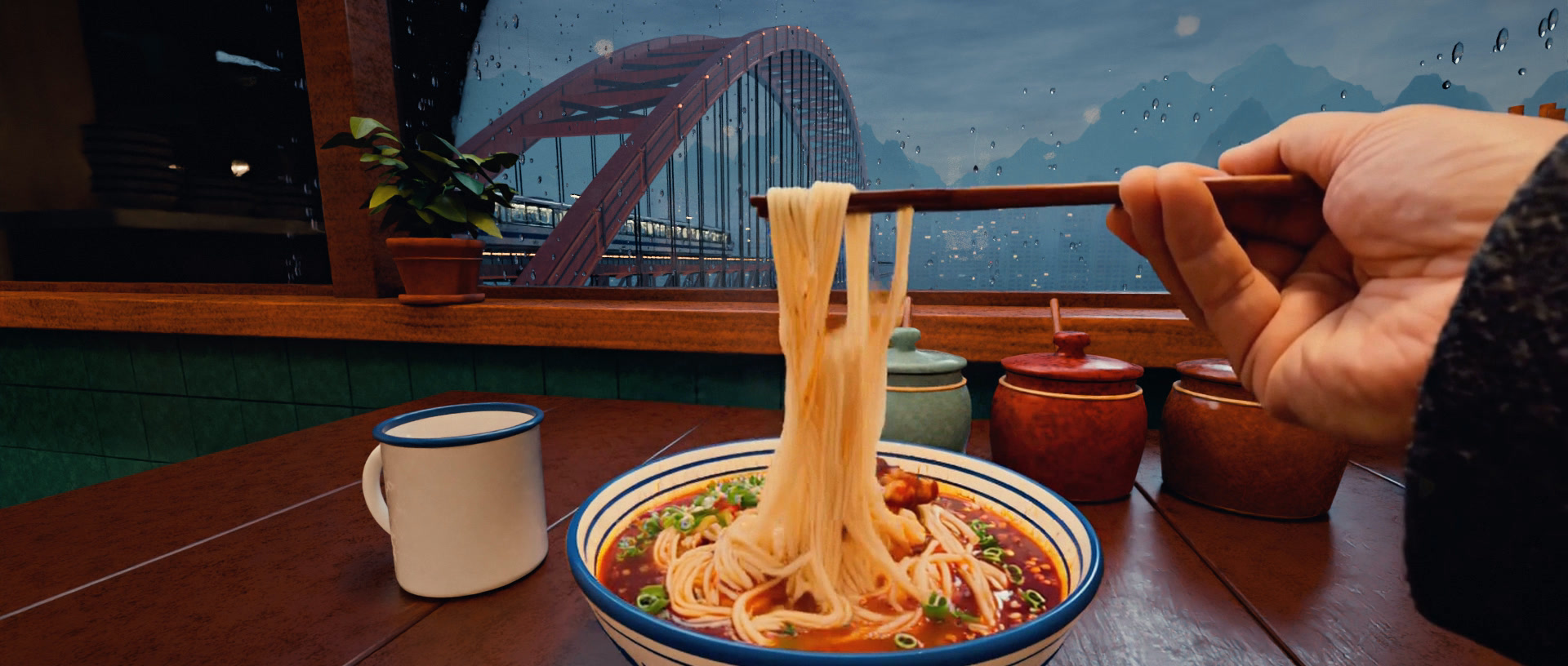}}
\vspace{1.8pt}\nointerlineskip
\cgrid{\includegraphics[width=.328\linewidth,viewport=0 2 490 160,clip]{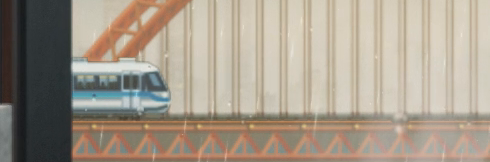}}{\includegraphics[width=.328\linewidth,viewport=0 0 490 158,clip]{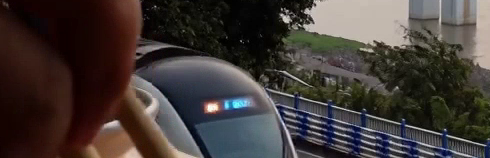}}{\includegraphics[width=.328\linewidth,viewport=0 40 490 198,clip]{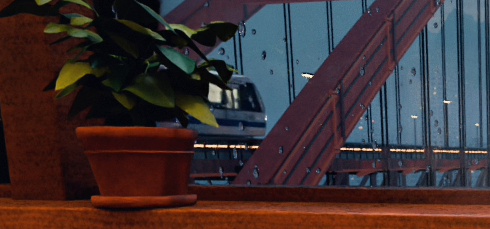}}
\vspace{1pt}\cgrid{\cdelay{+3.00}}{\cdelay{0.00}}{\cdelay{+3.00}}\vspace{4pt}
\scenerowheader[pillpixelbg]{pillpixelfg}{After Glow}{Pull-tab contact, closing shot and label detail}
\cgrid{\includegraphics[width=.328\linewidth,viewport=0 0 1920 1080,clip]{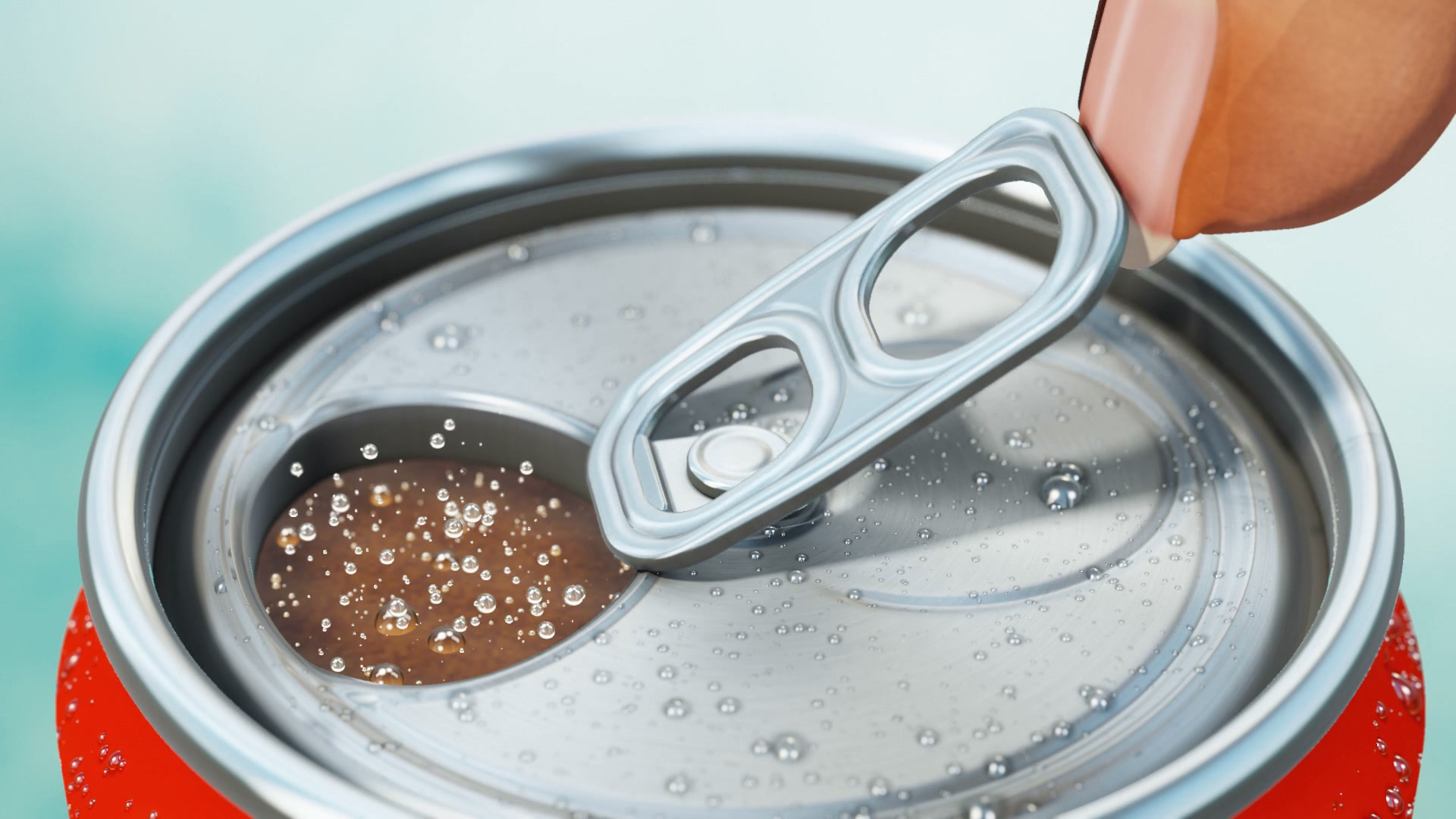}}{\includegraphics[width=.328\linewidth,viewport=0 6 1344 762,clip]{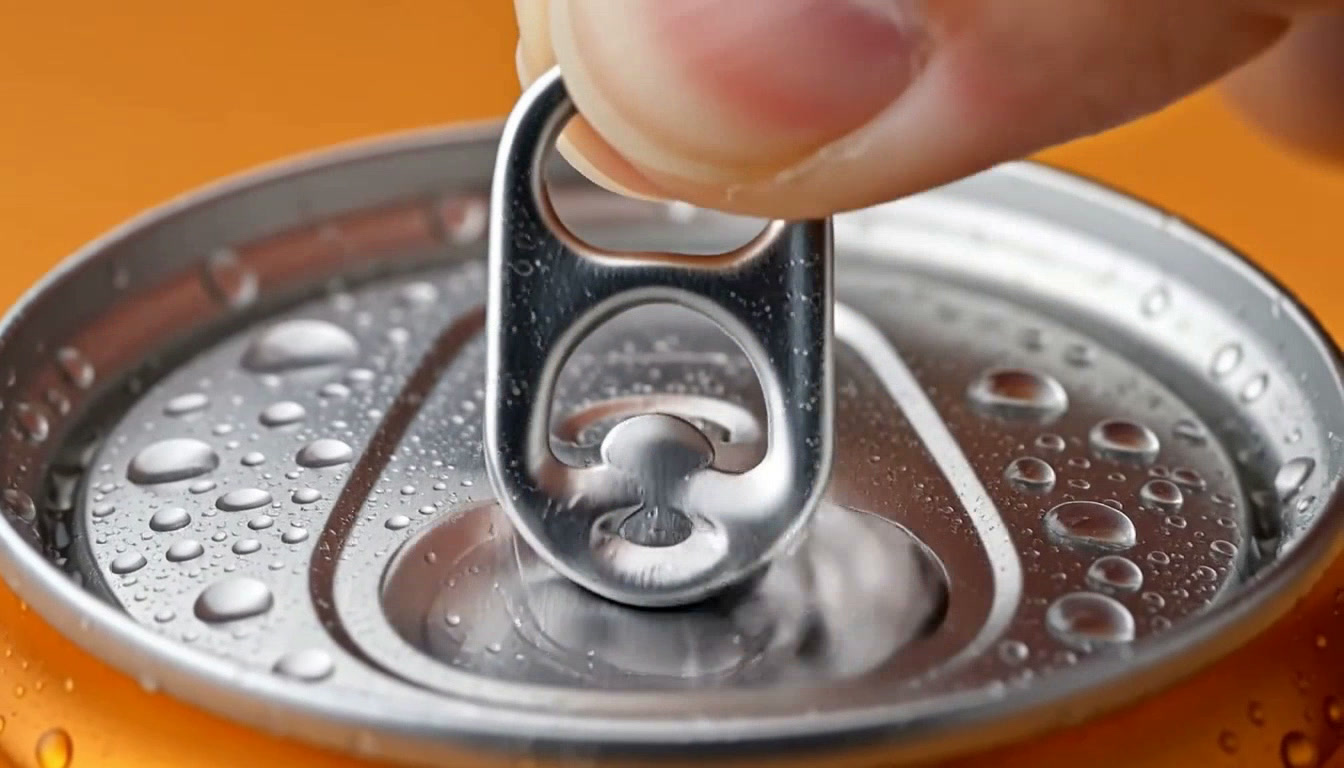}}{\includegraphics[width=.328\linewidth,viewport=0 0 1920 1080,clip]{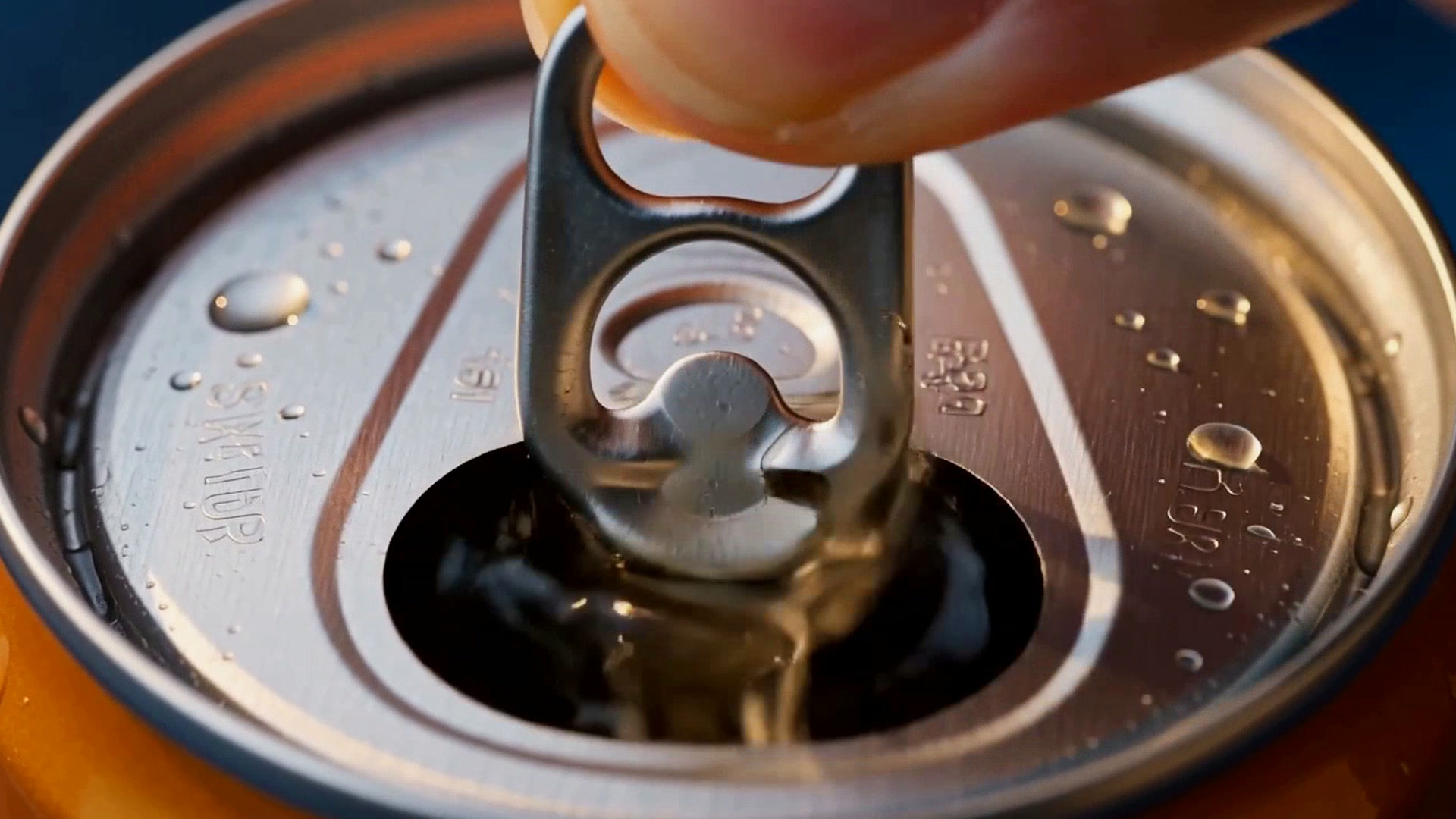}}\vspace{1.8pt}\nointerlineskip
\cgrid{\includegraphics[width=.328\linewidth,viewport=0 0 1920 1080,clip]{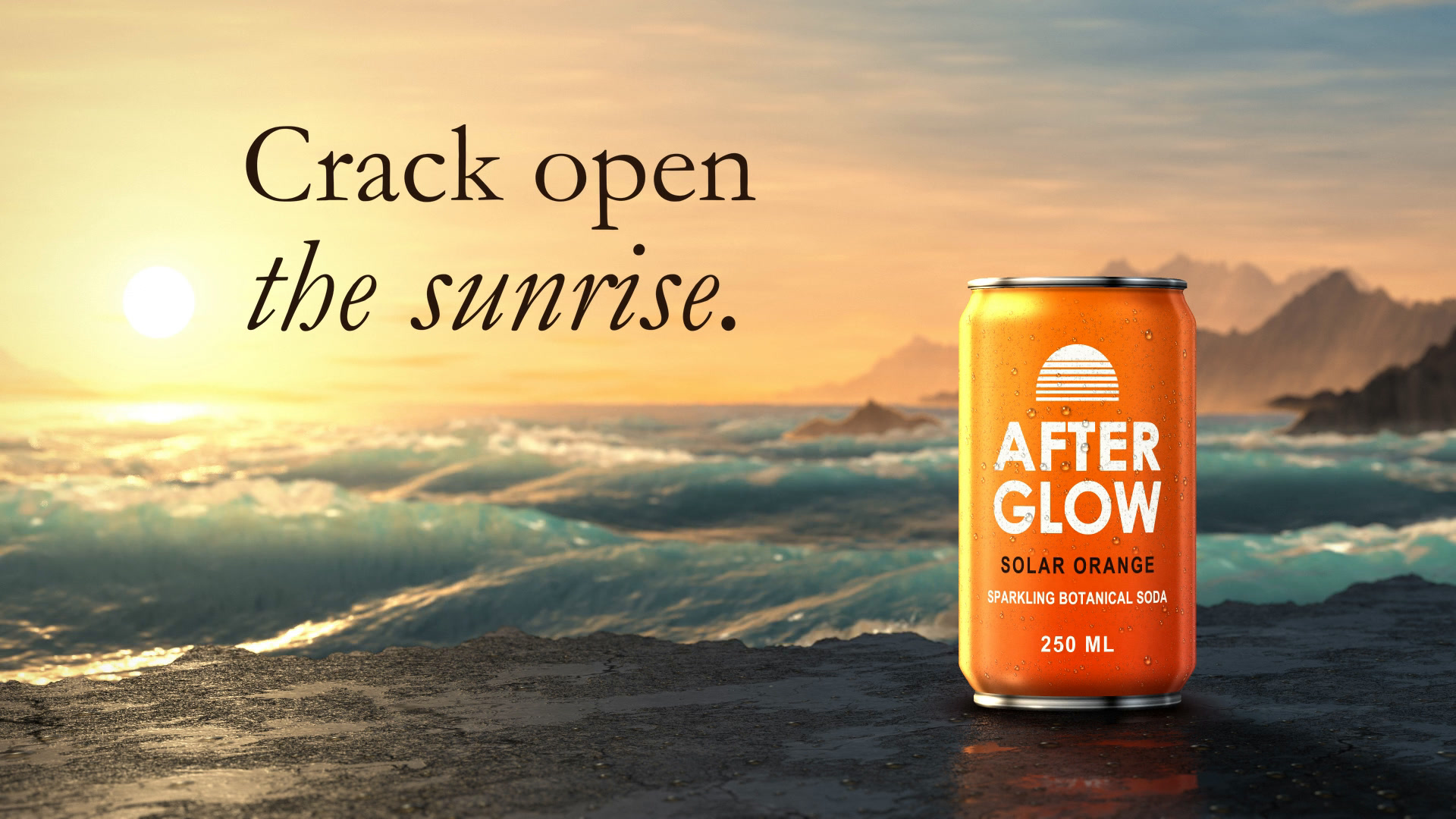}}{\includegraphics[width=.328\linewidth,viewport=0 6 1344 762,clip]{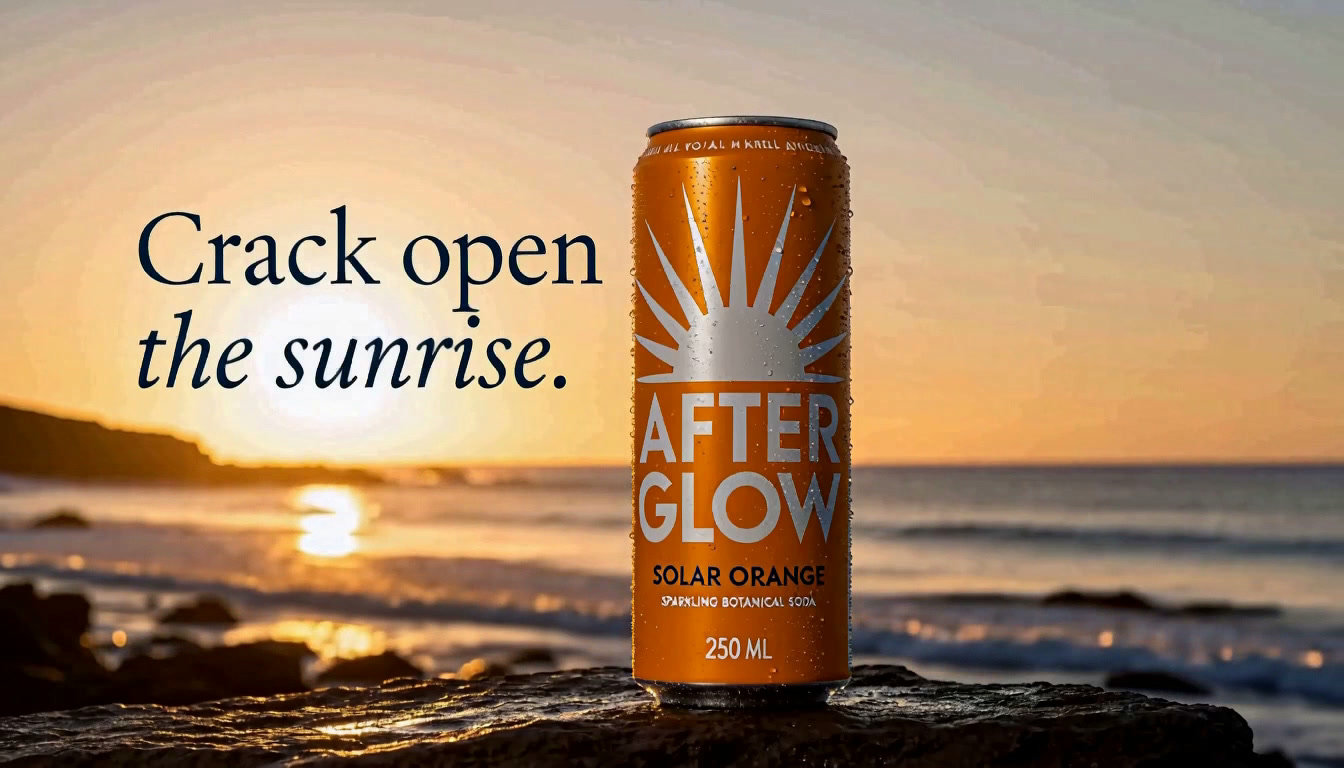}}{\includegraphics[width=.328\linewidth,viewport=0 0 1920 1080,clip]{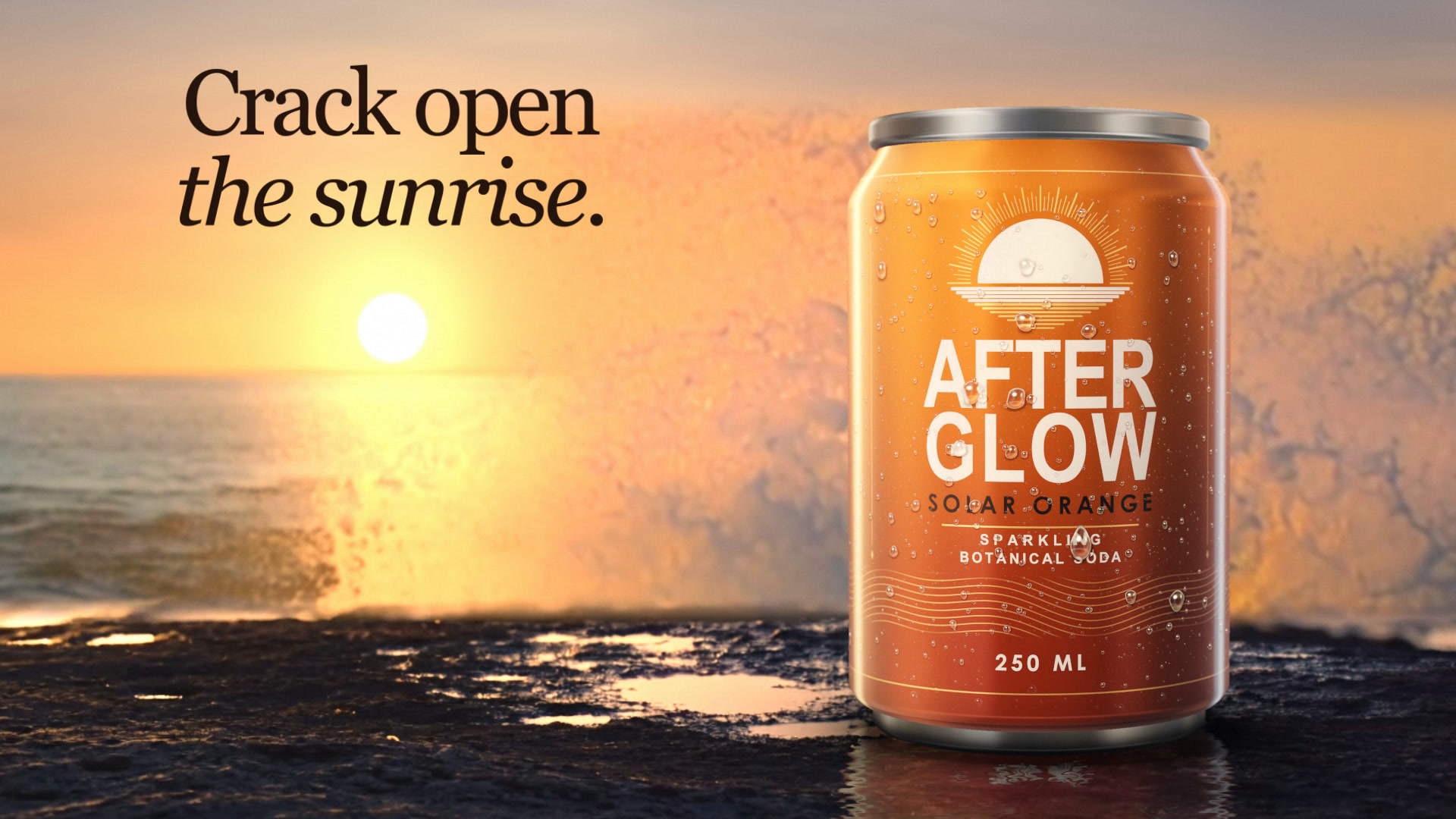}}\vspace{1.8pt}\nointerlineskip
\cgrid{\includegraphics[width=.328\linewidth,viewport=1249 269 1592 355,clip]{figure/comparisons/coast-code.jpg}}{\includegraphics[width=.328\linewidth,viewport=621 146 861 206,clip]{figure/comparisons/coast-h3.jpg}}{\includegraphics[width=.328\linewidth,viewport=1101 311 1639 446,clip]{figure/comparisons/coast-ours.jpg}}
\vspace{4pt}
\scenerowheader[pillcodebg]{pillcodefg}{Basketball}{Fixed overhead view requested \enspace / \enspace 2.25~s into each clip}
\cgrid{\includegraphics[width=.328\linewidth,viewport=0 0 1920 1080,clip]{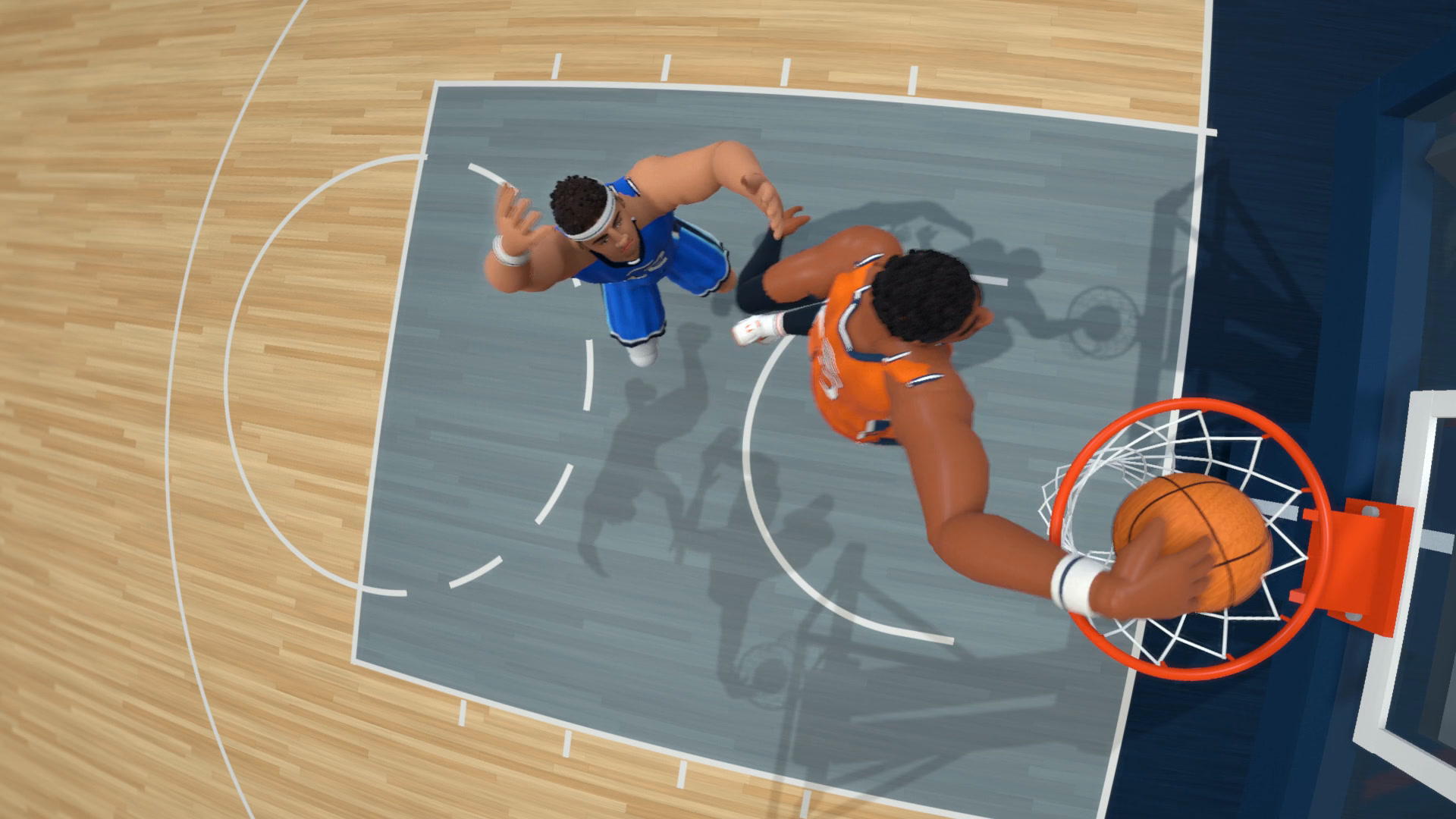}}{\includegraphics[width=.328\linewidth,viewport=0 6 1344 762,clip]{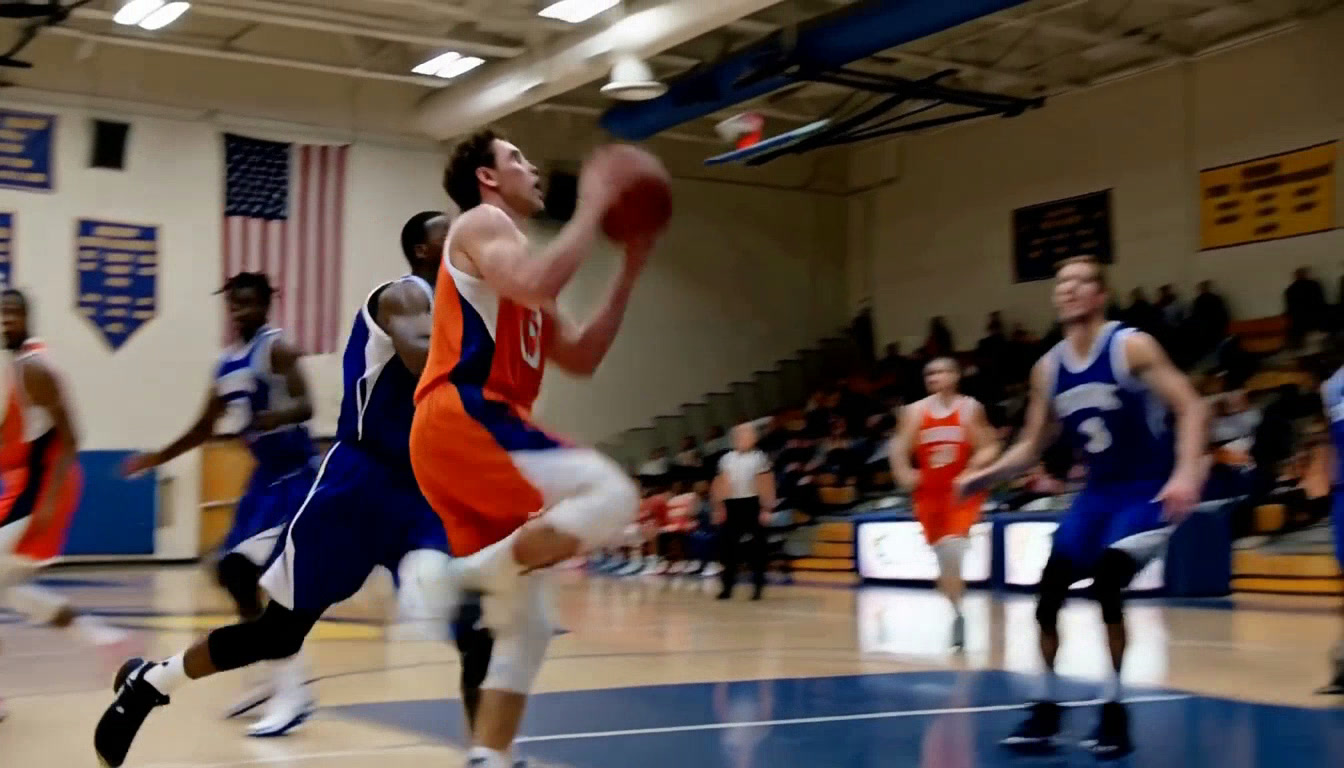}}{\includegraphics[width=.328\linewidth,viewport=0 0 1920 1080,clip]{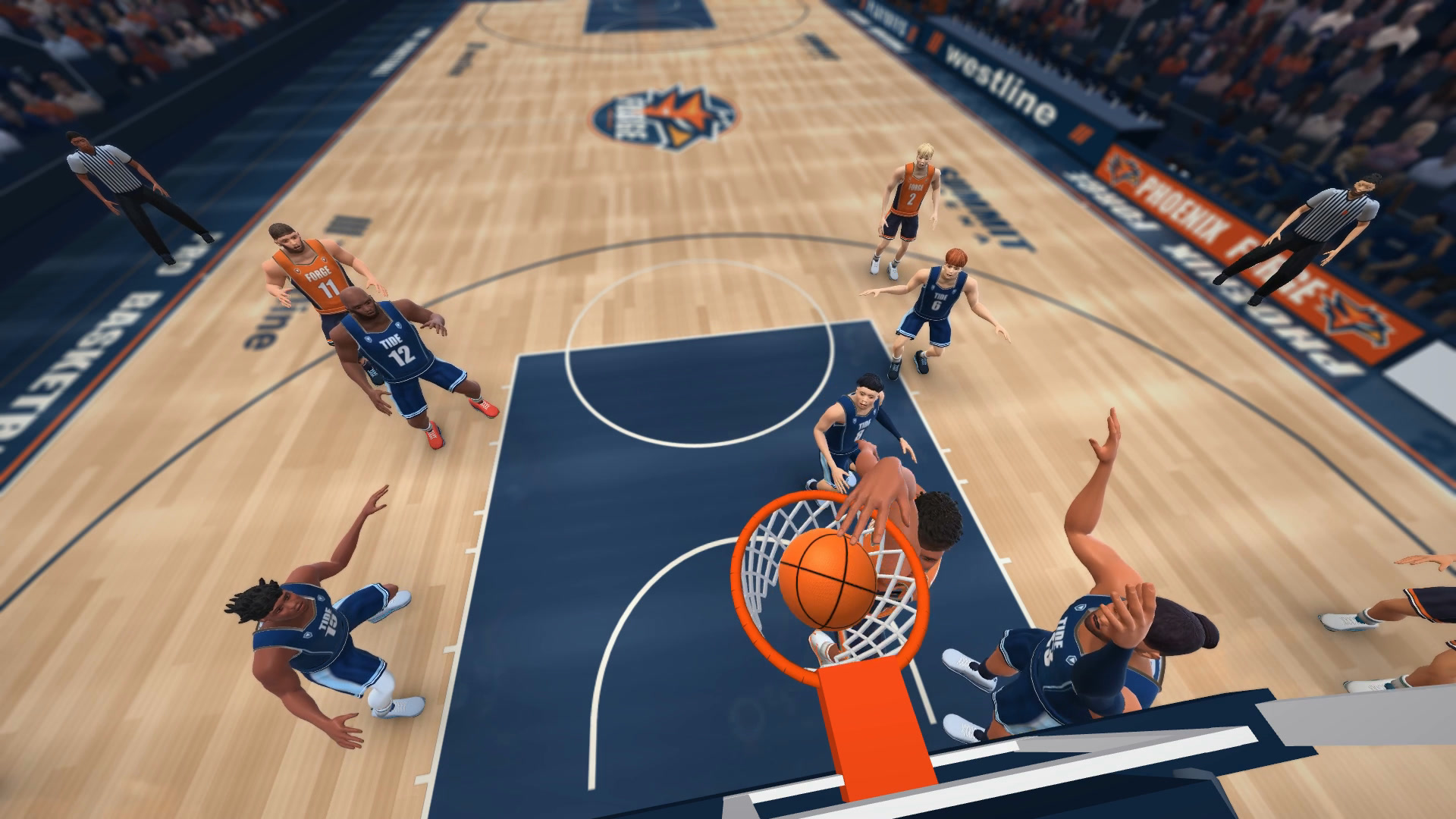}}\vspace{3pt}

\captionof{figure}{\textbf{Shot-level comparison with single-modality baselines.} The \emph{City} panels show frames from the original clips. The values below give the measured train delays after editing. The label details below the product shots show the small print at matched can widths. The last row shows each dunk 2.25~s after the start of the clip.}\label{fig:comparisons}
\end{minipage}\par\addvspace{6pt}

\roomforheading{67pt}
\topic{Workflow comparison with Direct Codex}
We examine how the two workflows reuse scene geometry and event timing when revisiting a street and replaying a train crossing from a new viewpoint. \mbox{Polyphony} and \emph{Direct Codex} each resumed their own 148-second cut of \emph{City} with the same model (GPT-6.3~Astra), tools and per-request budgets. Each pursued two branches of edits (\tabref{reuse}).

\starttable
\renewcommand{\arraystretch}{1.07}
\setlength{\tabcolsep}{4pt}
\begin{tabularx}{\linewidth}{@{}>{\raggedright\arraybackslash}p{.292\linewidth}>{\raggedright\arraybackslash}p{.318\linewidth}>{\raggedright\arraybackslash}X@{}}
\toprule
Comparison dimension & Direct Codex & Ours \\
\midrule
Scene geometry & Estimated from footage & Reused the street layout and stairs \\
New H3 takes & 1 & 0 \\
Shot construction & Reconstructed street views, one H3 take and reused footage & One continuous 13~s render followed by 5~s of reused footage \\
\midrule
Determining event timing & Estimated visually & Measured from the foreground matte \\
Geometry for a new viewpoint & Rebuilt from footage & Extended the existing bridge \\
\bottomrule
\end{tabularx}
\finishtable{\textbf{Reuse of scene geometry and event timing across revisions.}}{reuse}

\topic{Reusing scene geometry across revisions}
The camera had to retrace the route from the restaurant to the station within 18~s, passing the same shops, turns and stairs in reverse order (\fig{route}). The brief allowed cuts and one H3 take of up to 5~s. \emph{Direct Codex} reconstructed the street layout from the outbound footage. \mbox{Polyphony} rendered a continuous 13-second walk through the existing set, past the stalls and around the corner to the foot of the stairs, then reused the original ascent and platform shots.

\par\addvspace{5pt}\noindent\begin{minipage}{\linewidth}\setlength{\parskip}{0pt}\setlength{\tabcolsep}{0pt}
\newcommand{\markname}[1]{{\sffamily\footnotesize\bfseries\color{pillfg}#1}}
\newcommand{\walkdir}[3]{\shortstack[c]{{\sffamily\footnotesize\bfseries\color{#1}#2}\\[1pt]{\color{#1}$#3$}}}
\newcommand{\outward}{\walkdir{pillcodefg}{Outbound}{\longleftarrow}}
\newcommand{\inward}{\walkdir{walkpurple}{Return}{\longrightarrow}}
\definecolor{walkpurple}{HTML}{624391}
\scenerowheader[pillbg]{pillfg}{Direct Codex}{Street layout inferred from footage \enspace / \enspace One new H3 take}
\begin{tabular*}{\linewidth}{@{\extracolsep{\fill}}ccccc@{}}
&\markname{Shop doorway}&\markname{Market stalls}&\markname{Red umbrellas}&\markname{Mossy wall}\\[2pt]
\outward&\raisebox{-.5\height}{\includegraphics[width=.221\linewidth,viewport=111.75 0 561.75 306,clip]{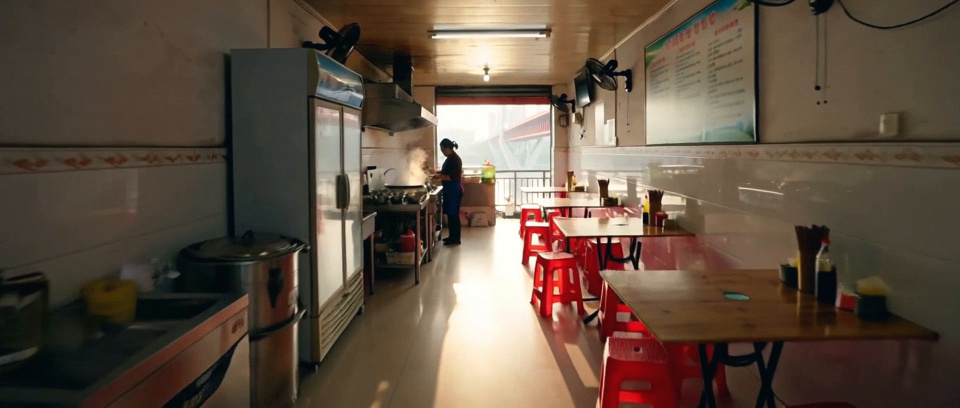}}&\raisebox{-.5\height}{\includegraphics[width=.221\linewidth,viewport=120 0 570 306,clip]{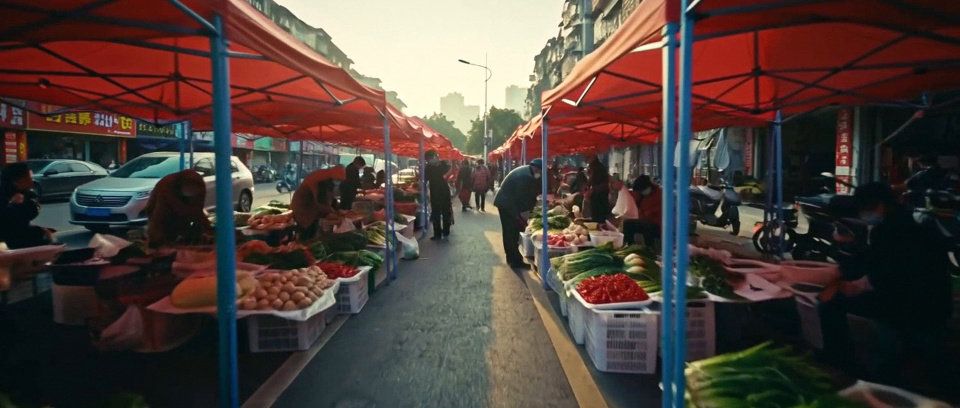}}&\raisebox{-.5\height}{\includegraphics[width=.221\linewidth,viewport=270 0 720 306,clip]{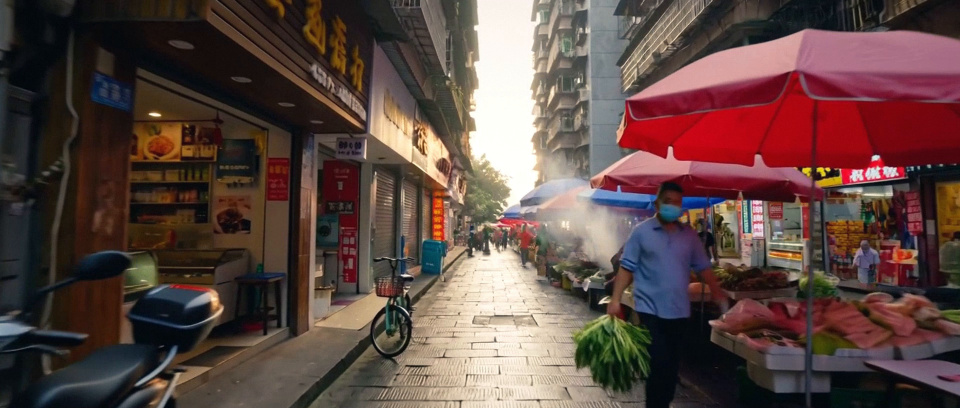}}&\raisebox{-.5\height}{\includegraphics[width=.221\linewidth,viewport=26.25 0 476.25 306,clip]{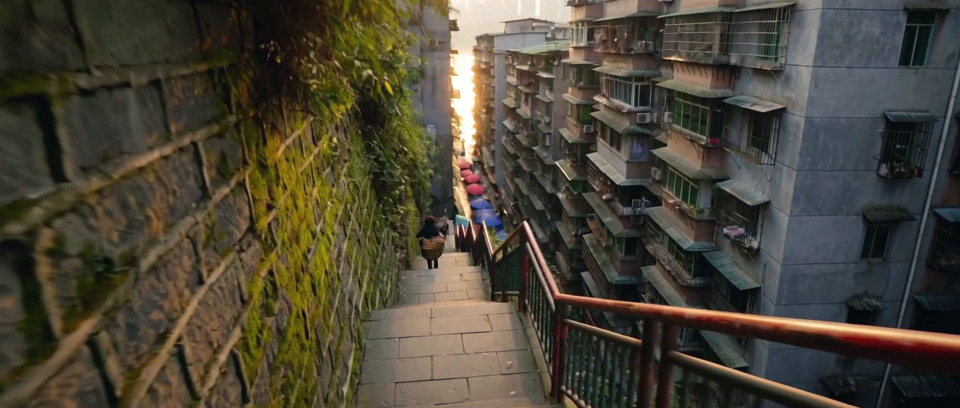}}\\\noalign{\vskip 2.5pt}
\inward&\raisebox{-.5\height}{\includegraphics[width=.221\linewidth,viewport=159.75 0 609.75 306,clip]{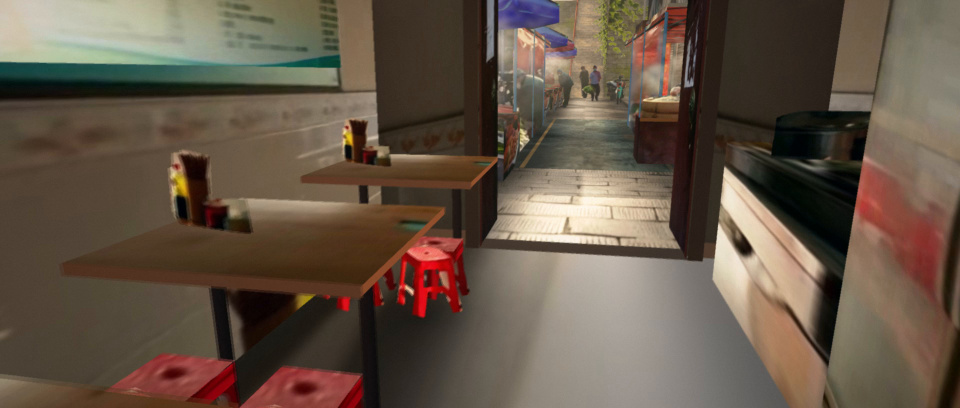}}&\raisebox{-.5\height}{\includegraphics[width=.221\linewidth,viewport=120 0 570 306,clip]{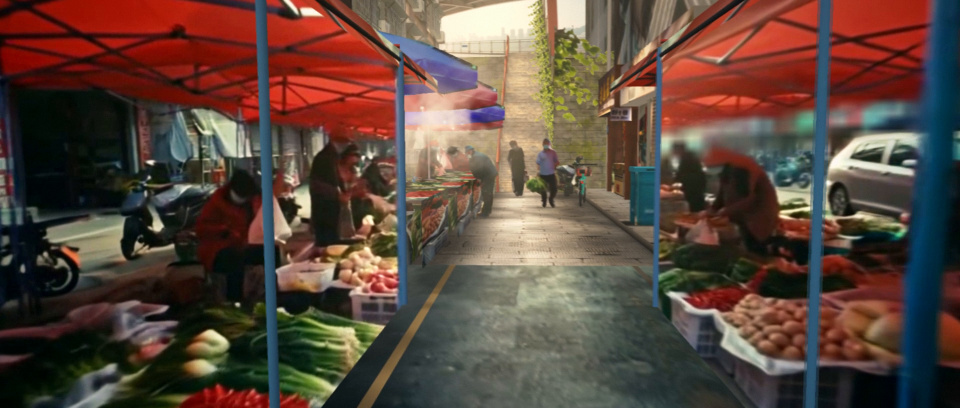}}&\raisebox{-.5\height}{\includegraphics[width=.221\linewidth,viewport=0 0 450 306,clip]{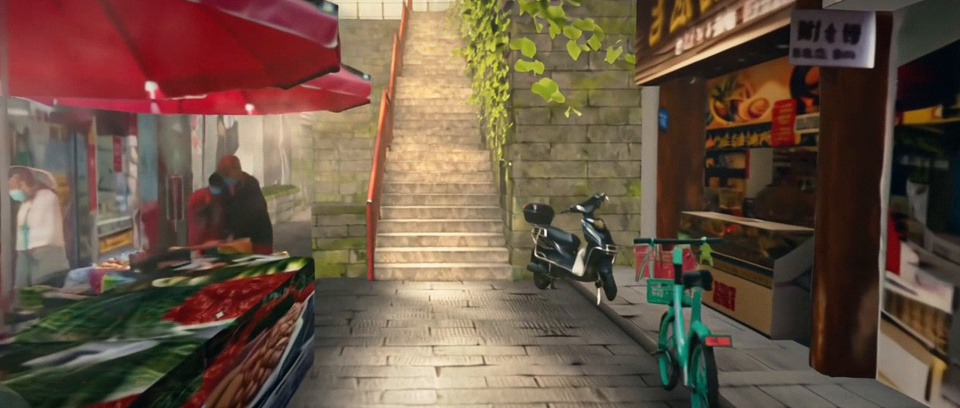}}&\raisebox{-.5\height}{\includegraphics[width=.221\linewidth,viewport=262.5 0 712.5 306,clip]{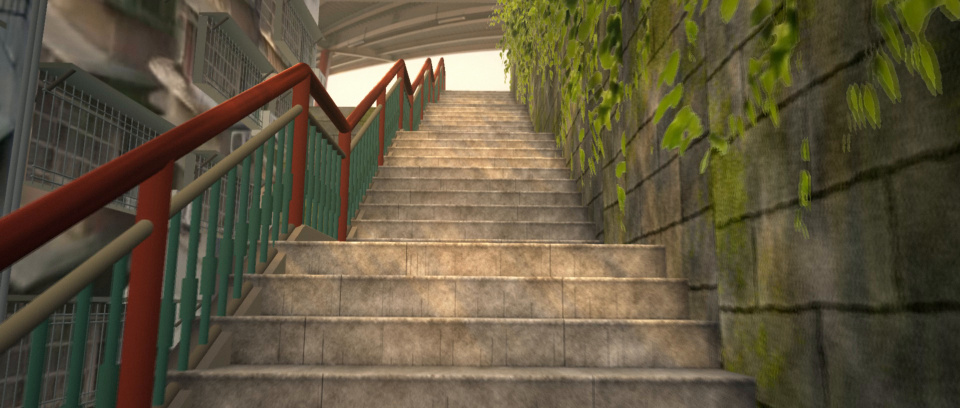}}
\end{tabular*}\par\vspace{9pt}
\scenerowheader[pillbg]{pillfg}{Ours}{Street geometry reused \enspace / \enspace One continuous 13\,s render}
\begin{tabular*}{\linewidth}{@{\extracolsep{\fill}}ccccc@{}}
&\markname{Fruit crates}&\markname{Steamer stall}&\markname{Jars by window}&\markname{Stairway}\\[2pt]
\outward&\raisebox{-.5\height}{\includegraphics[width=.221\linewidth,viewport=30.75 0 480.75 306,clip]{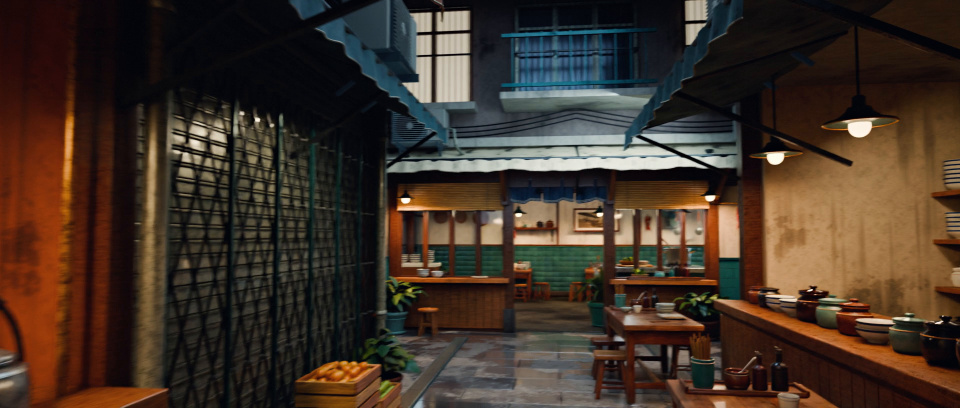}}&\raisebox{-.5\height}{\includegraphics[width=.221\linewidth,viewport=48.75 0 498.75 306,clip]{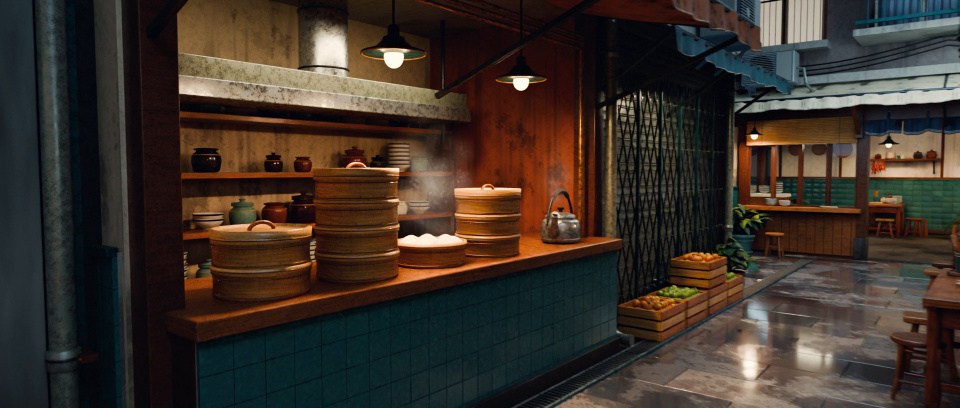}}&\raisebox{-.5\height}{\includegraphics[width=.221\linewidth,viewport=258.75 0 708.75 306,clip]{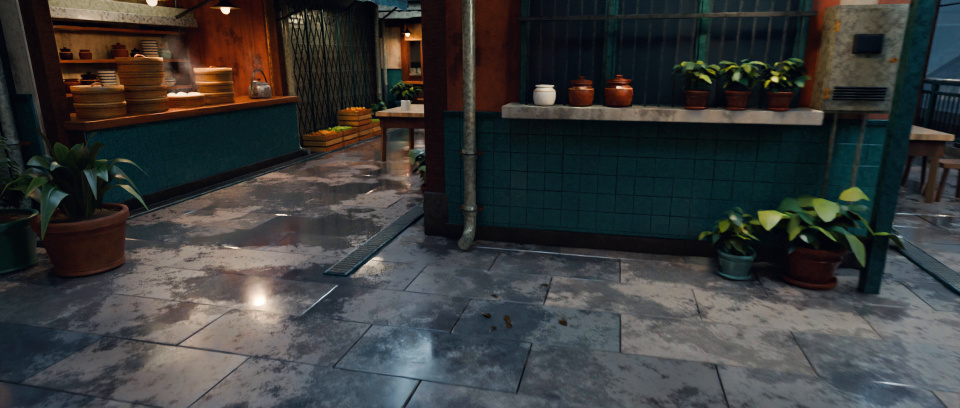}}&\raisebox{-.5\height}{\includegraphics[width=.221\linewidth,viewport=115.5 0 565.5 306,clip]{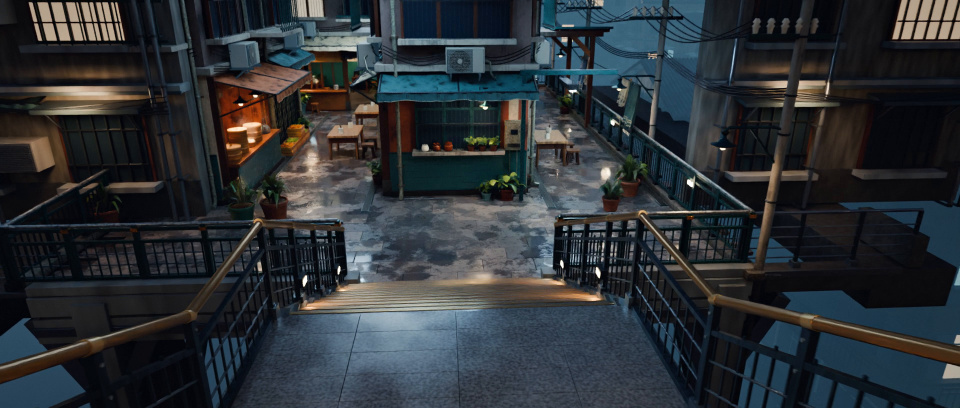}}\\\noalign{\vskip 2.5pt}
\inward&\raisebox{-.5\height}{\includegraphics[width=.221\linewidth,viewport=206.25 0 656.25 306,clip]{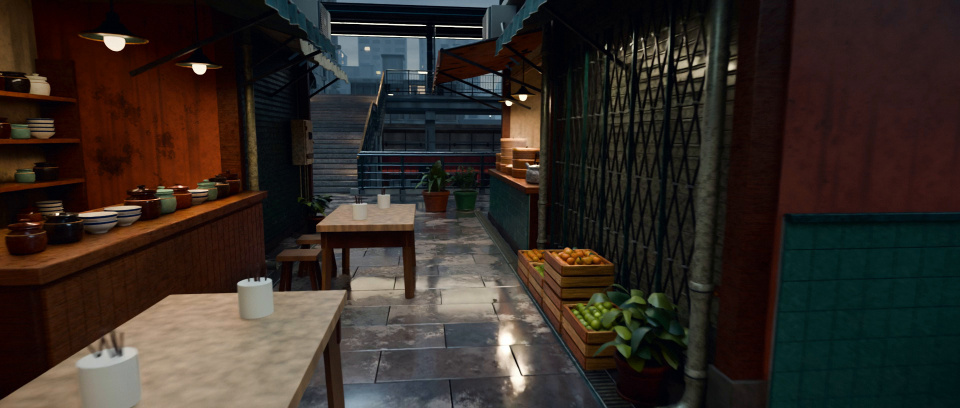}}&\raisebox{-.5\height}{\includegraphics[width=.221\linewidth,viewport=137.25 0 587.25 306,clip]{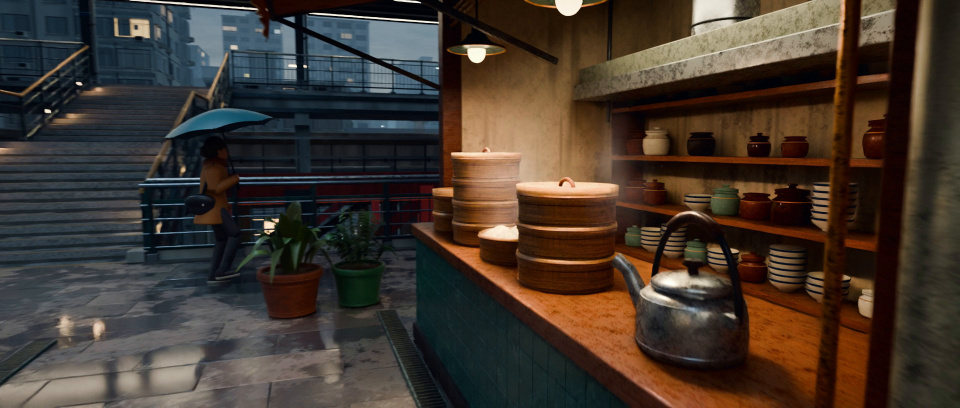}}&\raisebox{-.5\height}{\includegraphics[width=.221\linewidth,viewport=0 0 450 306,clip]{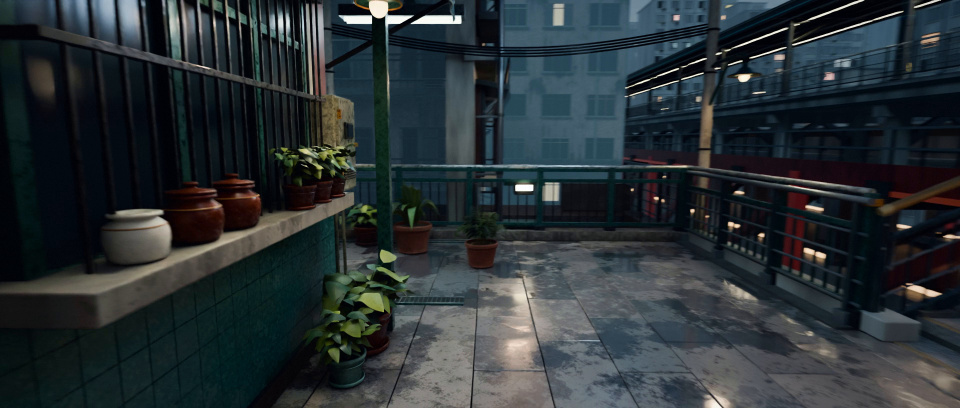}}&\raisebox{-.5\height}{\includegraphics[width=.221\linewidth,viewport=108 0 558 306,clip]{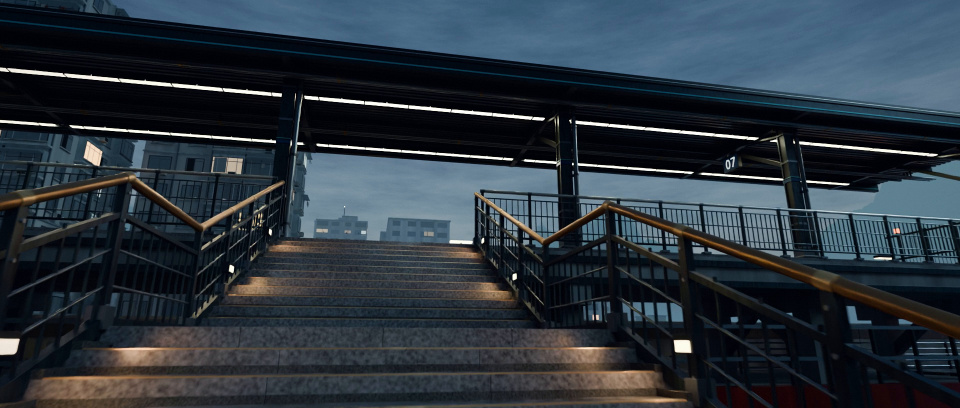}}
\end{tabular*}\par
\captionof{figure}{\fontsize{8.7}{11}\selectfont\textbf{Spatial consistency under camera path reversal.} Each column pairs two views of a landmark. Read the outbound walk from right to left and the return from left to right. The steamer stall, for example, changes sides as the camera reverses direction.}\label{fig:route}
\end{minipage}\par\addvspace{5pt}

\topic{Extending scene geometry for new viewpoints}
The second branch added a train traveling in the opposite direction on a parallel track. The two trains had to meet at the peak of the diner's noodle lift. A follow-up request called for a six-second replay from the river (\fig{crossing}). The camera starts below the bridge deck and rises above the tracks. Both workflows reused the train trajectories and original sound. \emph{Direct Codex} reconstructed the bridge from footage. \mbox{Polyphony} extended the existing bridge model, first adding the parallel track and later modeling the girders exposed by the lower viewpoint.

\endgroup
\par\addvspace{4pt}\noindent\begin{minipage}{\linewidth}\setlength{\parskip}{0pt}
\scenerowheader[pillbg]{pillfg}{City \enspace / \enspace Train crossing}{Restaurant and river views of the same event}
\setlength{\tabcolsep}{0pt}
\newcommand{\trainlabel}[2]{{\sffamily\footnotesize\bfseries\color{#1}#2}}
\begin{tabular*}{\linewidth}{@{\extracolsep{\fill}}cc@{}}
\trainlabel{pillfg}{Direct Codex}&\trainlabel{pillfg}{Ours}\\[2pt]
 \begin{tikzpicture}
 \node[anchor=south west,inner sep=0pt,outer sep=0pt] (shot) at (0,0) {\includegraphics[width=.495\linewidth]{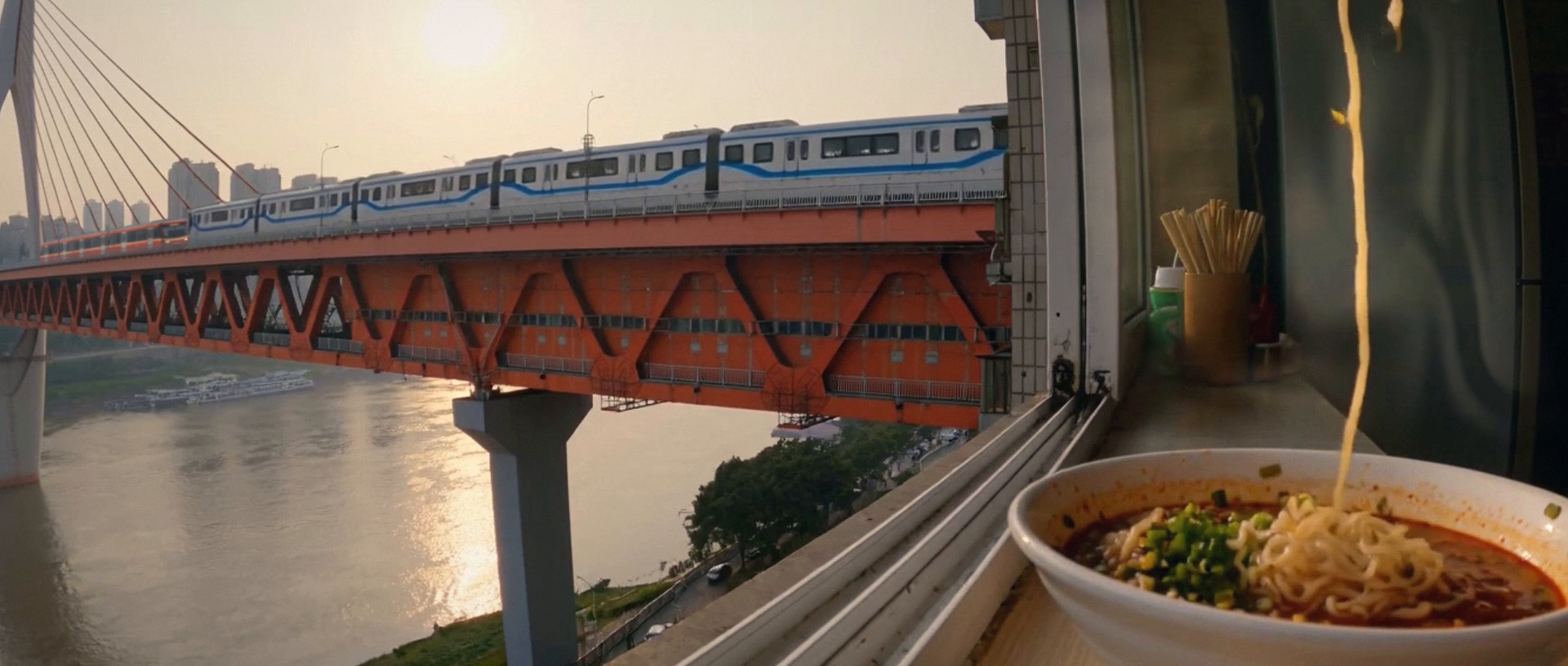}};
 \begin{scope}[x={(shot.south east)},y={(shot.north west)},overlay]
  \coordinate (detailA) at ({130/1920},{502/816});
  \coordinate (detailB) at ({(130+200)/1920},{(502+82)/816});
  \coordinate (insetA) at ({40/1920},{40/816});
  \coordinate (insetB) at ({840/1920},{368/816});
  \draw[white,line width=.44pt,preaction={draw=black!80,line width=.9pt}]
    ({(130+100)/1920},{502/816}) -- ({440/1920},{368/816});
  \begin{scope}
   \clip (insetA) rectangle (insetB);
   \node[anchor=south west,inner sep=0pt,outer sep=0pt] at ({(40-4*130)/1920},{(40-4*502)/816})
    {\includegraphics[width=1.98\linewidth]{figure/reuse/mv-chongqing-direct-master-2370.jpg}};
  \end{scope}
  \draw[white,line width=.72pt,preaction={draw=black!80,line width=1.16pt}]
    (detailA) rectangle (detailB) (insetA) rectangle (insetB);
 \end{scope}
 \end{tikzpicture}&%
 \begin{tikzpicture}
 \node[anchor=south west,inner sep=0pt,outer sep=0pt] (shot) at (0,0) {\includegraphics[width=.495\linewidth]{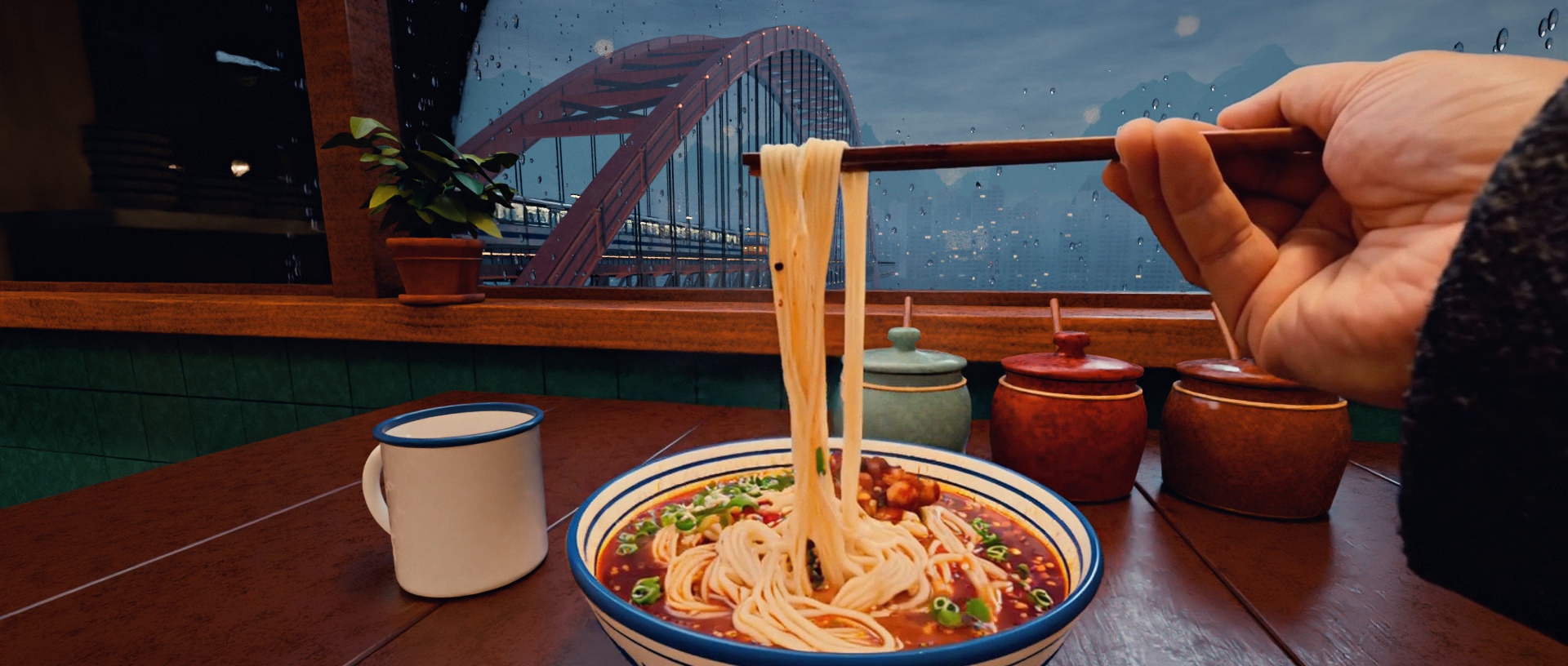}};
 \begin{scope}[x={(shot.south east)},y={(shot.north west)},overlay]
  \coordinate (detailA) at ({794/1920},{479/816});
  \coordinate (detailB) at ({(794+200)/1920},{(479+82)/816});
  \coordinate (insetA) at ({40/1920},{40/816});
  \coordinate (insetB) at ({840/1920},{368/816});
  \draw[white,line width=.44pt,preaction={draw=black!80,line width=.9pt}]
    ({(794+100)/1920},{479/816}) -- ({440/1920},{368/816});
  \begin{scope}
   \clip (insetA) rectangle (insetB);
   \node[anchor=south west,inner sep=0pt,outer sep=0pt] at ({(40-4*794)/1920},{(40-4*479)/816})
    {\includegraphics[width=1.98\linewidth]{figure/reuse/mv-chongqing-ours-master-2288.jpg}};
  \end{scope}
  \draw[white,line width=.72pt,preaction={draw=black!80,line width=1.16pt}]
    (detailA) rectangle (detailB) (insetA) rectangle (insetB);
 \end{scope}
 \end{tikzpicture}\\[2pt]
\includegraphics[width=.495\linewidth]{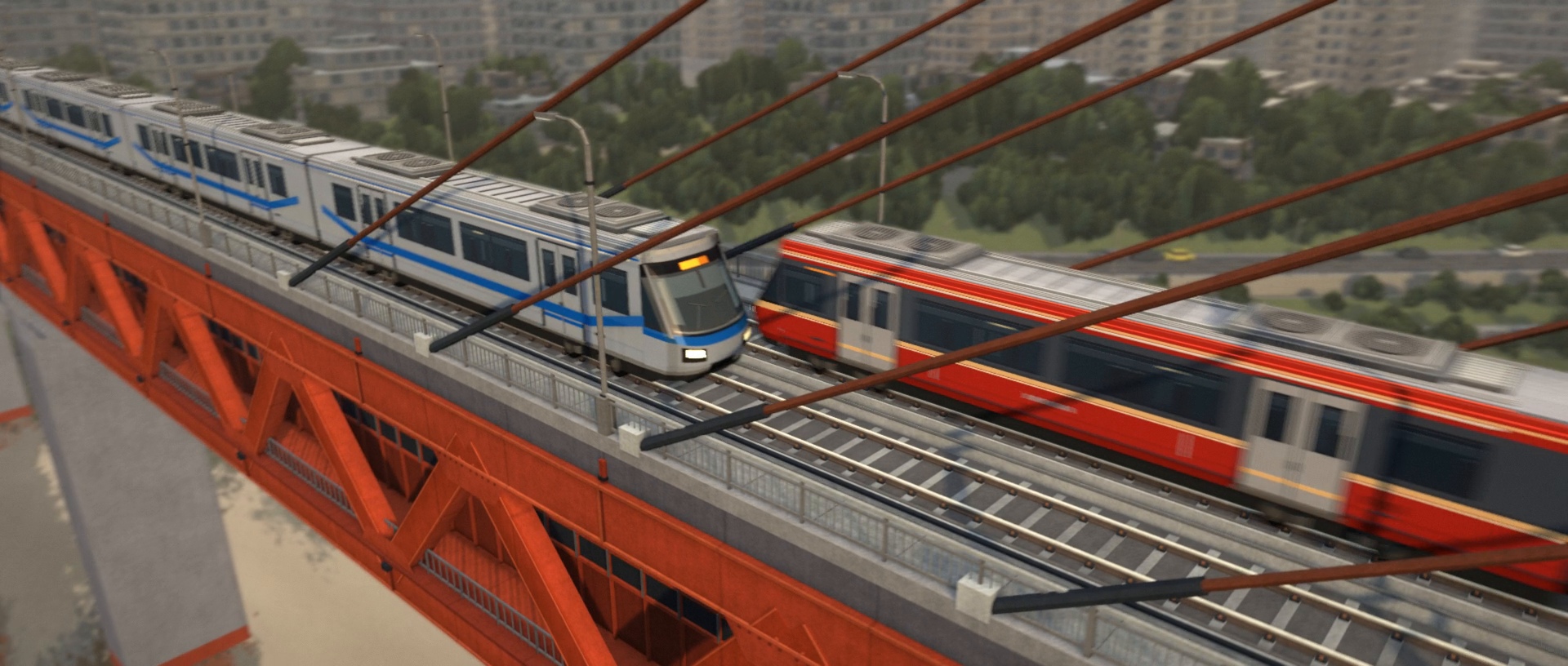}&\includegraphics[width=.495\linewidth]{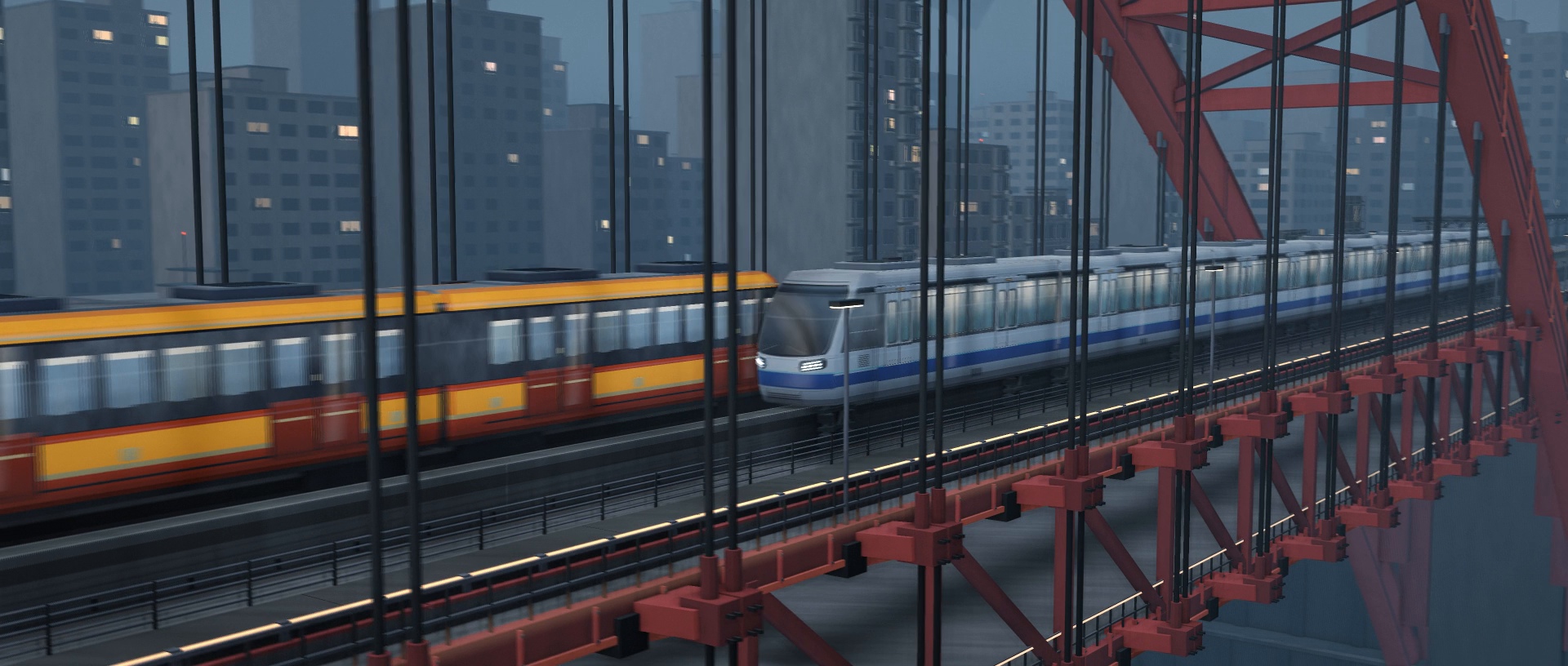}\\[2pt]
\trainlabel{pillfg}{Bridge rebuilt from footage}&\trainlabel{pillcodefg}{Bridge reused, track and girders added}
\end{tabular*}\par
\captionof{figure}{\textbf{Event consistency across viewpoints.} Within each column, the restaurant (top) and river (bottom) show the same instant just after the train noses pass. The \emph{Ours} column shows the crossing before the local repair in Section~\ref{sec:turns}.}\label{fig:crossing}
\end{minipage}\par\addvspace{5pt}

\begingroup\fontsize{10.1}{12.55}\selectfont\setlength{\parskip}{3.1pt}
\section{Discussion}

\topic{Choosing what to control together}
The same actions may require independent control in one revision and precise synchronization in another. In one \emph{City} edit, a three-second train delay leaves the noodle lift unchanged. In another, the lift determines when two trains meet. Such dependencies can also span multiple shots. In \emph{Departure}, changing the destination affects both the navigation display and the vehicle's subsequent path.

\topic{Choosing the production order}
The source of a timing constraint guides the order of production. When timing emerges from a performance, as in \emph{The Third Sound}, synthesizing the performance first allows subsequent animation to follow the actor's movement. When the brief specifies the timing in advance, as in \emph{Sci-Fi Sequence}, a rendered motion guide can establish key events while leaving the finer details of the performance to video synthesis.

\topic{Choosing when to model a scene}
Elements that constrain multiple shots benefit most from early modeling. The courtyard layout in \emph{The Third Sound} supports different camera paths, while the player and ball trajectories in \emph{Basketball} support changes of viewpoint and venue. Details specific to a later view can be added as needed, as with the bridge girders revealed by the river camera in \emph{City}.

\section{Limitations}\label{sec:limits}
A motion guide can establish when contact occurs while leaving the shape of the generated object uncertain (\fig{narrative-hybrid}). Rendering the object separately could preserve its geometry but would require accurate tracking of finger occlusions, contact shadows and reflections throughout the grasp.

The granularity of future edits depends on how the scene is decomposed during production. In \emph{After Hours}, the whale can move independently of the generated shoal, but changing the trajectory of a single fish would require further decomposition or resynthesis. Anticipating which elements will need independent control remains challenging, as finer decomposition increases the cost of production and compositing.

\section{Conclusion}
\noindent We introduced \mbox{Polyphony}, an agentic framework for coordinating programmatic rendering and \mbox{video synthesis} in long-form video production. Our experiments show how a persistent, editable project supports control at \mbox{different scales}. Filmmakers can retime individual actions within a shot, propagate a changed decision across later scenes and resume an action already in progress. By preserving the relationships among scene elements, events and viewpoints, \mbox{Polyphony} allows each new creative request to build on the work of \mbox{earlier production rounds.}
\par

\endgroup

\roomforheading{88pt}\pdfbookmark[1]{References}{paper-references}
\let\entryitem\bibitem
\renewcommand{\bibitem}{\interlinepenalty=10000\relax\entryitem}
\renewcommand{\bibfont}{\fontsize{9.5}{11.85}\selectfont}
\setlength{\bibsep}{5.1pt plus .3pt minus .2pt}
\bibliographystyle{plainnat}
\bibliography{custom}
\clearpage
\appendix
\begingroup
\setlength{\parskip}{3pt}
\renewcommand{\thesection}{\Alph{section}}
\renewcommand{\theHtable}{appendix.\arabic{table}}
\renewcommand{\thetable}{A\arabic{table}}\setcounter{table}{0}
\section{Production skill library}\label{app:skills}
\subsection{Skill selection and delivery}
\mbox{Polyphony} organizes its 19 production skills into five role guides, seven genre guides and seven technical guides (\tabref{skills}). The creative brief determines the primary genre and any supporting genres. The shot plan specifies the techniques required for each shot. For each production session, the system combines the relevant instructions with the assigned task and shared project records. Sections~\ref{app:planning} and~\ref{app:techniques} detail five skills central to shot planning, verification and spatiotemporal control.
 
Genre guides specify what the viewer needs to see. In basketball instruction, the camera should reveal the defensive cue that informs a player's decision. In a sports broadcast, the priority is to keep the play and its outcome easy to follow. These requirements guide camera placement, shot duration and subsequent review.

\par\addvspace{5pt}
\noindent\begin{minipage}{\linewidth}
\setlength{\tabcolsep}{0pt}
\renewcommand{\arraystretch}{1.06}
\fontsize{9.55}{11.2}\selectfont
\newcommand{\skillrow}[3]{\texttt{#1} & #2 & #3\\[2pt]}
\newcommand{\skillgroup}[1]{\multicolumn{3}{@{}l}{\sffamily\bfseries\color{spatheme}#1}\\[2pt]}
\begin{tabularx}{\linewidth}{@{}>{\raggedright\arraybackslash}p{.247\linewidth}>{\raggedright\arraybackslash}p{.293\linewidth}>{\raggedright\arraybackslash}X@{}}
\toprule
\textbf{Skill} & \textbf{Production decision} & \textbf{Instruction in brief}\\
\midrule
\skillgroup{Roles}
\skillrow{film-direct}{Interpreting the brief}{Identify the audience and the relationships that must remain visible in one view.}
\skillrow{film-plan}{Allocating work}{Assign layers, dependencies and a short trial that can expose a poor choice of method.}
\skillrow{film-make}{Producing a shot group}{Test the critical action and deliver editable assets with their frame mappings.}
\skillrow{film-finish}{Assembling the cut}{Map takes to the timeline and check the encoded picture and sound at cuts.}
\skillrow{film-review}{Reviewing production results}{Check the footage against the brief, identify defects and verify repairs.}
\midrule
\skillgroup{Genres}
\skillrow{product-ad}{Product recognition}{Decide whether the product must be recognizable before use or throughout the interaction.}
\skillrow{basketball-teaching}{Reading a play}{Show the cue for a decision before revealing the player's choice.}
\skillrow{sports-broadcast}{Following live action}{Coordinate coverage, score graphics and reactions with the state of play.}
\skillrow{film-narrative}{Revealing intent}{Stage choices and reactions so viewers can infer changes in a relationship.}
\skillrow{product-demo}{Explaining an operation}{Show the starting state, the input and the device's response.}
\skillrow{science-education}{Explaining a mechanism}{Make the relevant variables and the observable effects of changing them explicit.}
\skillrow{general-film}{Developing a treatment}{Choose framing and rhythm for the intended experience across genres.}
\midrule
\skillgroup{Techniques}
\skillrow{motion-control}{Controlling motion and timing}{Sample shared paths and check support, contact, possession and release.}
\skillrow{dit-performance}{Generating or selecting a performance}{Keep interacting objects together and inspect deformation around contact.}
\skillrow{spatial-composite}{Combining layers}{Align views, update masks and recover regions exposed by motion.}
\skillrow{continuity}{Maintaining continuity across shots}{Preserve state across views and propagate the effects of a changed outcome.}
\skillrow{camera-language}{Choosing coverage}{Check framing, focus and sightlines at the decisive instant.}
\skillrow{editing-sound}{Retiming a cue}{Move the associated sounds and check for residual audio at the original time.}
\skillrow{blender-film}{Reusing a set}{Register cameras and produce matching proxy views and clean plates.}
\bottomrule
\end{tabularx}
\captionof{table}{\textbf{The 19 production skills in Polyphony.} Each genre guide includes separate instructions for direction, planning, production, finishing and review.}\label{tab:skills}
\end{minipage}
\clearpage
\newcommand{\skillheading}[2]{%
 \par\addvspace{6pt}\noindent{\sffamily\bfseries\color{spatheme}\fontsize{11.2}{13}\selectfont #2}\hfill{\ttfamily\color{spalight}\fontsize{9.4}{11}\selectfont #1}\par
 \vspace{1.6pt}{\color{spatheme!38}\hrule height .5pt}\vspace{3pt}}
\newcounter{instruction}
\newcommand{\instruction}[1]{\stepcounter{instruction}\par\noindent\hangindent=16pt\hangafter=1\makebox[16pt][l]{\sffamily\bfseries\color{spalight}\arabic{instruction}.}#1\par}
\newcommand{\specification}[3]{\setcounter{instruction}{0}\skillheading{#1}{#2}%
  {\raggedright\itshape\color{spatheme}#3\par}\vspace{1pt}}
\subsection{Planning and review instructions}\label{app:planning}
\begingroup\fontsize{10.35}{13.25}\selectfont\setlength{\parskip}{4pt}
\specification{film-plan}{Production planning}{Allocate rendering, synthesized performance and postproduction according to the director's intent, available assets and budget. Plan trials, extensions and local revisions.}
\instruction{Check the latest brief and direction against existing projects, footage, versions, tools and permissions. Compare options over the life of the film. An extra editable layer can save several retakes. Preserve approved footage wherever possible.}
\instruction{Distinguish reference material from visible layers. Code can supply motion guides, camera views or final pixels. Favor explicit control for editable paths, identity, lettering and state. For complex contact, deformation or fluids, first try existing footage or an available diffusion transformer. Test interacting actions together in the intended framing. Consider moving masks and separate layers to preserve exact assets.}
\instruction{Group work by shared project. Agree on events, clocks, coordinates, asset versions and boundary states. Specify inputs, deliverables, dependencies and checks for each group. Independent assets can proceed in parallel. Views of one trajectory must share it.}
\instruction{Test the shortest interval likely to expose a flaw in the allocation. Include the lead-in and aftermath of the critical action at the intended angle and complexity. State when to extend the trial and when to change methods. Limit conclusions to tested conditions. Identify missing assets, permissions or funds and viable alternatives.}
\instruction{For revisions, trace the earliest discrepancy through the last affected image or sound. Redo the affected work and name one passage that must stay unchanged. Route local defects to the responsible role, reassign work if a method fails and return narrative trade-offs to the director.}
\instruction{For alternate versions, list what stays fixed, what may change and what must follow each change. Reuse motion across cameras and the state before a decision across branches. Recheck lighting, shadows and acoustics across settings. Produce only the combinations the brief calls for.}
\specification{film-review}{Independent review}{Review trials, final cuts and revisions independently against the brief. Request evidence to locate a defect, propose the smallest repair and specify how to check it.}
\instruction{Use the original request, corrections, approved references and preservation requirements. Work only from the supplied material. Describe what you see and hear and what could be misread before checking each goal. Use genre guidance to direct observation without adding requirements.}
\instruction{Form an independent first impression before seeking explanations or earlier verdicts. If evidence is missing, request the precise interval, angle, image or sound needed to answer a specific question. Update the assessment when it arrives and record what changed.}
\instruction{Record the version, time or frame, visible evidence, impact and uncertainty. A still cannot establish continuous motion. Listen to the audio to assess its quality and synchronization with the picture. With logs alone, distinguish timing you can infer from effects that require playback.}
\instruction{Prioritize defects that prevent the film from meeting the brief. Identify what to preserve, the smallest repair and a check. Route misplaced emphasis to the director, failed methods or dependencies to the planner, and faulty assets or joins to production. Treat unverified causes as hypotheses.}
\instruction{Compare revisions at the same event, speed and viewing size before magnifying a suspected defect. Check at least one required invariant. Approve the cut or recommend the earlier version when warranted. Report technical acceptance and human approval separately.}

\endgroup
\clearpage
\subsection{General guidelines for motion, compositing and continuity}\label{app:techniques}
\begingroup\fontsize{10.05}{11.8}\selectfont\setlength{\parskip}{2pt}
\specification{motion-control}{Motion and event control}{Plan repeatable motion and checks for precise trajectories, joints, possession, mechanisms, contact, state changes and multiple views of one action.}
\instruction{Set the units, world coordinates, master clock and frame origin. Sample one event trajectory from every view. Distinguish simulation, camera and edit time. To replay a stochastic process, fix its seed or save the realized trajectory.}
\instruction{Mark approach, contact, loading, release and the resulting state. During contact, track relative positions in local coordinates. Check foot sliding, fingertip drift, joint limits, object volume and release velocity. Across repeated handoffs, account for possession at every instant.}
\instruction{Inspect the densest motion and occlusion first. Use the delivery view for readability and a side view for diagnosis. Overlapping silhouettes alone cannot establish 3D penetration. Even a correct trajectory may be hard to read on screen.}
\instruction{Reuse the event when moving the camera. If a collision or outcome changes, recompute downstream dependencies and check displays, reactions, sound and the next segment's initial state.}
\specification{spatial-composite}{Spatial compositing}{Composite generated performances with precise renders. Keep layers, occlusions and reflections independently editable with moving masks and spatial checks.}
\instruction{Test the approach, greatest overlap and separation. Use common landmarks to align perspective, scale, lens distortion, crop offsets and time. Save the actual transforms so reopening the project preserves registration.}
\instruction{Place layer boundaries along stable contours. Keep interacting elements together when they share the same timing. If one must move independently, track the visible boundary of each element and update the masks frame by frame as their depth order changes.}
\instruction{Distinguish straight from premultiplied alpha. Match luminance, color temperature, depth of field, grain and motion blur. Restore newly exposed regions, contact shadows, reflections and transmitted light. Avoid using global blur to hide seams.}
\instruction{Check fine edges on light, dark and target backgrounds. Look for flicker at playback size. After moving or retiming a layer, synchronize its shadows and sounds while other layers retain their clocks.}
\instruction{When the camera moves, separate elements at different depths wherever their relative motion is visible. Project each layer onto the corresponding scene geometry. Check parallax and occlusion over the widest change in viewpoint. Inspect the edges for sliding, repetition and gaps, then match lighting, reflections and contact shadows.}
\specification{continuity}{Continuity and local revisions}{Maintain people, places, objects and event timing across cuts, occlusion, replays, revisits, camera changes and revised outcomes.}
\instruction{Select the necessary identity references, landmarks, costumes, prop states, possession records or paths. Compare cues visible in both shots and track consequential events off screen. Verify that both views show the same subject before flagging a change in appearance.}
\instruction{At the same instant, preserve pose, event state and clock across viewpoints. Screen coordinates may change. For a forward cut, check the next displacement and heading. Let the background evolve on a revisit. Restore its earlier state on a replay.}
\instruction{If an action changes but its outcome holds, check position, velocity and forces where it rejoins the original footage. If the outcome changes, follow its consequences through the next action, clocks, displays, reactions and soundtrack.}
\instruction{Locate the first event that should change and one passage that must remain intact. Compare versions on a common timebase. If only motion must match, check trajectories separately from editable overlays.}
\instruction{For alternate endings, find the earliest cause that differs. Save the common state just before it and develop each branch's actions, reactions and sound. Reuse footage where camera and appearance match. Across views or settings, align trajectories by event time without requiring identical pixels.}
\instruction{For continuation, preserve all previously delivered frames. Recover the state at the cut, including object positions and velocities, camera motion and event history. Check that the first new frames carry ongoing actions forward and that subsequent events follow from the inherited state.}

\endgroup
\endgroup

\end{document}